\documentclass[11pt,a4paper]{article}
\usepackage[margin=25mm]{geometry}
\usepackage[T1]{fontenc}
\usepackage[utf8]{inputenc}
\usepackage{lmodern,microtype,amsmath,amssymb,amsthm,mathtools}
\usepackage{booktabs,tabularx,array}
\usepackage[numbers,sort&compress]{natbib}
\usepackage{float,pgfplots}
\usepackage{placeins}
\usepackage{graphicx}
\pgfplotsset{compat=1.18}
\floatstyle{ruled}
\newfloat{algorithm}{tbp}{loa}
\floatname{algorithm}{Algorithm}
\floatstyle{plain}
\usepackage[hidelinks]{hyperref}
\usepackage{xurl,enumitem,needspace,fancyhdr}
\definecolor{navytext}{HTML}{173A56}
\definecolor{tealtext}{HTML}{08685F}
\definecolor{ochretext}{HTML}{9A4421}
\hypersetup{pdftitle={Two-Sided Excess-Risk Bounds and Scaling Properties for Causal Transformer Pretraining},pdfauthor={Junqing Cao, Xiao-Shan Gao, and Peng Yin}}
\numberwithin{equation}{section}
\theoremstyle{plain}
\newtheorem{theorem}{Theorem}[section]
\newtheorem{corollary}[theorem]{Corollary}
\newtheorem{proposition}[theorem]{Proposition}
\newtheorem{lemma}[theorem]{Lemma}
\theoremstyle{remark}

\newcommand{\R}{\mathbb R}\newcommand{\N}{\mathbb N}
\newcommand{\E}{\mathbb E}\newcommand{\one}{\mathbf1}
\newcommand{\LN}{\operatorname{LN}}\newcommand{\relu}{\operatorname{ReLU}}
\newcommand{\Rot}{\operatorname{Rot}}\newcommand{\sign}{\operatorname{sign}}
\newcommand{\KL}{\operatorname{KL}}\newcommand{\TV}{\operatorname{TV}}
\newcommand{\VCdim}{\operatorname{VCdim}}
\newcommand{\softmax}{\operatorname{softmax}}
\newcommand{\Fam}{\mathcal L_{\le P,n,H}}
\newcommand{\Fprob}{\mathcal F_{\le P,n,H}}
\newcommand{\Ntok}{N_{\mathrm{tok}}}
\newcommand{\vv}{\mathcal V}\newcommand{\Deltapos}{\Delta_V^\circ}
\newcommand{\ep}{\varepsilon_{\mathrm{LN}}}\newcommand{\unif}{\mathbf u}
\newcommand{\Fd}{\mathcal F^{D}_{\le P,n,H}}
\newcommand{\Rhod}{\mathfrak R^{D}_\rho(P,N)}
\newcommand{\MR}{\mathfrak R^{\mathrm M,D}_{r,s}(P,N;n)}
\newcommand{\PC}{\mathsf{P}}
\newcommand{\dmax}{d_{P,D}}
\newcommand{\mcut}{m_{P,D}}
\newcommand{\suf}{\operatorname{suf}}
\newcommand{\newresult}[2]{\pdfbookmark[2]{#1}{#2}}

\title{Two-Sided Excess-Risk Bounds and Scaling Properties\\ for Causal Transformer Pretraining}
\author{Junqing Cao, Xiao-Shan Gao, and Peng Yin\\
State Key Laboratory of Mathematical Sciences\\
Academy of Mathematics and Systems Science,
Chinese Academy of Sciences\\
University of Chinese Academy of Sciences}
\date{}
\makeatletter
\renewcommand{\maketitle}{%
 \begin{center}{\LARGE\@title\par}
 \ifx\@author\@empty\else\vspace{0.6em}{\normalsize\@author\par}\fi
 \vspace{0.7em}{\normalsize\@date\par}\end{center}
 \vspace{0.5em}\thispagestyle{plain}}
\makeatother
\begin{document}
\maketitle
\begin{abstract}
\noindent
Scaling laws play a central role in understanding and guiding the pretraining of large language models. A fundamental theoretical question is how the excess risk of next-token prediction depends jointly on model size and sample size. We investigate this question for causal Transformers of arbitrary depth equipped with pre-LayerNorm and rotary positional embeddings. By relating the transformer interpolation capacity to context probabilities, we establish upper and minimax lower bounds on excess risk for general data distributions and show that vanishing expected excess risk is achievable as model size and sample size grow. For the Markov--Zipf data distribution, we derive joint scaling bounds with explicit exponents determined by the Markov order and the Zipf exponent. These bounds hold uniformly over vocabulary sizes, document lengths, and feasible transformer models and reveal how depth can improve the approximation rate. Finally, we extend the analysis to approximate empirical risk minimization under prescribed norm and probability bounds, recovering the same scaling exponents up to smoothing and optimization errors. For any target accuracy, the norm bounds can be fixed independently of model size, sample size and depth.
\end{abstract}

\section{Introduction}\label{sec:intro}

Scaling laws describe how prediction performance changes with model size, training data, and computation. They provide practical guidance for allocating training resources and choosing model sizes, making them central to the development of large language models \citep{KaplanEtAl20,HoffmannEtAl22}. For autoregressive language models, the training objective is next-token cross-entropy. A Transformer assigns a conditional probability distribution to the next token given the preceding context \citep{VaswaniEtAl17}. Understanding how this loss depends on model capacity and training data is therefore a basic question in the theory of language-model pretraining.

Empirical studies have identified approximate power-law behavior across a broad range of learning problems \citep{HestnessEtAl17}. For language models, \citet{KaplanEtAl20} study the dependence of prediction loss on parameter count, data, and computation, while \citet{HoffmannEtAl22} examine their balance under a fixed compute budget. For a fixed document length, a commonly used empirical scaling law for test cross-entropy can be written as
\[
 R(P,N)\approx R_\infty+\frac{A}{P^\alpha}+\frac{B}{N^\beta},
\]
where $P$ is the parameter count, $N$ is the number of training documents, and $R_\infty,A,B,\alpha,\beta$ are the fitted constants.

Related empirical observations extend to autoregressive generative modeling, neural machine translation, and routed language models \citep{HenighanEtAl20,Ghorbani2021Scaling,Clark2022Unified}, as well as vision Transformers, contrastive image--text learning, and diffusion Transformers \citep{DosovitskiyEtAl21,Zhai2022Scaling,Cherti2023Reproducible,liang2024scaling}. Scaling behavior has also been investigated in transfer learning, mixed-modal language modeling, and reinforcement learning \citep{Hernandez2021Scaling,Aghajanyan2023Scaling,Hilton2023Scaling}.

Theoretical studies explain aspects of these observations through learning dynamics, spectral properties, input frequencies, and approximation theory \citep{LinEtAl24,BahriEtAl24,BordelonEtAl24,Hutter21,CabannesEtAl24,HavrillaLiao24}. A theory of excess risk for next-token prediction needs to account for four features of pretraining.
\begin{enumerate}[leftmargin=*,label=(\roman*)]
\item \textbf{An explicit Transformer parameter budget.} Many theoretical scaling analyses focus on linear, kernel, or fixed-feature models. A theory for causal Transformers should explicitly relate their approximation capabilities to the number of allocated parameters and the distribution of these parameters across blocks.

\item \textbf{General data distributions.} Existing scaling analyses often rely on specific assumptions about the data distribution. A more general theory should characterize excess risk in terms of context probabilities without requiring such assumptions.

\item \textbf{The language-model pretraining objective.}
Many scaling analyses focus on squared-loss regression. A theory of language-model pretraining should establish scaling properties directly under the cross-entropy loss.

\item \textbf{Joint dependence on parameter count and sample size.} 
In binary classification, the VC dimension and the sample size give a bound on the gap between empirical and population risk~\citep[Corollary~3.19]{MohriEtAl18}.
To explain the observed scaling behavior, an excess risk bound must capture both the approximation error at model parameter budget $P$ and the estimation error from $N$ documents.
\end{enumerate}

\subsection{Main contributions}
We study causal Transformers with $D$ pre-LayerNorm blocks, rotary positional embeddings (RoPE), residual connections, ReLU feed-forward layers, and a vocabulary softmax \citep{BaEtAl16,SuEtAl23}. The training sample consists of $N$ independent documents, each with $n$ prediction positions. We measure excess risk relative to the true next-token conditional distributions. A depth is feasible if the allocated parameters of a network of the minimum width fit within the budget $P$. The joint upper bounds impose no upper limit on $P$ or $N$.

\begin{table}[H]
    \centering
    \begin{tabular}{cccc}
    \toprule
Data Distribution & Upper Bounds & Lower Bounds & Scaling\\
\hline
General $\rho$ 
& $(\log V)\tau_\mu(j_{P,D})+\frac{2}{n}\Phi_N(\rho)$
& $\frac{1}{512n}[A_\rho(m_{P,D})+\Phi_N(\rho)] $
& Yes\\
Markov $r$, Zipf $s$
& $C_{s,r,H,\ep}\left[\frac{1}{P^{\alpha}}+\left(\frac{V}{N}\right)^\beta\right]$
& $\frac{c_{r,s}}n\mathcal B_D(P)+ c_{n,r,s}B_N$
& Yes\\
\bottomrule
\end{tabular}
\caption{Minimax excess-risk bounds from Theorems~\ref{thm:main} and~\ref{thm:uniform-depth}. Scaling means that the upper bound tends to zero as $P,N\to\infty$. The general row concerns $\rho$-informed algorithms with $V,n,D,H$ and $\rho$ fixed. In the Markov--Zipf case, the upper bound assumes $H\ge r-1$ and the lower bound holds for all $H\ge1$. For fixed $r,s,H,\ep$, the Markov--Zipf upper bound vanishes uniformly over $n\ge r$ and feasible depths whenever $\frac{V}{N}\to0$. See \eqref{eq-prefix-profile} for $\tau_\mu$ and $\Phi_N(\rho)$, \eqref{eq-ranked-masses} for $A_\rho(m)$, \eqref{eq-markov-stat-profile} for $\alpha$ and $\beta$, \eqref{eq-sharp-profile} for $B_N$, and \eqref{eq-markov-lower-capacity} for $\mathcal B_D(P)$.}
    \label{tab:main-bounds}
\end{table}

\paragraph{Joint scaling properties for general distributions.}
For any fixed full-support distribution $\rho$ of the first $n$ tokens, Theorem~\ref{thm:main} establishes upper and minimax lower bounds on excess risk in terms of $P$, $N$ and context probabilities (Table \ref{tab:main-bounds}). The lower bound holds even when $\rho$ is known. For fixed $V,n,D,H$, Corollary~\ref{cor:sample-scaling} shows that Algorithm~\ref{alg:prefix-interpolation} achieves vanishing expected excess risk as $P,N\to\infty$, with or without knowledge of $\rho$.

\begin{figure}[!htbp]
\centering
\includegraphics[width=.86\linewidth]{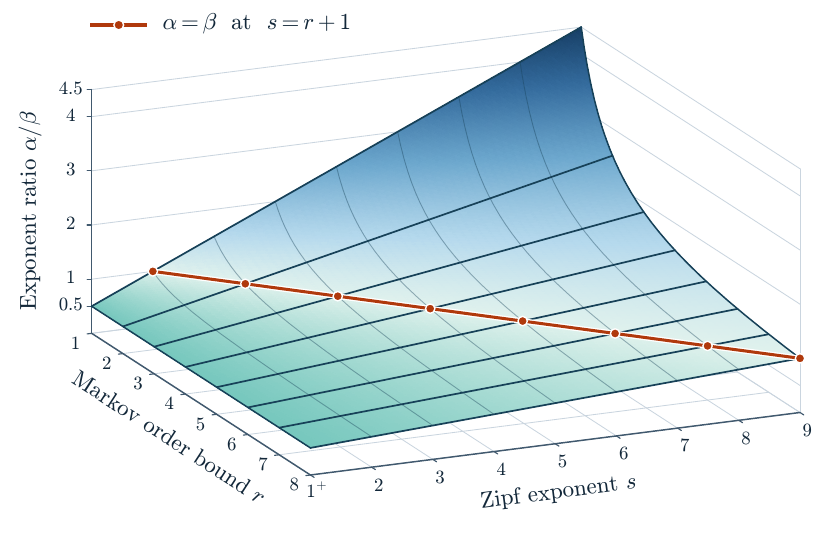}
\caption{The exponent ratio $\alpha/\beta=(s+r-1)/(2r)$ as a function of the Zipf exponent $s$ and the Markov order bound $r$. The red line indicates $\alpha=\beta$, equivalently $s=r+1$. When $P$ and $N/V$ grow at comparable rates, the parameter term in \eqref{eq:intro-markov-rate} dominates for $s<r+1$, and the sample-size term dominates for $s>r+1$. In particular, when $s$ is close to one, we have $\alpha/\beta\approx1/2$. Thus, if $P$ and $N/V$ grow at comparable rates, the parameter term dominates the two-term upper bound, highlighting the importance of increasing model capacity.}
\label{fig:exponents}
\end{figure}

\paragraph{Joint scaling properties for Markov--Zipf distributions.}
Consider Markov distributions of order at most $r$ whose average input-token frequencies follow Zipf's law with exponent $s>1$. For $H\ge r-1$, Theorem~\ref{thm:uniform-depth} establishes the joint scaling bound
\begin{equation}\label{eq:intro-markov-rate}
 \sup_{Q\in\mathcal Q_{r,s}}\E\mathcal E_Q(\widehat f_r)
 \le C_{s,r,H,\ep}\left[\frac{1}{P^{\alpha}}+\left(\frac{V}{N}\right)^\beta\right],
 \qquad \alpha=\frac{s-1}{2r},\quad \beta=\frac{s-1}{s+r-1},
\end{equation}
for the Transformer $\widehat f_r$ returned by Algorithm~\ref{alg:suffix-learning}, uniformly over $V\ge4$, $n\ge r$ and all feasible depths $D$. For $D\ge2$, the approximation term improves to $(V/P)^{2\alpha}$. The theorem also establishes approximation and statistical lower bounds for every $H\ge1$. Corollary~\ref{cor:markov-resources} gives sufficient parameter budgets and sample sizes for a prescribed accuracy. Figure~\ref{fig:exponents} compares the scaling exponents $\alpha$ and $\beta$.

\paragraph{Approximate empirical risk minimization.}
We study empirical risk minimization (ERM) over suffix-dependent Transformers using all $nN$ prediction positions. We fix the blockwise norm bounds using a parameter $L\ge\log V$ and require output probabilities of at least $1/(N+V)$. With $H\ge r-1$, Theorem~\ref{ext-scaling} bounds the expected excess risk of every $\epsilon_{\mathrm{out}}$-approximate empirical minimizer by
\[
 C\left[\frac{1}{P^{\alpha}}+\frac{1}{N^{\beta}}\right]+3(V-1)e^{-2L}+2\epsilon_{\mathrm{out}}.
\]
Here $C$ depends only on $s,r,V,H,\ep$. The exponents $\alpha$ and $\beta$ are those in \eqref{eq:intro-markov-rate}.
$L$ is any integer satisfying $L\ge\log V$. 
Since the smoothing error decreases exponentially in $L$, we can choose the norm bounds for a given accuracy independently of $P$, $N$ and $D$.

\subsection{Related work}\label{subsec:related-work}

The expressivity of Transformers has been extensively studied through universal approximation and interpolation. Universal approximation results establish the ability of Transformers to approximate broad classes of functions \citep{YunEtAl20,KajitsukaSato24}, while interpolation results quantify how many prescribed input--output pairs Transformers can realize under a given parameter budget \citep{MaddenEtAl25,KajitsukaSato25}. A natural question is how these approximation and interpolation capabilities translate into generalization guarantees for next-token prediction.

\paragraph{Linear and fixed-feature models.}
Scaling laws and generalization properties have been extensively studied in linear regression, kernel methods, and random-feature models, relating prediction error to model size, sample size, and training dynamics \citep{LinEtAl24,MaloneyEtAl22,BordelonEtAl24,PaquetteEtAl24,WeiHuSteinhardt22,AtanasovEtAl26}. Related studies investigate the effects of learning-rate schedules, data reuse, and feature learning on scaling behavior \citep{LiEtAl25Functional,LiEtAl26Schedules,LinEtAl25Reuse,BordelonEtAl25}. Critical batch-size scaling has also been studied through pretraining experiments, infinite-width networks, and least-squares regression \citep{ZhangEtAl25CBS}. Our analysis directly relates the allocated parameter count of a nonlinear causal Transformer to its excess risk in next-token prediction under cross-entropy loss.

\paragraph{Distributional and structural assumptions.}
Theoretical studies have related scaling laws to spectral decay, target regularity, and the intrinsic geometry of the data \citep{BahriEtAl24,SharmaKaplan22}. Other approaches characterize learning curves through discrete input frequencies \citep{Hutter21,CabannesEtAl24}, skill-frequency models \citep{MichaudEtAl23,NamEtAl24}, and statistical properties of natural language \citep{Debowski26,CagnettaEtAl26}. Distributional assumptions also play important roles in the analyses of real and surrogate data \citep{JainMontanariSasoglu24}, model collapse \citep{DohmatobEtAl24}, mixture-of-experts expressivity \citep{BoixAdseraRigollet26}, and Transformer prediction on Markov data \citep{RajaramanEtAl24}. Our general-distribution bounds characterize the dependence of excess risk on context probabilities without requiring these additional structural assumptions, while our Markov--Zipf results yield explicit scaling exponents.

\paragraph{Regression objectives.}
Transformer approximation and statistical learning have been studied for regression under geometric and smoothness assumptions \citep{HavrillaLiao24,Mayaki26,HeEtAl26}. Related studies analyze scaling behavior in regression with attention models and nonlinear neural networks, including feature-learning and high-dimensional teacher--student settings \citep{LyuEtAl25,BoncoraglioEtAl26,WorschechRosenow25,DefilippisEtAl26,BenArousEtAl25}. Squared-loss objectives have also been considered in bigram models under Zipf's law \citep{KunstnerBach25,EnochDohmatob26}. Our results directly address stochastic next-token prediction under cross-entropy loss, characterizing the discrepancy between the true conditional distributions and those produced by Transformers.

\paragraph{Generalization and capacity bounds.}
The capacity and generalization properties of Transformers have been studied through covering numbers, Rademacher complexity, and VC dimension \citep{EdelmanEtAl22,TraugerTewari24,YangSrebroLi26,DooleyEtAl26}. For next-token prediction, \citet{LiNTP25} establish generalization bounds for Transformer decoders, while \citet{YukselFlammarion25} derive excess-risk bounds for empirical risk minimization under Markov and realizability assumptions. Neither analysis gives an explicit rate at which Transformer approximation error decreases as the parameter budget grows. Expressivity-based generalization bounds that decrease with both network width and sample size have been established for empirical and approximate empirical minimizers in classification \citep{YuEtAl25}. Related work in statistical prediction derives minimax bounds under conditional KL divergence for Markov, hidden Markov, and renewal models \citep{HanJanaWu23,HanJiangWu24}. Our analysis connects Transformer approximation under an explicit parameter budget with statistical estimation, establishing upper and minimax lower bounds that account for both approximation and estimation errors. Under the respective assumptions of Corollary~\ref{cor:sample-scaling} and Theorem~\ref{thm:uniform-depth}\textup{(i)}, Algorithms~\ref{alg:prefix-interpolation} and~\ref{alg:suffix-learning} achieve vanishing expected excess risk as $P,N\to\infty$ with the other parameters fixed. The proofs draw on established results in discrete distribution estimation, occupancy theory, and VC dimension \citep{CanonneEtAl23,GnedinEtAl07,GoldbergJerrum95,BartlettEtAl19}.

\paragraph{Interpolation and generalization.}
The double-descent phenomenon shows that test error can decrease as model size grows beyond the interpolation threshold \citep{BelkinEtAl19,NakkiranEtAl20}. For long-tailed distributions, memorizing rare examples can be necessary for near-optimal generalization \citep{Feldman20}, a prediction supported empirically by \citet{FeldmanZhang20}. For deterministic associations, \citet{CabannesEtAl24} derive scaling laws relating prediction error to memory capacity and sample size. Since a context may have multiple continuations, our Transformers interpolate estimated conditional probability vectors at selected contexts. Relating interpolation capacity to context frequencies yields excess-risk bounds that decrease with both the parameter budget $P$ and the sample size $N$.

\section{Setup}\label{sec:setup}
\subsection{Training data and conditional probabilities}\label{subsec:data-setup}
Let $\mathcal V$ be an arbitrary finite vocabulary of cardinality $V\ge4$, and fix an integer $n\ge1$. Without loss of generality, identify $\mathcal V$ with $\{0,\ldots,V-1\}$. We consider next-token prediction on sequences $Z_{1:n+1}=(Z_1,\ldots,Z_{n+1})$ of tokens, where the model predicts $Z_{t+1}$ from the context $Z_{1:t}$ at each of the $n$ prediction steps $1\le t\le n$. The first token $Z_1$ serves as the initial observation and is not a prediction target.

Let $X_n$ be the set of all nonempty contexts of length at most $n$. Write $M_n$ for its cardinality and $K_n$ for the number of contexts of length exactly $n$. Thus
\begin{equation}\label{eq-domain}
 X_n=\bigcup_{t=1}^n\mathcal V^t,\qquad
 M_n=\sum_{t=1}^n V^t,
 \qquad K_n=V^n.
\end{equation}

Let $\rho$ be an arbitrary full-support probability distribution on $\mathcal V^n$. Write $\Delta_V$ for the probability simplex on $\mathcal V$ and $\Delta_V^\circ$ for full-support probabilities. For each $v\in\mathcal V^n$, let $q_v\in\Delta_V$ be the conditional distribution of the final token $Z_{n+1}$ given $Z_{1:n}=v$. The resulting joint distribution is
\begin{equation}\label{eq-joint}
 Q_{\rho,q}(Z_{1:n}=v,Z_{n+1}=a)=\rho(v)q_v(a),
\end{equation}
where $q=(q_v)_{v\in\mathcal V^n}\in(\Delta_V)^{K_n}$. Zero probabilities are permitted in $q_v$. Every joint distribution on \(\mathcal V^{n+1}\) whose marginal on the first \(n\) tokens has full support admits this factorization. Thus the formulation imposes no parametric assumption on the data distribution.

For $w\in\mathcal V^t$ with $1\le t\le n$, define the prefix probability $\pi_t(w)$, the context probability $\mu(w)$, and the next-token conditional distribution $g_{\rho,q}(\cdot\mid w)$ by
\begin{equation}\label{eq-induced}
 \begin{gathered}
 \pi_t(w)=\sum_{v:\,v_{1:t}=w}\rho(v),
 \qquad \mu(w)=\frac{\pi_t(w)}n,\\
 g_{\rho,q}(a\mid w)=
 \begin{cases}
 \dfrac{\pi_{t+1}(wa)}{\pi_t(w)},&t<n,\\[2mm]
 q_w(a),&t=n,
 \end{cases}
 \qquad a\in\mathcal V.
 \end{gathered}
\end{equation}
Thus, $\pi_t$, $\mu$ and $g_{\rho,q}(\cdot\mid w)$ are probability distributions on $\mathcal V^t$, $X_n$ and $\mathcal V$, respectively.

\subsection{Transformer architecture and parameter budget}
\label{subsec:transformer-setup}

We consider causal Transformers with $D$ blocks, $H$ attention heads per block, pre-LayerNorm, rotary positional embeddings (RoPE), residual connections, and ReLU feed-forward layers. Fix integers $D,H\ge1$ and a LayerNorm stabilizer $\ep>0$. All blocks have the same residual and feed-forward width $d\ge d_0:=2V+4$ and have separate parameters.

\paragraph{Input embeddings.}
Write $e_j^{(d)}$ for the $j$th coordinate vector of $\R^d$ and $\iota(a)=a+1$ for $a\in\mathcal V$. For a context $w=(w_1,\ldots,w_t)\in X_n$ and an embedding-offset parameter $\gamma\ge1$, define
\begin{equation}\label{eq-embeddings}
 \begin{aligned}
 h_0&=e_{2V+1}^{(d)}+\gamma(e_{d-1}^{(d)}-e_d^{(d)}),\\
 h_j&=e_{\iota(w_j)}^{(d)}+\gamma(e_{d-1}^{(d)}-e_d^{(d)}),\qquad 1\le j\le t.
 \end{aligned}
\end{equation}
Position $0$ is an internal beginning-of-sequence (BOS) position. Set $h_j^{[0]}=h_j$ for $0\le j\le t$.

\paragraph{Transformer blocks.}
For $x\in\R^d$, define
\begin{equation}\label{eq-layernorm}
 C_d=I_d-\frac1d\one_d\one_d^\top,\qquad
 \LN_d(x)=\frac{C_dx}{\sqrt{\ep+d^{-1}\|C_dx\|_2^2}},
\end{equation}
where $\one_d$ denotes the all-ones vector. LayerNorm has no learned scale or shift parameters. For $\theta\in\R$, let
\begin{equation}\label{eq-rotations}
 R_\theta=\begin{pmatrix}
  \cos\theta&-\sin\theta\\
  \sin\theta&\cos\theta
 \end{pmatrix}.
\end{equation}

For each block $b=1,\ldots,D$, write $x_j=h_j^{[b-1]}$ and suppress the block index on its matrices and biases. Each attention head has two-dimensional query, key, and value vectors. For $h=1,\ldots,H$ and $0\le j\le i\le t$, define
\begin{equation}\label{eq-attention}
 \begin{aligned}
 q_i^h&=R_iW_Q^h\LN_d(x_i),&
 k_j^h&=R_jW_K^h\LN_d(x_j),&
 v_j^h&=W_V^h\LN_d(x_j),\\
 a_{i,j}^h&=\frac{\exp(\langle q_i^h,k_j^h\rangle/\sqrt2)}{\sum_{m=0}^i\exp(\langle q_i^h,k_m^h\rangle/\sqrt2)},&
 z_i^h&=\sum_{j=0}^i a_{i,j}^h v_j^h.
 \end{aligned}
\end{equation}
The attention and feed-forward residual updates are
\begin{equation}\label{eq-transformer-block}
 \begin{aligned}
 u_i&=x_i+W_O\operatorname{concat}_{h=1}^H z_i^h,\\
 h_i^{[b]}&=u_i+W_2\relu\bigl(W_1\LN_d(u_i)+b_1\bigr)+b_2,\qquad 0\le i\le t,
 \end{aligned}
\end{equation}
where
\[
 W_Q^h,W_K^h,W_V^h\in\R^{2\times d},\qquad
 W_O\in\R^{d\times2H},\qquad
 W_1,W_2\in\R^{d\times d},\qquad b_1,b_2\in\R^d.
\]
The ReLU activation acts coordinatewise. The parameters of each block are shared across positions. By causality, $h_i^{[b]}$ depends only on the input positions $0,\ldots,i$.

\paragraph{Output probabilities.}
For $w\in X_n$ with $t=|w|$, the logits are obtained by projecting the final hidden state onto coordinates $V+1,\ldots,2V$. The logit Transformer $\ell:X_n\to\R^V$ and the corresponding Transformer $f:X_n\to\Delta_V^\circ$ are defined by
\begin{equation}\label{eq-readout}
 \ell(w)_a=\ell_t(w)_a=(h_t^{[D]}(w))_{V+\iota(a)},\qquad
 f(w)_a=f_t(w)_a=\frac{\exp(\ell(w)_a)}{\sum_{c\in\mathcal V}\exp(\ell(w)_c)},\qquad a\in\mathcal V.
\end{equation}
Let $\mathcal L^{D}_{d,n,H}$ denote the class of all such logit Transformers as $\gamma\ge1$ and the matrices and biases vary over their respective parameter spaces. Define
\[
 \mathcal F^{D}_{d,n,H}=\{\softmax\circ\ell:\ell\in\mathcal L^{D}_{d,n,H}\}.
\]

\paragraph{Parameter budget.}
We measure model size by the total number of allocated parameter entries, including fixed, zero, and tied entries. Each block allocates $8Hd$ entries for attention and $2d^2+2d$ entries for the feed-forward layer. The embedding table, offset vector, and output projection together allocate $(2V+2)d$ entries, independently of depth. Thus the total parameter count is
\begin{equation}\label{eq-allocation}
 \PC_{V,D,H}(d)=D\bigl[2d^2+(8H+2)d\bigr]+(2V+2)d.
\end{equation}
In particular, an identity block incurs the same allocation as any other block of the same width.

Write $\mathcal D(P)=\{D\in\N:D\ge1,\ \PC_{V,D,H}(d_0)\le P\}$ for the feasible depths. For a parameter budget $P\ge \PC_{V,D,H}(d_0)$, let
\[
 \dmax=\max\{d\in\N:d\ge d_0,\ \PC_{V,D,H}(d)\le P\}.
\]
The corresponding classes of logit Transformers and Transformers are
\begin{equation}\label{eq-proper-family}
 \mathcal L^{D}_{\le P,n,H}=\bigcup_{d=d_0}^{\dmax}\mathcal L^{D}_{d,n,H},\qquad
 \Fd=\bigcup_{d=d_0}^{\dmax}\mathcal F^{D}_{d,n,H}.
\end{equation}
Since $d\ge2V+4$, we have
\[
 \PC_{V,D,H}(d)\asymp_H Dd^2,\qquad \dmax\asymp_H\sqrt{\frac PD},
\]
uniformly over all feasible $P,V,D$. At a fixed parameter budget, the maximum admissible width is nonincreasing in the depth.

For one-block Transformers, we omit the depth superscript on the model classes and write
\[
 \PC_{V,1,H}(d)=2d^2+(8H+2V+4)d,\qquad D_P=d_H(P)=d_{P,1}.
\]
In particular,
\[
 \Fam=\mathcal L^{1}_{\le P,n,H},\qquad \Fprob=\mathcal F^{1}_{\le P,n,H}.
\]
Further details of the architecture and parameter allocation are given in Appendix~\ref{app:architecture}.

\subsection{Prediction loss and minimax risk}\label{subsec:risk-setup}
Let $\mathcal D_N=(Z^{(1)},\ldots,Z^{(N)})\sim Q_{\rho,q}^{\otimes N}$ be the training sample consisting of $N$ independent documents, with $\Ntok=nN$ prediction targets in total. For any map $f:X_n\to\Delta_V$, define its empirical loss on $\mathcal D_N$ by
\begin{equation}\label{eq-empirical}
 \widehat{\mathcal L}_{N,n}(f)=-\frac1{nN}\sum_{i=1}^N\sum_{t=1}^n\log f(Z^{(i)}_{1:t})_{Z^{(i)}_{t+1}}.
\end{equation}

All logarithms are natural unless $\log_2$ is displayed. For distributions $\nu_1$ and $\nu_2$ on the same finite set, write $\KL(\nu_1\|\nu_2)=\sum_a\nu_1(a)\log(\nu_1(a)/\nu_2(a))$ with the usual zero-mass and infinite-loss conventions. For discrete random variables $X,Y$ with joint law $Q$, the conditional entropy is
\[
 H_Q(Y\mid X)=-\sum_{x,y:\,Q(X=x,Y=y)>0}Q(X=x,Y=y)\log Q(Y=y\mid X=x).
\]
For a fixed Transformer $f$, define the population loss by $\mathcal L_{\rho,q}(f)=\E\widehat{\mathcal L}_{N,n}(f)$. The excess loss is
\begin{equation}\label{eq-excess}
 \begin{aligned}
 \mathcal E_{\rho,q}(f)
 &=\mathcal L_{\rho,q}(f)-\frac1n\sum_{t=1}^n H_{Q_{\rho,q}}(Z_{t+1}\mid Z_{1:t})\\
 &=\sum_{w\in X_n}\mu(w)\KL(g_{\rho,q}(\cdot\mid w)\|f(w)).
 \end{aligned}
\end{equation}
Let $\widehat f=\mathcal A(\mathcal D_N,\rho)$ denote the random output of a measurable learning rule, possibly using additional independent randomness. A \emph{sample-only} rule uses only the sample and this randomness. A \emph{$\rho$-informed} rule may also use $\rho$. Neither rule observes $q$. The worst-case expected excess risk at the fixed law $\rho$ is
\begin{equation}\label{eq-worst-case-risk}
 \mathcal R_\rho(\widehat f)=\sup_{q\in(\Delta_V)^{K_n}}\E\mathcal E_{\rho,q}(\widehat f).
\end{equation}
The expectation is over the training sample and any independent randomization. For fixed depth $D$, define the minimax excess risk by
\begin{equation}\label{eq-minimax}
 \Rhod=\inf_{\mathcal A}\mathcal R_\rho(\widehat f),
 \qquad \widehat f=\mathcal A(\mathcal D_N,\rho),
\end{equation}
where the infimum ranges over all $\rho$-informed learning algorithms returning a Transformer in $\Fd$.

\section{Capacity bounds for logit comparisons}\label{sec:main}\label{subsec:vc-results}

We bound the number of binary patterns that Transformers can realize by comparing logits. These bounds yield the approximation lower bounds in Sections~\ref{subsec:general-results} and~\ref{subsec:markov-results}.

For a logit Transformer $\ell$, let $\ell(w)_a$ denote the logit of token $a$ at context $w\in X_n$. Write $\one\{E\}$ for the indicator of $E$. The VC dimension $\VCdim(\mathcal G)$ of a class $\mathcal G$ of binary functions on $X_n$ is the largest cardinality of a subset of $X_n$ on which $\mathcal G$ realizes every binary labeling~\citep[Definition~3.10]{MohriEtAl18}.

We first consider one-block Transformers and define the binary comparison class
\begin{equation}\label{eq-threshold-class}
 \mathcal G_{P,n,H}=\{w\mapsto\one\{\ell(w)_1\ge\ell(w)_0\}:\ell\in\Fam\}.
\end{equation}
Write $U=V+1$, $r_0=U+2H$, and $D_P=d_H(P)$. For each admissible width $d\le D_P$, set
\begin{align}
 \kappa_d&=H(n+1)U^2+2HU+\frac{r_0(r_0+1)}2+d(r_0+2)+r_0+1,\notag\\
 \kappa&=\kappa_{D_P},\qquad \Delta_{\mathrm{cap}}=4H+8,\notag\\
 C_H^{\mathrm{VC}}(P,n)&=16\kappa\left\lceil\log_2\bigl(2048\Delta_{\mathrm{cap}}(D_P+1)\bigr)\right\rceil.
 \label{eq-capacity-profile}
\end{align}

\newresult{Theorem 3.1. Pairwise comparisons}{anchor-one-capacity}
\begin{theorem}[VC dimension of pairwise logit comparisons]\label{thm:vc}
For every $n,H\ge1$ and $P\ge \PC_{V,1,H}(d_0)$,
\begin{equation}\label{eq-vc-bound}
 \VCdim(\mathcal G_{P,n,H})\le\min\{C_H^{\mathrm{VC}}(P,n),M_n\}.
\end{equation}
Moreover,
\[
 C_H^{\mathrm{VC}}(P,n)=O_V\!\left([H D_P+H(n+1)+H^2]\log((H+1)(D_P+1))\right).
\]
For fixed $V,H$, this gives
\[
 \VCdim(\mathcal G_{P,n,H})=O_{V,H}\!\left((n+\sqrt P)\log(P+2)\right).
\]
\end{theorem}

\paragraph{Proof idea.}
We reduce the logit comparisons to polynomial sign conditions in $O_{V,H}(n+d)$ auxiliary variables and apply the Goldberg--Jerrum sign-counting bound \citep{GoldbergJerrum95}. See Appendix~\ref{app:capacity} for the proof.

In deeper Transformers, the inputs to later blocks already depend on preceding tokens, so the reparameterization used in Theorem~\ref{thm:vc} does not apply directly. We next bound the number of simultaneous comparison patterns at arbitrary depth.

Let $l=\lfloor V/2\rfloor$. For $1\le j\le V^n$ distinct prefixes $v_1,\ldots,v_j\in\mathcal V^n$, consider the binary array
\[
 \left(\one\{\ell(v_k)_{2i+1}\ge\ell(v_k)_{2i}\}\right)_{\substack{1\le k\le j\\0\le i<l}}
 \in\{0,1\}^{j\times l}.
\]
Let $\Pi_D(j)$ denote the maximum number of distinct such arrays realized by $\ell\in\mathcal L^{D}_{\le P,n,H}$, where the maximum is taken over all choices of $j$ distinct prefixes. Set $\chi=\log(64e)/64$ and
\[
 b=\max\{1,\lceil C_H^{\mathrm{VC}}(P,n)\rceil\},\qquad
 b_*=\max\{1,\lceil3C_H^{\mathrm{VC}}(P,n)\rceil\}.
\]

\newresult{Proposition 3.2. Simultaneous comparisons}{anchor-arbitrary-capacity}
\begin{proposition}[Simultaneous logit comparisons]\label{prop:depth-count}
Suppose $P\ge \PC_{V,D,H}(d_0)$ and $1\le j\le V^n$.

\textup{(i)} For $D=1$, whenever $jl\ge64b_*$,
\[
 \log\Pi_1(j)\le\chi jl.
\]

\textup{(ii)} For every $D\ge1$, define
\[
 \begin{aligned}
 q_j&=\lfloor P\rfloor+jD(n+1)\big[H(n+1)+2\big],\\
 U_D(j)&=\log(1+\dmax)+(D+1)q_j\log\!\left(8e(7D+1)\left[1+\frac{j(n+1)\dmax}{q_j}\right]\right).
 \end{aligned}
\]
Then
\[
 \log\Pi_D(j)\le U_D(j).
\]
In particular, for fixed $n,H,D$,
\[
 \log\Pi_D(j)\le C_{n,H,D}(P+j)\log(P+2).
\]
\end{proposition}

\paragraph{Proof idea.}
For one block, we extend Theorem~\ref{thm:vc} to arbitrary token pairs and apply Sauer's lemma \citep{Sauer72}. For general depth, we introduce auxiliary variables for attention and LayerNorm and apply the Goldberg--Jerrum bound successively to each block and the final logit comparisons. See Subsection~\ref{app:depth-count}.

\section{Excess-risk bounds for general distributions}\label{subsec:general-results}

For a fixed distribution $\rho$ of the first $n$ tokens, we study how excess risk scales with the parameter budget $P$ and the number of training documents $N$. We derive bounds with and without knowledge of $\rho$, uniformly over the final conditional distributions $q_v$.

\subsection{Learning algorithm}\label{subsec:learning-algorithms}\label{subsec:prefix-representation}

Algorithm~\ref{alg:prefix-interpolation} selects a set of contexts and interpolates a conditional probability vector at each of them. We first determine how many contexts the Transformer can store by this construction.

For an integer width $d\ge d_0$, define
\[
 G_d=\lfloor d/4\rfloor,\qquad L_d=\lfloor d/(4V)\rfloor.
\]
A single block can interpolate strictly positive conditional distributions at up to $\lfloor d/3\rfloor$ contexts using three ReLU units per context. When $d\ge8V$, two consecutive blocks can interpolate such distributions at up to $G_dL_d$ contexts. The first block identifies one of $G_d$ groups, and the second retrieves one of $L_d$ vectors within that group. Applying either construction to disjoint sets of contexts across the $D$ blocks, we define the interpolation budget for $P\ge \PC_{V,D,H}(d_0)$ by
\begin{equation}\label{eq:serial-prefix-capacity}
 \begin{aligned}
 J_D(d)&=\max\left\{D\left\lfloor\frac d3\right\rfloor,\ \one\{d\ge8V\}\left\lfloor\frac D2\right\rfloor G_dL_d\right\},\\
 j_{P,D}&=\min\{M_n,J_D(\dmax)\}.
 \end{aligned}
\end{equation}

The algorithm selects at most $j_{P,D}$ contexts. The Transformer matches the assigned distributions exactly and predicts the uniform distribution $\unif=(1/V,\ldots,1/V)$ elsewhere. In the sample-only case, both context selection and conditional probability estimation are based on empirical counts. In the $\rho$-informed case, contexts are selected according to $\mu(w)$, and the exact conditional distributions given by \eqref{eq-induced} are used at selected contexts of length less than $n$.

Before observing the training sample, fix the width-$\dmax$ encoder constructed in Subsection~\ref{app:prefix-depth}. It assigns distinct scalar codes to all contexts in $X_n$ using a single active attention head in the first block.

\begin{algorithm}[!htbp]
\caption{Learning by sparse prefix interpolation}\label{alg:prefix-interpolation}
\small
\setlength{\abovedisplayskip}{3pt}
\setlength{\belowdisplayskip}{3pt}
\noindent\textbf{Input.} Training sample $\mathcal D_N$, depth $D$, number of attention heads $H$, parameter budget $P\ge \PC_{V,D,H}(d_0)$, and $\rho$ in the informed case.\\
\textbf{Output.} A sample-only Transformer $\widehat f$ or a $\rho$-informed Transformer $\widehat f_\rho$ in $\Fd$.
\begin{enumerate}[leftmargin=*,label=\textbf{\arabic*.},itemsep=0.2em,topsep=3pt,parsep=0pt]
 \item \textbf{Count contexts and next tokens.} For each $w\in X_n$ of length $t$ and each $a\in\vv$, compute
 \[
 C_{w,a}=\sum_{i=1}^N\one\{Z^{(i)}_{1:t}=w,\ Z^{(i)}_{t+1}=a\},
 \qquad C_w=\sum_{a\in\vv}C_{w,a}.
 \]

 \item \textbf{Select contexts.} Set $j=j_{P,D}$. In the sample-only case, let $A$ consist of the $j$ most frequent observed contexts, or all observed contexts if fewer than $j$ occur. In the $\rho$-informed case, let $A$ consist of the $j$ contexts with largest $\mu(w)$. Break ties by increasing length and then lexicographically.

 \item \textbf{Assign conditional probability vectors.} For each $w\in A$ of length $t$ and each $a\in\vv$, set
 \[
 R_w(a)=
 \begin{cases}
 \displaystyle\frac{\pi_{t+1}(wa)}{\pi_t(w)},
 &\text{in the $\rho$-informed case when }t<n,\\[2mm]
 \displaystyle\frac{C_{w,a}+1}{C_w+V},
 &\text{otherwise}.
 \end{cases}
 \]

 \item \textbf{Interpolate the conditional probability vectors.} Set $d=\dmax$. If $|A|\le D\lfloor d/3\rfloor$, assign at most $\lfloor d/3\rfloor$ contexts to each block. Otherwise, assign at most $G_dL_d$ contexts to each disjoint pair of consecutive blocks. Following the construction in Subsection~\ref{app:prefix-depth}, set the logits to $\log(VR_w)$ for $w\in A$ and zero elsewhere. Apply the vocabulary softmax and return the resulting Transformer.
\end{enumerate}
\end{algorithm}

\FloatBarrier

\Needspace{12\baselineskip}
\newresult{Proposition 4.1. Sparse prefix interpolation}{anchor-prefix-lookup}
\begin{proposition}[Sparse prefix interpolation]\label{prop:prefix-representation}
Let $D,H,n\ge1$ and $P\ge \PC_{V,D,H}(d_0)$. For any $A\subseteq X_n$ with $|A|\le j_{P,D}$ and any choice of $R_w\in\Delta_V^\circ$ for $w\in A$, there exists a Transformer $f\in\Fd$ with at most one active attention head, located in the first block, such that
\begin{equation}\label{eq-prefix-algorithm-output}
 f(w)=
 \begin{cases}
 R_w,&w\in A,\\
 \unif,&w\notin A.
 \end{cases}
\end{equation}
Moreover, the interpolation budget satisfies
\[
 j_{P,D}\asymp_H
 \begin{cases}
 \min\{M_n,\sqrt P\},&D=1,\\
 \min\{M_n,P/V\},&D\ge2,
 \end{cases}
\]
uniformly over all feasible depths and parameter budgets.

In particular, the Transformers $\widehat f$ and $\widehat f_\rho$ returned by Algorithm~\ref{alg:prefix-interpolation} belong to $\Fd$ and satisfy \eqref{eq-prefix-algorithm-output} for their respective selected contexts and conditional probability vectors. The sample-only algorithm selects at most $\min\{j_{P,D},nN\}$ contexts, and the $\rho$-informed algorithm selects exactly $j_{P,D}$ contexts.
\end{proposition}

\paragraph{Proof idea.}
One attention head assigns distinct scalar codes to the contexts. Each block or pair of blocks writes the prescribed logits on a disjoint set of codes and leaves the other logits unchanged. Counting the contexts that fit at width $\dmax$ gives the interpolation budget. See Subsection~\ref{app:prefix-depth}.

\subsection{Upper and lower bounds}\label{subsec:general-bounds}

Let $\nu$ be a probability distribution on a finite set. Write $\nu_{(1)}\ge\nu_{(2)}\ge\cdots$ for its masses in nonincreasing order, extending the sequence by zeros. For any integer $j\ge0$ and $u>0$, define
\begin{equation}\label{eq-prefix-profile}
 \tau_\nu(j)=\sum_{i>j}\nu_{(i)},\qquad
 \Phi_u(\nu)=\sum_x\nu(x)\log\left(1+\frac{V}{1+u\nu(x)}\right).
\end{equation}
For any integer $m\ge1$, define
\begin{equation}\label{eq-ranked-masses}
 A_\rho(m)=\sum_{v\in\vv^n}\min\{\rho(v),\rho_{(m)}\}
 =\tau_\rho(m)+m\rho_{(m)}.
\end{equation}
For the approximation lower bound, define the cutoff
\begin{equation}\label{eq-lambda}
 \begin{aligned}
 m_{P,1}&=\min\{64b,\lceil64b_*/l\rceil\},\\
 m_{P,D}&=\min\bigl(\{k\in\N:k\le K_n,\ kl\ge64,\ U_D(k)\le\chi kl\}
                  \cup\{K_n+1\}\bigr),\qquad D\ge2,
 \end{aligned}
\end{equation}
where $l,b,b_*,\chi$ and $U_D$ are as in Section~\ref{sec:main}.

\Needspace{21\baselineskip}
\newresult{Theorem 4.2. Excess risk for general distributions}{anchor-main-general}
\begin{theorem}[Excess risk for general distributions]\label{thm:main}
Fix $V\ge4$, $n,D,H,N\ge1$ and $P\ge \PC_{V,D,H}(d_0)$, where $d_0=2V+4$. Let $\rho$ be a full-support distribution on $\vv^n$ and $\mu$ the corresponding context distribution on $X_n$ defined in \eqref{eq-induced}. Set $j=j_{P,D}$ and $m=m_{P,D}$ as in \eqref{eq:serial-prefix-capacity} and \eqref{eq-lambda}, respectively.

\noindent\textup{(i) Upper bounds.}
Algorithm~\ref{alg:prefix-interpolation} uses the largest admissible width $d=\dmax$, characterized by $\PC_{V,D,H}(d)\le P<\PC_{V,D,H}(d+1)$. Let $\widehat f$ denote its output given only $\mathcal D_N$ and $\widehat f_\rho$ its output given both $\mathcal D_N$ and $\rho$. Then
\begin{align}
 \mathcal R_\rho(\widehat f)
 &\le 2(\log V)\tau_\mu(j)+4\Phi_{nN}(\mu),\label{eq-upper}\\
 \mathcal R_\rho(\widehat f_\rho)
 &\le (\log V)\tau_\mu(j)+\frac{2}{n}\Phi_N(\rho).\label{eq-informed}
\end{align}

\noindent\textup{(ii) Lower bound.}
The minimax excess risk over $\rho$-informed algorithms returning a Transformer of any admissible width $d_0\le d\le\dmax$ satisfies
\begin{equation}\label{eq-lower}
 \Rhod\ge\frac{A_\rho(m)+\Phi_N(\rho)}{512n}.
\end{equation}
\end{theorem}

\paragraph{Proof idea.}
For the upper bounds, we control the mass of omitted contexts and the estimation error on selected contexts. For the lower bound, we use logit comparisons and independent priors on the final conditional distributions. See Subsections~\ref{app:weighted}--\ref{app:upper}.

\Needspace{13\baselineskip}
\newresult{Corollary 4.3. Joint scaling law}{anchor-sample-scaling}
\begin{corollary}[Joint scaling law]\label{cor:sample-scaling}
Under the assumptions of Theorem~\ref{thm:main}, for fixed $V,n,D,H$ and $\rho$,
\begin{equation}\label{eq:joint-scaling-general}
 \lim_{P,N\to\infty}\mathcal R_\rho(\widehat f)
 =\lim_{P,N\to\infty}\mathcal R_\rho(\widehat f_\rho)=0.
\end{equation}
\end{corollary}

\begin{proof}
As $P\to\infty$, the maximum admissible width $\dmax$ tends to infinity. Since $X_n$ is finite, \eqref{eq:serial-prefix-capacity} gives $\tau_\mu(j_{P,D})\to0$. By \eqref{eq-prefix-profile}, $\Phi_{nN}(\mu)$ and $\Phi_N(\rho)$ are finite sums whose terms vanish as $N\to\infty$. The conclusion follows from \eqref{eq-upper} and \eqref{eq-informed}.
\end{proof}

Corollary~\ref{cor:sample-scaling} imposes no restriction on the relative growth rates of the parameter budget $P$ and the sample size $N$.

\Needspace{10\baselineskip}
\section{Excess-risk bounds for Markov--Zipf distributions}\label{subsec:markov-results}

Finite-order Markov models are widely used in statistical language modeling \citep{ChenGoodman96} and have also been employed to study next-token prediction by Transformers \citep{RajaramanEtAl24}. Zipf's law is a well-documented statistical regularity in natural language \citep{CorralEtAl15} and has been studied in the context of language model pretraining \citep{HeZengJiang25} and Markov processes \citep{KanterKessler95}.

Motivated by these studies, we consider Markov distributions of order at most $r$ whose average input-token frequencies follow a Zipf law with exponent $s>1$. Under these assumptions, we establish upper and lower bounds on the excess risk and derive explicit scaling exponents for the parameter budget $P$ and sample size $N$.

\subsection{Distribution family and suffix probabilities}\label{subsec:markov-setup}

Fix an integer $1\le r\le n$ and $s>1$. Consider full-support Markov distributions $Q$ on $\vv^{n+1}$ of order at most $r$, given by
\begin{equation}\label{eq-markov-joint}
 Q(Z_{1:n+1}=z_{1:n+1})
 =\mu_r(z_{1:r})\prod_{t=r}^n T(z_{t+1}\mid z_{t-r+1:t}),
\end{equation}
where $\mu_r$ is the initial distribution and $T(\cdot\mid u)$ is the next-token distribution given $u\in\vv^r$.

Let $J$ be uniform on $\{1,\ldots,n\}$ and independent of the document. Define
\begin{equation}\label{eq-average-token-marginal}
 \bar\pi_n(a)=\Pr(Z_J=a)=\frac1n\sum_{t=1}^n Q(Z_t=a),\qquad a\in\vv.
\end{equation}
Order the tokens $a_{(1)},\ldots,a_{(V)}$ by decreasing $\bar\pi_n$. Let $\mathcal Q_{r,s}$ denote the family of distributions in \eqref{eq-markov-joint} satisfying Zipf's law
\begin{equation}\label{eq-token-zipf}
 \bar\pi_n(a_{(j)})=\frac{j^{-s}}{Z_{V,s}},\qquad
 Z_{V,s}=\sum_{\ell=1}^V\ell^{-s},\qquad 1\le j\le V.
\end{equation}

For $w\in X_n$, let $\suf_r(w)$ denote its last $\min\{r,|w|\}$ tokens. Set $U=\suf_r(Z_{1:J})$ and $Y=Z_{J+1}$. Define
\begin{equation}\label{eq-markov-context-space}
 \mathcal U_r=\bigcup_{\ell=1}^r\vv^\ell,\qquad
 M_r=|\mathcal U_r|=\sum_{\ell=1}^r V^\ell,\qquad
 \xi_Q(u)=\Pr(U=u).
\end{equation}
By the Markov property, for every $w\in\vv^t$ with $\suf_r(w)=u$,
\begin{equation}\label{eq-markov-context-kernel}
 g_Q(a\mid u):=\Pr(Y=a\mid U=u)
 =Q(Z_{t+1}=a\mid Z_{1:t}=w).
\end{equation}
By Lemma~\ref{lem:suffix-zipf},
\begin{equation}\label{eq-sec5-tail}
 \tau_{\xi_Q}(k)\le C_{s,r}k^{-a},\qquad
 a=\frac{s-1}{r},\qquad 1\le k\le M_r.
\end{equation}

Write $\mathcal E_Q=\mathcal E_{\rho,q}$ for the excess loss in \eqref{eq-excess} under $Q=Q_{\rho,q}$. If $f(w)=R_{\suf_r(w)}$, then
\begin{equation}\label{eq-sec5-row-risk}
 \mathcal E_Q(f)=\sum_{u\in\mathcal U_r}\xi_Q(u)
 \KL\bigl(g_Q(\cdot\mid u)\|R_u\bigr).
\end{equation}
For fixed depth $D$, define the worst-case expected excess risk and the minimax excess risk by
\begin{equation}\label{eq-markov-minimax}
 \mathcal R_{r,s}(\widehat f)=\sup_{Q\in\mathcal Q_{r,s}}\E\mathcal E_Q(\widehat f),
 \qquad \MR=\inf_{\widehat f}\mathcal R_{r,s}(\widehat f),
\end{equation}
where the infimum is over all sample-only Transformers in $\Fd$, including those that use the entire prefix.

\subsection{Learning algorithm}\label{subsec:suffix-learning}

Algorithm~\ref{alg:suffix-learning} estimates a separate next-token distribution for each frequent suffix and a common distribution for each group of less frequent suffixes. It independently samples a uniformly random prediction position from each document, yielding $N$ independent observations of the suffix and next token $(U,Y)$.

For $D,N\ge1$ and $P\ge \PC_{V,D,H}(d_0)$, define
\begin{equation}\label{eq-markov-capacity}
 J_{P,D}=\begin{cases}
 \sqrt P,&D=1,\\
 P/V,&D\ge2,
 \end{cases}
 \qquad k=\begin{cases}
 M_r,&r=1,\\
 \min\{M_r,\lfloor c_0J_{P,D}\rfloor\},&r\ge2,
 \end{cases}
\end{equation}
where $c_0$ is specified in Proposition~\ref{prop:suffix-learning}.

When $r\ge2$, $N\ge V$ and $k\ge1$, the algorithm divides the $N$ observations into two halves. The first half is used to partition the suffix space $\mathcal U_r$ into groups, and the second half is used to estimate a conditional distribution for each group.

Specifically, the algorithm selects the $k$ most frequent suffixes in the first half of the sample and denotes their set by $A$. Each suffix in $A$ forms a singleton group. The remaining $M_r-k$ suffixes in $\mathcal U_r\setminus A$ are randomly partitioned into at most $k$ additional groups. This gives a partition of $\mathcal U_r$ into at most $2k$ groups.

For each group $B\subseteq\mathcal U_r$ in the partition and each token $a\in\vv$, the algorithm counts the observations $(U,Y)$ in the second half of the sample satisfying $U\in B$ and $Y=a$. Applying add-one smoothing to these counts gives a common next-token distribution for all suffixes in $B$.

Thus, each selected suffix has its own estimated conditional distribution, while the less frequent suffixes in the same group share an estimated conditional distribution. We call this procedure \emph{suffix pooling}.

\begin{algorithm}[!ht]
\caption{Learning by suffix pooling}\label{alg:suffix-learning}
\small
\setlength{\abovedisplayskip}{3pt}
\setlength{\belowdisplayskip}{3pt}
\noindent\textbf{Input.} Training sample $\mathcal D_N$, order bound $r$, depth $D$, number of attention heads $H\ge r-1$, and parameter budget $P\ge \PC_{V,D,H}(d_0)$.\\
\textbf{Output.} A Transformer $\widehat f_r\in\Fd$.
\begin{enumerate}[leftmargin=*,label=\textbf{\arabic*.},itemsep=0.25em,topsep=3pt,parsep=0pt]

\item \textbf{Sample prediction positions.}
Independently of $\mathcal D_N$, draw $J_1,\ldots,J_N$ independently and uniformly from $\{1,\ldots,n\}$. For each document, record the suffix and the next token
\begin{equation}\label{eq-markov-selected-pairs}
 U_i=\suf_r(Z^{(i)}_{1:J_i}),\qquad
 Y_i=Z^{(i)}_{J_i+1},\qquad i\in S=\{1,\ldots,N\}.
\end{equation}

\item \textbf{Define pooled counts and estimates.}
For a set of observations $I\subseteq S$, a group of suffixes $B\subseteq\mathcal U_r$, and a token $a\in\vv$, define
\begin{equation}\label{eq-markov-selected-counts}
 C_{B,a}(I)=\sum_{i\in I}\one\{U_i\in B,Y_i=a\},\quad
 C_B(I)=\sum_{a\in\vv}C_{B,a}(I),\quad
 R_B(I)_a=\frac{C_{B,a}(I)+1}{C_B(I)+V}.
\end{equation}
For each nonempty group $B$, $R_B(I)$ is the add-one estimate of $\Pr(Y=\cdot\mid U\in B)$ and serves as the common target for all suffixes in $B$.

\item \textbf{Cases without sample splitting.}
Let $k$ be defined in \eqref{eq-markov-capacity}.
\begin{itemize}[leftmargin=*,itemsep=0.1em,topsep=2pt]
 \item If $r=1$, estimate a separate distribution for each token and return
 \[
  \widehat f_r(w)=R_{\{\suf_r(w)\}}(S).
 \]
 \item If $r\ge2$ and either $N<V$ or $k=0$, place all suffixes in a single group and return
 \[
  \widehat f_r(w)_a=R_{\mathcal U_r}(S)_a
  =\frac{\sum_{i=1}^N\one\{Y_i=a\}+1}{N+V}.
 \]
\end{itemize}
Otherwise, proceed to Step~4.

\item \textbf{Split the sample and select frequent suffixes.}
Set $S_1=\{1,\ldots,\lfloor N/2\rfloor\}$ and $S_2=S\setminus S_1$.
Let $A$ contain the $k$ suffixes with the largest counts $C_{\{u\}}(S_1)$.
Break ties by increasing length and then lexicographically.

\item \textbf{Partition the suffix space.}
Each $u\in A$ forms a singleton group $\{u\}$. Independently of the sampled pairs, generate the codes $X_u$ and labels $H_k(u)$ by \eqref{eq-rates-hash}. The labels are pairwise independent and uniform on $\{0,\ldots,k-1\}$. If two distinct suffixes have identical codes or any code equals $j/k$ for some integer $j$, return a Transformer that predicts $\unif$ at every context and stop. Otherwise, partition the remaining suffixes into groups
\[
 B_j=\{u\in\mathcal U_r\setminus A:H_k(u)=j\},
 \qquad j=0,\ldots,k-1.
\]
Discard empty groups. This gives at most $2k$ groups in total. Denote by $B(u)$ the group containing $u$.

\item \textbf{Estimate conditional distributions.}
Using $S_2$, compute $R_B(S_2)$ for each group $B$ by \eqref{eq-markov-selected-counts}. Use Lemma~\ref{lem:serial-lookup} to return a Transformer $\widehat f_r$ with logits $\widehat\ell_r$ satisfying
\[
 \bigl\|\widehat\ell_r(w)-\log R_{B(\suf_r(w))}(S_2)\bigr\|_\infty
 \le\delta_N:=\frac{1}{2(N+V)},\qquad w\in X_n.
\]
\end{enumerate}
\end{algorithm}
\FloatBarrier

\Needspace{11\baselineskip}
\newresult{Proposition 5.1. Suffix pooling}{anchor-suffix-learning}
\begin{proposition}[Suffix pooling]\label{prop:suffix-learning}
Let $H\ge r-1$ and $P\ge \PC_{V,D,H}(d_0)$. Set
\begin{equation}\label{eq-pooling-constant}
 c_0=\frac{1}{1536(8H+5)(2^r+2)}
\end{equation}
in \eqref{eq-markov-capacity}. Then Algorithm~\ref{alg:suffix-learning} returns a Transformer $\widehat f_r\in\Fd$ satisfying
\[
 \widehat f_r(w)_a\ge\frac1{N+V},
 \qquad w\in X_n,\quad a\in\vv.
\]
\end{proposition}

\paragraph{Proof idea.}
In Step~6, the first block approximates the suffix codes while preserving interval membership. Isolating the $k$ selected suffixes adds at most $2k$ intervals to the $2^rk$ grid intervals, so the choice of $c_0$ ensures that Lemma~\ref{lem:serial-lookup} applies. Add-one smoothing and the logit error bound give the probability floor. See Subsection~\ref{app:proof-suffix-learning}.

\Needspace{21\baselineskip}
\subsection{Upper and lower bounds}\label{subsec:uniform-depth}

\begingroup
\setlength{\abovedisplayskip}{6pt plus 1pt minus 1pt}
\setlength{\belowdisplayskip}{6pt plus 1pt minus 1pt}
\setlength{\belowdisplayshortskip}{4pt plus 1pt minus 1pt}
Define the scaling exponents
\begin{equation}\label{eq-markov-stat-profile}
 \alpha=\frac{s-1}{2r},\qquad
 \beta=\frac{s-1}{s+r-1},
\end{equation}
and the statistical term
\begin{equation}\label{eq-sharp-profile}
 B_N=
 \begin{cases}
 1+\log\left(\frac{V}{N}\right),&1\le N<V,\\
 \left(\frac{V}{N}\right)^\beta,&V\le N\le V^{r+s},\\
 V^{r+1}/N,&N>V^{r+s}.
 \end{cases}
\end{equation}

For the approximation lower bound, let $U_{D,r}(j)$ and $b_{P,r}$ denote the quantities obtained by replacing $n$ by $r$ in $U_D(j)$ and $b_*$ from Section~\ref{sec:main}, respectively. For each integer $2\le L\le\lfloor V/2\rfloor$, set
\[
 l_L=\lfloor L/2\rfloor,\qquad m_L=l_LL^{r-1}.
\]
We call $L$ \emph{admissible} if
\[
 U_{D,r}(m_L)\le\chi m_Ll_L
 \qquad\text{or}\qquad
 (D=1\ \text{and}\ m_Ll_L\ge64b_{P,r}).
\]
Define
\begin{equation}\label{eq-markov-lower-capacity}
 \mathcal B_D(P)=\max_{L\text{ admissible}}L^{1-s},
\end{equation}
with $\mathcal B_D(P)=0$ if no admissible $L$ exists.

\Needspace{15\baselineskip}
\newresult{Theorem 5.2. Excess risk for Markov--Zipf distributions}{anchor-uniform-joint}
\begin{theorem}[Excess risk for Markov--Zipf distributions]\label{thm:uniform-depth}
Let $n\ge r\ge1$, $s>1$, $V\ge4$, $D,H,N\ge1$, and $P\ge \PC_{V,D,H}(d_0)$.

\noindent\textup{(i) Upper bound.} If $H\ge r-1$, the Transformer $\widehat f_r$ returned by Algorithm~\ref{alg:suffix-learning} satisfies
\begin{equation}\label{eq-uniform-bounds}
 \MR\le\mathcal R_{r,s}(\widehat f_r)
 \le C_{s,r,H,\ep}\left[\one\{k<M_r\}J_{P,D}^{-a}+B_N\right].
\end{equation}

\noindent\textup{(ii) Lower bound.} The minimax excess risk satisfies
\begin{equation}\label{eq-markov-lower}
 \MR\ge\frac{c_{r,s}}n\mathcal B_D(P)+c_{n,r,s}B_N.
\end{equation}
All constants are positive and depend only on the indicated parameters.
\end{theorem}

\paragraph{Proof idea.}
For the upper bound, we control the estimation error and use the Zipf tail bound \eqref{eq-sec5-tail} and the collision probability $1/k$ in Step~5 to bound the pooling error. For the statistical lower bound $c_{n,r,s}B_N$, we construct transition laws that are difficult to distinguish from the sample. For the approximation lower bound $c_{r,s}\mathcal B_D(P)/n$, we encode signs in the transition probabilities and use the comparison bounds in Subsection~\ref{app:depth-count} to force errors on a fixed fraction of these signs. See Appendices~\ref{app:sharp-upper} and~\ref{app:markov-lower}.

\newresult{Corollary 5.3. Parameter and sample complexity}{anchor-markov-resources}
\begin{corollary}[Parameter and sample complexity]\label{cor:markov-resources}
Under the assumptions of Theorem~\ref{thm:uniform-depth}\textup{(i)}, let $0<\eta<1$ and set $K_\eta=\min\{M_r,\eta^{-r/(s-1)}\}$. Then $\mathcal R_{r,s}(\widehat f_r)\le\eta$ whenever
\begin{equation}\label{eq:markov-resources}
 P\ge C_P\begin{cases}
 K_\eta^2,&D=1,\\
 VK_\eta,&D\ge2,
 \end{cases}
 \qquad N\ge\left\lceil C_N\min\left\{V\eta^{-1/\beta},\frac{V^{r+1}}{\eta}\right\}\right\rceil ,
\end{equation}
where $C_P,C_N$ depend only on $s,r,H,\ep$.
\end{corollary}

\paragraph{Proof idea.}
We bound each term in \eqref{eq-uniform-bounds} by $\eta/2$. The parameter bound follows from the two expressions for $J_{P,D}$ in \eqref{eq-markov-capacity}. For the sample bound, we invert $B_N=\min\{\left(\frac{V}{N}\right)^\beta,V^{r+1}/N\}$ for $N\ge V$. See Subsection~\ref{app:markov-resources}.
\par\endgroup

\section{Approximate empirical risk minimization}\label{ext-fixed-norm-erm}

We extend the excess-risk analysis of Theorem~\ref{thm:uniform-depth} to all approximate empirical risk minimizers over a class of suffix-dependent Transformers with prescribed blockwise norm bounds.

Consider the Markov--Zipf family $\mathcal Q_{r,s}$ defined in Section~\ref{subsec:markov-results}. Fix $L\ge\log V$. Let $\mathcal C_D(L)$ be the class of Transformers $f\in\Fd$ that admit a representation with $\gamma=1$ satisfying the blockwise norm bounds in Subsection~\ref{app:erm-feasibility} and whose outputs satisfy
\begin{equation}\label{eq:erm-output}
 f(w)=f(\suf_r(w)),\qquad f(w)_a\ge\frac{1}{N+V}
 \qquad(w\in X_n,\ a\in\vv).
\end{equation}
For fixed $L$, the norm bounds are independent of $P$, $N$ and $D$. Only the query and key bounds depend on $n$, and $L$ appears only in the constraint $\|W_2\|_{\infty\to\infty}\le 2M_rL$ in each block.

For $\epsilon_{\mathrm{out}}\ge0$, a Transformer $\widehat f\in\mathcal C_D(L)$ is an \emph{$\epsilon_{\mathrm{out}}$-approximate empirical minimizer} if
\begin{equation}\label{ext-approx-erm}
 \widehat{\mathcal L}_{N,n}(\widehat f)
 \le\min_{f\in\mathcal C_D(L)}\widehat{\mathcal L}_{N,n}(f)+\epsilon_{\mathrm{out}},
\end{equation}
where $\widehat{\mathcal L}_{N,n}$ is defined in \eqref{eq-empirical}. For $P\ge \PC_{V,D,H}(d_0)$, the class $\mathcal C_D(L)$ is compact and contains a Transformer that predicts uniformly at every context. Hence, the minimum is attained by the continuity of the empirical loss. See Subsection~\ref{app:erm-feasibility}.

\Needspace{11\baselineskip}
\newresult{Theorem 6.1. Scaling properties of approximate ERM}{anchor-erm-main}
\begin{theorem}[Excess risk for  approximate ERM]\label{ext-scaling}
Let $1\le r\le n$, $s>1$, $D,N\ge1$, $H\ge\max\{1,r-1\}$, $P\ge \PC_{V,D,H}(d_0)$, $L\ge\log V$ and $\epsilon_{\mathrm{out}}\ge0$. Every $\epsilon_{\mathrm{out}}$-approximate empirical minimizer $\widehat f$ over $\mathcal C_D(L)$ satisfies
\begin{equation}\label{ext-scaling-bound}
 \mathcal R_{r,s}(\widehat f)
 \le C\left[\frac{1}{P^{\alpha}}+\frac{1}{N^{\beta}}\right]
 +3(V-1)e^{-2L}+2\epsilon_{\mathrm{out}},
\end{equation}
where $\alpha$ and $\beta$ are defined in \eqref{eq-markov-stat-profile} and $C$ depends only on $s,r,V,H,\ep$.
\end{theorem}

\paragraph{Proof idea.}
We use Lemma~\ref{lem:serial-suffix} to interpolate smoothed conditional distributions on frequent suffixes. The Zipf tail bound controls the error on the remaining suffixes. We then use empirical suffix--token frequencies to compare the resulting Transformer with any approximate empirical minimizer. See Appendix~\ref{app:fixed-norm-erm}.

\Needspace{14\baselineskip}
\newresult{Corollary 6.2. Parameter and sample complexity for approximate ERM}{anchor-erm-resources}
\begin{corollary}[Parameter and sample complexity for approximate ERM]\label{cor:erm-resources}
Under the assumptions of Theorem~\ref{ext-scaling}, let $\eta>0$ and fix
\[
 L\ge\max\left\{\log V,\frac12\log\frac{9(V-1)}{\eta}\right\}.
\]
Then every $\epsilon_{\mathrm{out}}$-approximate empirical minimizer $\widehat f$ over $\mathcal C_D(L)$ satisfies
\begin{equation}\label{eq:erm-resources}
 \mathcal R_{r,s}(\widehat f)\le\eta+2\epsilon_{\mathrm{out}}
\end{equation}
whenever
\[
 P\ge C_P\eta^{-1/\alpha},\qquad
 N\ge C_N\eta^{-1/\beta},
\]
where $C_P,C_N$ depend only on $s,r,V,H,\ep$.
\end{corollary}

\begin{proof}
The choice of $L$ ensures that $3(V-1)e^{-2L}\le\eta/3$. For sufficiently large $C_P$ and $C_N$, the approximation and estimation terms in \eqref{ext-scaling-bound} are each at most $\eta/3$. The conclusion follows from Theorem~\ref{ext-scaling}.
\end{proof}

Corollary~\ref{cor:erm-resources} gives sufficient parameter budgets and sample sizes for next-token pretraining. For any prescribed accuracy $\eta>0$, the blockwise norm bounds can be fixed before choosing $P$ and $N$. For fixed $V,r,s,H,\ep$, choosing $L=\max\{\log V,\tfrac12\log(9(V-1)/\eta)\}=O(\log(1/\eta))$ as $\eta\to0$ recovers the exponents $\alpha$ and $\beta$ in \eqref{eq:intro-markov-rate} without an additional logarithmic factor in the sample size. The guarantee applies to any training algorithm that returns an $\epsilon_{\mathrm{out}}$-approximate empirical minimizer over $\mathcal C_D(L)$, with an additive optimization error of $2\epsilon_{\mathrm{out}}$.

\Needspace{16\baselineskip}
\section{Conclusions and future work}\label{sec:discussion}

We establish two-sided bounds on the excess risk of causal Transformers and characterize its joint dependence on the parameter budget $P$ and the number of training documents $N$.

Under the assumptions of Theorem~\ref{thm:uniform-depth}\textup{(i)}, we obtain the joint scaling bound $O(\frac{1}{P^{\alpha}}+\left(\frac{V}{N}\right)^\beta)$ uniformly over vocabulary sizes, feasible depths and document lengths. For fixed $V$, approximate ERM over $\mathcal C_D(L)$ preserves these scaling exponents provided that $e^{-2L}+\epsilon_{\mathrm{out}}=O(\frac{1}{P^{\alpha}}+\frac{1}{N^{\beta}})$. For any prescribed accuracy, the norm bounds can be fixed independently of $P$, $N$ and $D$.

A central direction for future research is to understand how the properties of the data distribution determine the scaling behavior of Transformer-based language models. Our results relate excess risk to context frequencies and derive explicit scaling exponents in terms of the Markov order and the Zipf exponent. Further research could investigate other distributional properties that influence these exponents, sharpen the dependence of the statistical lower bound on document length, and quantify the effects of finite precision on interpolation and pooling. Another important question is whether gradient-based training can achieve the required optimization accuracy under the prescribed constraints.

\section*{Acknowledgment}
This paper is supported by the Robotic AI-Scientist Platform of the Chinese Academy of Sciences, the Strategic Priority Research Program of CAS (XDA0480502), and the National Natural Science Foundation of China grants 12288201 and 92570001.

\section*{Declaration of AI usage}
The authors formulated the research problems and developed the main proof ideas for the original analysis. ChatGPT assisted with mathematical discussions, the development of the arbitrary-depth arguments, and preparation of this draft. The new statements and proofs await the authors' review.

\setlength{\bibsep}{7.5pt plus 1pt minus 1pt}

\clearpage
\appendix

\section{Transformer architecture}\label{app:architecture}
We provide further details of the Transformer architecture introduced in Subsection~\ref{subsec:transformer-setup}.

\subsection{Coordinates, embeddings, and normalization}
Fix $V\ge4$, $n,D,H\ge1$, $\ep>0$, and an integer width $d\ge d_0=2V+4$. All parameters are finite real numbers. The coordinate assignments and rotations are fixed.

Write $e_j^{(d)}$ for the $j$th coordinate vector in $\R^d$ and $\iota(a)=a+1$ for the coordinate of token $a\in\mathcal V$. We partition the coordinates as follows.
\begin{center}
\begin{tabular}{@{}lll@{}}
\toprule
Role & Indices & Dimension\\
\midrule
Token coordinates & $1,\ldots,V$ & $V$\\
Logit coordinates & $V+1,\ldots,2V$ & $V$\\
BOS marker & $2V+1$ & $1$\\
Reference coordinate & $2V+2$ & $1$\\
Auxiliary coordinates & $2V+3,\ldots,d-2$ & $d-2V-4$\\
Embedding offsets & $d-1,d$ & $2$\\
\bottomrule
\end{tabular}
\end{center}
There are no auxiliary coordinates at width $d_0$. For a context $w=(w_1,\ldots,w_t)$ and offset magnitude $\gamma\ge1$, define
\begin{align}
 h_j&=e_{\iota(w_j)}^{(d)}+\gamma(e_{d-1}^{(d)}-e_d^{(d)}),
       &&1\le j\le t,\notag\\
 h_0&=e_{2V+1}^{(d)}+\gamma(e_{d-1}^{(d)}-e_d^{(d)}).
 \label{eq-app-embeddings}
\end{align}
Set $h_j^{[0]}=h_j$ for $0\le j\le t$. The beginning-of-sequence (BOS) position $0$ participates in attention and is excluded from the loss.

Let $\one_d$ denote the all-ones vector in $\R^d$. For $x\in\R^d$, define
\begin{equation}\label{eq-app-layernorm}
 \bar x=\frac1d\sum_{j=1}^d x_j,\qquad
 C_d=I_d-\frac1d\one_d\one_d^\top,\qquad
 \LN_d(x)=\frac{C_dx}{\sqrt{\ep+d^{-1}\|C_dx\|_2^2}}.
\end{equation}
Both LayerNorm operations in each block use \eqref{eq-app-layernorm} without a learned scale or shift. The stabilizer $\ep>0$ ensures that the denominator is positive. We rotate the two-dimensional query and key vectors using
\begin{equation}\label{eq-app-rotations}
 R_\theta=\Rot(\theta)=
 \begin{pmatrix}\cos\theta&-\sin\theta\\\sin\theta&\cos\theta\end{pmatrix},
 \qquad \theta\in\R.
\end{equation}
At position $j\in\{0,\ldots,n\}$ we use $R_j$. The identity $R_i^\top R_j=R_{j-i}$ makes the attention score depend on the relative rotation.

\subsection{Attention, feed-forward layer, and output}
In block $b\in\{1,\ldots,D\}$, write $x_i=h_i^{[b-1]}$ and suppress the block index on the parameters and intermediate quantities. For head $h\in\{1,\ldots,H\}$ and positions $0\le j\le i\le t$, define
\begin{equation}\label{eq-app-attention}
 \begin{aligned}
 q_i^h&=R_iW_Q^h\LN_d(x_i),&
 k_j^h&=R_jW_K^h\LN_d(x_j),&
 v_j^h&=W_V^h\LN_d(x_j),\\
 a_{i,j}^h&=\frac{\exp(\langle q_i^h,k_j^h\rangle/\sqrt2)}
 {\sum_{m=0}^i\exp(\langle q_i^h,k_m^h\rangle/\sqrt2)},&
 z_i^h&=\sum_{j=0}^i a_{i,j}^h v_j^h .
 \end{aligned}
\end{equation}
The residual updates are
\begin{align}
 u_i&=x_i+W_O\operatorname{concat}_{h=1}^H z_i^h,\notag\\
 h_i^{[b]}&=u_i+W_2\relu\bigl(W_1\LN_d(u_i)+b_1\bigr)+b_2.
 \label{eq-app-transformer-block}
\end{align}
The matrices and biases have dimensions
\[
 W_Q^h,W_K^h,W_V^h\in\R^{2\times d},\quad
 W_O\in\R^{d\times2H},\quad
 W_1,W_2\in\R^{d\times d},\quad b_1,b_2\in\R^d.
\]
The ReLU acts coordinatewise, and concatenation stacks the two-dimensional outputs in order of head index. Each block uses its own parameters at all positions and for all contexts. Since attention is restricted to $j\le i$, induction on $b$ shows that $h_i^{[b]}$ depends only on positions $0,\ldots,i$. Setting all matrices and biases of a block to zero makes it the identity.

For token $a$, let $o_a=V+\iota(a)=V+a+1$. The final state determines the logits and predictions through the fixed readout
\begin{equation}\label{eq-app-readout}
 \ell_t(w)_a=(h_t^{[D]}(w))_{o_a},\qquad
 f_t(w)_a=\frac{\exp(\ell_t(w)_a)}{\sum_{c\in\mathcal V}\exp(\ell_t(w)_c)}.
\end{equation}
For $w\in X_n$, write $\ell(w)=\ell_{|w|}(w)$ and $f(w)=f_{|w|}(w)$. Varying $\gamma\ge1$ and the block parameters gives the classes $\mathcal L^{D}_{d,n,H}$ and $\mathcal F^{D}_{d,n,H}$, respectively.

\subsection{Parameter count and admissible widths}
Each block allocates $6Hd$ entries for the query, key, and value maps, $2Hd$ for the attention output, and $2d^2+2d$ for the feed-forward matrices and biases. The embedding table (including BOS), the offset vector containing $\gamma$, and the output projection contribute $(V+1)d$, $d$, and $Vd$ entries, respectively, once for the entire network. Counting all allocated entries, including fixed, zero, and tied entries, gives
\[
 \PC_{V,D,H}(d)=2Dd^2+b_{D,H}d,\qquad b_{D,H}=D(8H+2)+2V+2.
\]
For $P\ge \PC_{V,D,H}(d_0)$, solving $\PC_{V,D,H}(d)\le P$ gives the largest admissible width
\begin{equation}\label{eq-eligible}
 \dmax=\left\lfloor\frac{\sqrt{b_{D,H}^2+8DP}-b_{D,H}}{4D}\right\rfloor .
\end{equation}
In particular,
\begin{equation}\label{eq-width-allocation-inequalities}
 \PC_{V,D,H}(\dmax)\le P<\PC_{V,D,H}(\dmax+1).
\end{equation}
Since $2V+2\le d$ for every integer $d\ge d_0$, we have $2Dd^2\le \PC_{V,D,H}(d)\le(8H+5)Dd^2$. Applying these bounds at $\dmax$ and $\dmax+1$ in \eqref{eq-width-allocation-inequalities} gives $\dmax\asymp_H\sqrt{P/D}$ uniformly over feasible $P,V,D$. The classes in \eqref{eq-proper-family} include all integer widths from $d_0$ to $\dmax$. For $D=1$, we write $D_P=d_H(P)=d_{P,1}$.

\section{Auxiliary lemmas for interpolation and estimation}\label{app:encoding}
We construct an injective scalar code for contexts and use it to interpolate conditional distributions in two blocks. We then bound the errors from context selection and probability estimation. Write $(x)_+=\max\{x,0\}$.

\subsection{Injective scalar encoding of contexts}
\begin{lemma}[Injective encoding with LayerNorm]\label{lem:encoder}
Let $n,H\ge1$ and $d\ge d_0$. With $\gamma=1$ and one active attention head, we can choose the first attention update and $\omega\in\R^d$ so that the codes
\begin{equation}\label{eq-scalar-code}
 z_w=\omega^\top\LN_d(u_{|w|}(w)),\qquad w\in X_n,
\end{equation}
are pairwise distinct. The states $u_{|w|}(w)$ have zero logit coordinates and offsets $(1,-1)$. The encoder is independent of the target distributions.
\end{lemma}
\begin{proof}
Set $j_m=2V+1$ and $j_r=2V+2$. By \eqref{eq-app-embeddings}, every initial state has LayerNorm denominator $s_0=\sqrt{\ep+(3-1/d)/d}$. Define
\[
 A_0(z)=\tfrac{s_0}{2}(z_{d-1}-z_d),\quad
 C_0(z)=s_0(z_{j_m}-z_{j_r}),\quad
 T_0(z)=s_0\sum_{a\in\vv}a(z_{\iota(a)}-z_{j_r}).
\]
Coordinate differences cancel the centering in \eqref{eq-app-layernorm}. Thus $(A_0,C_0,T_0)$ returns $(1,0,a)$ on the normalized embedding of token $a$ and $(1,1,0)$ on that of BOS.

The numbers $\cos 0,\ldots,\cos n$ are distinct since $\pi$ is irrational. Set
\begin{equation}\label{eq-prefix-quantitative-scale}
 g_n=\min_{0\le i<j\le n}|\cos i-\cos j|,\qquad
 \lambda=\lambda_{\mathrm{pre}}=\frac{\log(2V(n+1))}{g_n}.
\end{equation}
In the first head take
\[
 W_Q^1z=W_K^1z=2^{1/4}\sqrt{\lambda}\,A_0(z)e_1^{(2)},
 \qquad W_V^1z=(T_0(z),C_0(z))^\top.
\]
Set all other heads to zero. By \eqref{eq-app-rotations}, the score at lag $\ell$ is $\lambda\cos\ell$. Writing $a_\ell=e^{\lambda\cos\ell}$ and $\mathcal Z_t(\lambda)=\sum_{\ell=0}^t a_\ell$, the head output for $w\in\vv^t$ is
\begin{equation}\label{eq-one-head-attention-code}
 z_\lambda(w)=\frac{1}{\mathcal Z_t(\lambda)}
 \left(\sum_{\ell=0}^{t-1}w_{t-\ell}a_\ell,\ a_t\right)^\top.
\end{equation}

We show that the outputs of distinct contexts are separated by at least $q_n=e^{-2\lambda}/[2(n+1)]$ in the maximum norm. For distinct $w,w'\in\vv^t$, put $c_\ell=w_{t-\ell}-w'_{t-\ell}$ and choose $\ell_*$ maximizing $a_\ell$ among the nonzero differences. Since $|c_{\ell_*}|\ge1$ and every other such weight is at most $a_{\ell_*}e^{-\lambda g_n}$,
\[
 \left|\sum_{\ell=0}^{t-1}c_\ell a_\ell\right|
 \ge a_{\ell_*}\bigl(1-(t-1)(V-1)e^{-\lambda g_n}\bigr)
 \ge \tfrac12 e^{-\lambda}.
\]
Dividing by $\mathcal Z_t(\lambda)\le(n+1)e^\lambda$ gives the claim for the first coordinate. For distinct lengths $t,s$, suppose $a_t>a_s$. The BOS weights $b_t=a_t/\mathcal Z_t(\lambda)$ satisfy
\[
 \frac{b_t}{b_s}\ge\frac{e^{\lambda g_n}}{n+1}=2V,\qquad
 b_t\ge\frac{e^{-2\lambda}}{n+1}=2q_n.
\]
Thus $b_t-b_s\ge q_n$.

Choose $W_O$ to copy the two outputs into the initially zero coordinates $j_m,j_r$ at position $t$, leaving all other coordinates unchanged. Then
\begin{equation}\label{eq-one-head-post-attention-state}
 u_w:=u_t(w)=h_t+z_\lambda(w)_1e_{j_m}^{(d)}
                   +z_\lambda(w)_2e_{j_r}^{(d)},
\end{equation}
so the logit coordinates remain zero, the offsets remain $(1,-1)$, and
\begin{equation}\label{eq-prefix-state-separation}
 \|u_w-u_{w'}\|_\infty\ge\|z_\lambda(w)-z_\lambda(w')\|_\infty\ge q_n
 \qquad(w\ne w').
\end{equation}
For $x=\LN_d(u_w)$, the offsets recover every coordinate of $u_w$ via
\[
 (u_w)_i=\frac{2x_i-x_{d-1}-x_d}{x_{d-1}-x_d},
 \qquad x_{d-1}-x_d=\frac{2}{\sigma_d(u_w)}>0,
\]
where $\sigma_d(u)=\sqrt{\ep+d^{-1}\|C_du\|_2^2}$. Hence the normalized states are distinct. Choosing $\omega$ outside the finitely many hyperplanes orthogonal to their pairwise differences proves \eqref{eq-scalar-code}.
\end{proof}

\subsection{Exact grouped interpolation in two blocks}\label{app:grouped-prefix}
Let $d\ge8V$, and recall $G_d,L_d$ from Subsection~\ref{subsec:learning-algorithms}. We now use two consecutive blocks to interpolate strictly positive conditional distributions at up to $G_dL_d$ contexts. The first block assigns each context to a group. The second uses the context code and the group index to retrieve the target logits. The encoder of Lemma~\ref{lem:encoder} leaves $d-2V-4\ge G_d+2$ auxiliary coordinates available. Reserve one coordinate $X$ for the code, one reference coordinate $o$ that stays zero, and $G_d$ coordinates for the group indicator.

\paragraph{First block.}
Let $A\subseteq X_n$ be the set of selected contexts, with $|A|\le G_dL_d$. If $A=\varnothing$, setting all block matrices and biases to zero gives the uniform distribution at every context. We therefore assume $A\ne\varnothing$.

Use the attention construction of Lemma~\ref{lem:encoder} in the first block. For each $w\in X_n$, write $u_w=u_{|w|}(w)$ for the residual state after the attention update and recall that
\[
 z_w=\omega^\top\LN_d(u_w).
\]
The codes $z_w$ are pairwise distinct. Denote the reserved group coordinates by $c_1,\ldots,c_{G_d}$. By construction, the code coordinate $X$, the reference coordinate $o$, the group coordinates and all logit coordinates of $u_w$ are zero.

Sort the selected contexts in increasing order of their codes and divide them into
\[
 G=\left\lceil\frac{|A|}{L_d}\right\rceil\le G_d
\]
consecutive groups $A_1,\ldots,A_G$, each containing $L_d$ contexts except possibly the last. Write $w_{gj}$ for the context occupying position $j$ in group $A_g$.

For each $1\le g<G$, choose a cut $\theta_g$ satisfying
\[
 \max_{w\in A_g}z_w<\theta_g<
 \min_{w\in A_{g+1}}z_w,
 \qquad
 \theta_g\notin\{z_w:w\in X_n\}.
\]
Such cuts exist because $X_n$ is finite and the codes are pairwise distinct. Choose
\[
 0<\delta_g<\min_{w\in X_n}|z_w-\theta_g|
\]
and define
\[
 S_g(z)=
 \frac{(z-\theta_g+\delta_g)_+
       -(z-\theta_g-\delta_g)_+}{2\delta_g}.
\]
For every $w\in X_n$, either $z_w<\theta_g-\delta_g$ or $z_w>\theta_g+\delta_g$. In the first case both ReLU outputs vanish, while in the second their difference equals $2\delta_g$. Consequently,
\[
 S_g(z_w)=\one\{z_w>\theta_g\}.
\]
Each $S_g$ is realized by two rows of $W_1$ equal to $\omega^\top$, with corresponding biases $-\theta_g+\delta_g$ and $-\theta_g-\delta_g$.

For $w\in X_n$, define its group index by
\[
 g(w)=1+\sum_{g=1}^{G-1}S_g(z_w).
\]
In particular, $g(w)=g$ whenever $w\in A_g$. The cuts also assign a group index to every unselected context. The corresponding group indicator satisfies
\[
 e_{g(w)}^{(G)}
 =e_1^{(G)}
 +\sum_{g=1}^{G-1}
 \bigl(e_{g+1}^{(G)}-e_g^{(G)}\bigr)S_g(z_w).
\]
To implement this identity, set the group coordinates of the output bias $b_2$ equal to $e_1^{(G)}$. For each cut $\theta_g$, assign the two corresponding columns of $W_2$ the vectors
\[
 \frac{e_{c_{g+1}}^{(d)}-e_{c_g}^{(d)}}{2\delta_g},
 \qquad
 -\frac{e_{c_{g+1}}^{(d)}-e_{c_g}^{(d)}}{2\delta_g}.
\]
The resulting feed-forward update writes the group indicator into the reserved group coordinates.

Two additional ReLU units copy the scalar code into coordinate $X$ using
\[
 z_w=(z_w)_+-(-z_w)_+.
\]
Specifically, use the rows $\omega^\top$ and $-\omega^\top$ in $W_1$, zero biases and the corresponding output columns $e_X^{(d)}$ and $-e_X^{(d)}$ in $W_2$. Set all remaining feed-forward entries to zero.

Thus the residual state after the first block is
\[
 h_w=u_w+z_we_X^{(d)}+e_{c_{g(w)}}^{(d)}.
\]
The first block uses at most
\[
 2(G-1)+2=2G\le2G_d\le d
\]
ReLU units. The reference coordinate and all logit coordinates remain zero.

\paragraph{Second block.}
Set all attention matrices in the second block to zero, so the residual state before its feed-forward update remains $h_w$. Let
\[
 \eta_w=\left(\ep+\frac1d\|C_dh_w\|_2^2\right)^{-1/2},
 \qquad x_w=\LN_d(h_w).
\]
Since $(h_w)_o=0$, subtracting the normalized reference coordinate cancels the centering term in LayerNorm. In particular,
\[
 (x_w)_X-(x_w)_o=\eta_wz_w,
 \qquad
 (x_w)_{c_g}-(x_w)_o
 =\eta_w\one\{g(w)=g\}.
\]
Define the linear maps
\[
 Z(x)=x_X-x_o,\qquad
 E(x)=(x_{c_1}-x_o,\ldots,x_{c_G}-x_o)^\top.
\]
Then
\[
 Z(x_w)=\eta_wz_w,\qquad
 E(x_w)=\eta_we_{g(w)}^{(G)}.
\]
The positive factor $\eta_w$ is determined entirely by the first block and can therefore be computed before choosing the second-block parameters.

For each group $1\le g\le G$ and position $1\le j\le L_d$, choose an open interval $(a_{gj},b_{gj})$. If position $j$ in group $g$ is occupied by $w_{gj}$, require
\[
 a_{gj}<z_{w_{gj}}<b_{gj},\qquad
 (a_{gj},b_{gj})\cap\{z_w:w\in X_n\}
 =\{z_{w_{gj}}\}.
\]
For an empty position, choose an interval outside the range of all context codes. Choose every endpoint distinct from all context codes and put
\[
 \Delta_*=
 \min_{\substack{w\in X_n\\1\le g\le G\\1\le j\le L_d}}
 \min\{|z_w-a_{gj}|,|z_w-b_{gj}|\}>0.
\]

For every selected context $w\in A$ and token $y\in\vv$, define the target logit
\[
 \lambda_{wy}=\log(VR_w(y)).
\]
All target logits are finite because $R_w\in\Delta_V^\circ$. Choose a common constant
\[
 F>\max_{\substack{w\in A\\y\in\vv}}
 \frac{|\lambda_{wy}|}{\eta_w\Delta_*}
\]
and define
\[
 t_{gjy}=
 \begin{cases}
 \dfrac{\lambda_{w_{gj}y}}{F\eta_{w_{gj}}},
 &\text{if position $j$ in group $g$ is occupied},\\[2mm]
 0,&\text{otherwise}.
 \end{cases}
\]
By construction, $|t_{gjy}|<\Delta_*$ for every $g,j,y$.

We next construct a feed-forward update that retrieves the target logit at each selected context. For $a<b$ and $t\in\R$, define
\begin{equation}\label{eq-four-hinges}
 B(x;a,b,t)=(x-a)_+-(x-a-t)_+
           -(x-b)_++(x-b-t)_+.
\end{equation}
Whenever $|x-a|>|t|$, we have
\[
 (x-a)_+-(x-a-t)_+
 =t\one\{x>a\}.
\]
The same identity holds with $a$ replaced by $b$. Hence, for every context code $z_w$,
\[
 B(z_w;a_{gj},b_{gj},t_{gjy})
 =t_{gjy}\one\{a_{gj}<z_w<b_{gj}\},
\]
for either sign of $t_{gjy}$.

The key observation is that the same four ReLU units can be used across all groups for each fixed position $j$ and token $y$. Define
\[
 \mathbf a_j=(a_{1j},\ldots,a_{Gj})^\top,\qquad
 \mathbf b_j=(b_{1j},\ldots,b_{Gj})^\top,\qquad
 \mathbf t_{jy}=(t_{1jy},\ldots,t_{Gjy})^\top.
\]
For $g=g(w)$, the group indicator gives
\[
 \begin{aligned}
 \mathbf a_j^\top E(x_w)&=\eta_wa_{gj},\\
 \mathbf b_j^\top E(x_w)&=\eta_wb_{gj},\\
 \mathbf t_{jy}^\top E(x_w)&=\eta_wt_{gjy}.
 \end{aligned}
\]
Accordingly, for each $j,y$, choose four rows of $W_1$ corresponding to the linear forms
\[
 \begin{aligned}
 &Z(x)-\mathbf a_j^\top E(x),\\
 &Z(x)-(\mathbf a_j+\mathbf t_{jy})^\top E(x),\\
 &Z(x)-\mathbf b_j^\top E(x),\\
 &Z(x)-(\mathbf b_j+\mathbf t_{jy})^\top E(x).
 \end{aligned}
\]
Set their biases to zero and their output coefficients in the logit coordinate corresponding to $y$ to $F,-F,-F,F$, respectively. By positive homogeneity of ReLU, their total contribution at context $w$ is
\[
 \begin{aligned}
 &F B(\eta_wz_w;\eta_wa_{gj},\eta_wb_{gj},\eta_wt_{gjy})\\
 &\qquad=F\eta_w B(z_w;a_{gj},b_{gj},t_{gjy})\\
 &\qquad=F\eta_wt_{gjy}\one\{a_{gj}<z_w<b_{gj}\}.
 \end{aligned}
\]

If $w=w_{gj}$ is a selected context, exactly one interval in its group contains $z_w$. The corresponding contribution equals
\[
 F\eta_wt_{gjy}=\lambda_{wy}.
\]
If $w\notin A$, its code belongs to none of the intervals in its group, so every contribution vanishes. Summing over $j=1,\ldots,L_d$ gives the final logits
\[
 \ell(w)_y=
 \begin{cases}
 \log(VR_w(y)),&w\in A,\\
 0,&w\notin A.
 \end{cases}
\]

The second block uses four ReLU units for each of the $L_d$ positions and $V$ output tokens, for a total of
\[
 4VL_d=4V\left\lfloor\frac{d}{4V}\right\rfloor\le d.
\]
Since the group indicator selects the appropriate interval endpoints and logit shifts, the number of ReLU units is independent of the number of groups. Applying the vocabulary softmax yields
\[
 f(w)=
 \begin{cases}
 R_w,&w\in A,\\
 \unif,&w\notin A,
 \end{cases}
\]
which proves \eqref{eq-prefix-algorithm-output} for a single batch of at most $G_dL_d$ contexts. Subsection~\ref{app:prefix-depth} shows how to reuse the group coordinates across successive pairs of blocks.

\subsection{Context selection and conditional probability estimation}\label{app:counts}
For $w\in X_n$ and $a\in\vv$, let $C_w$ and $C_{w,a}$ be the counts in Step~1 of Algorithm~\ref{alg:prefix-interpolation}. Define the empirical context mass and the add-one estimate by
\begin{equation}\label{eq-estimate}
 \widehat\mu(w)=\frac{C_w}{nN},\qquad
 \widehat g_w(a)=\frac{C_{w,a}+1}{C_w+V}.
\end{equation}
Each document contributes one context of each length, so $\sum_w C_w=nN$.

\paragraph{Prefix and next-token counts.}
For $w\in\vv^t$, each document independently begins with $w$ with probability $\pi_t(w)=n\mu(w)$. Conditional on which documents begin with $w$, their next tokens are independent with law $g_{\rho,q}(\cdot\mid w)$. Thus
\begin{equation}\label{eq-prefix-counts}
 C_w\sim\operatorname{Binomial}(N,\pi_t(w)),\qquad
 (C_{w,a})_{a\in\vv}\mid C_w=c
 \sim\operatorname{Multinomial}\bigl(c,g_{\rho,q}(\cdot\mid w)\bigr).
\end{equation}
In particular,
\begin{equation}\label{eq-variance}
 \E\widehat\mu(w)=\mu(w),\qquad
 \operatorname{Var}(\widehat\mu(w))=\frac{\mu(w)(1-n\mu(w))}{nN}
 \le\frac{\mu(w)}{nN}.
\end{equation}
For $X\sim\operatorname{Binomial}(m,p)$ with $m\ge0$ and $p>0$, integrating $\E t^X=(1-p+pt)^m$ over $[0,1]$ gives
\begin{equation}\label{eq-binomial-reciprocal}
 \E\frac1{X+1}=\frac{1-(1-p)^{m+1}}{(m+1)p}
 \le\min\left\{1,\frac1{(m+1)p}\right\}.
\end{equation}
Applying this to $C_w$ yields
\begin{equation}\label{eq-reciprocal}
 \mu(w)\E\frac1{C_w+1}\le\min\{\mu(w),(nN)^{-1}\}.
\end{equation}

\paragraph{Selection by empirical mass.}
For a probability distribution $\nu$ on a finite set $X$ and $u\ge1$, define
\begin{equation}\label{eq-stat-functionals}
 S_\nu(u)=\sum_{x\in X}\min\{\nu(x),u^{-1}\}.
\end{equation}
The following bound applies to both prefixes and suffixes.

\begin{lemma}[Selection by empirical mass]\label{lem:selection}
Let $\widehat\nu$ be a random probability distribution on $X$ with $\E\widehat\nu(x)=\nu(x)$ and $\operatorname{Var}(\widehat\nu(x))\le\nu(x)/u$ for every $x$. If $\widehat A_k$ consists of the $k$ points with largest $\widehat\nu$-mass, $1\le k\le |X|$, then
\begin{equation}\label{eq-selection}
 \E\nu(\widehat A_k^c)\le 2\tau_\nu(k)+S_\nu(u).
\end{equation}
\end{lemma}
\begin{proof}
Let $A_k^*$ be a fixed set of $k$ points of largest $\nu$-mass and put $d_x=(\nu(x)-2\widehat\nu(x))_+$. By maximality of $\widehat\nu(\widehat A_k)$,
\[
 \nu(\widehat A_k^c)\le 2\widehat\nu(\widehat A_k^c)+\sum_x d_x
 \le 2\widehat\nu((A_k^*)^c)+\sum_x d_x.
\]
For $\nu(x)>0$, we have $d_x\le\min\{\nu(x),(\widehat\nu(x)-\nu(x))^2/\nu(x)\}$, and $d_x=0$ otherwise. Thus $\E d_x\le\min\{\nu(x),u^{-1}\}$. Taking expectations proves \eqref{eq-selection}.
\end{proof}

For prefixes, take $\nu=\mu$, $\widehat\nu=\widehat\mu$ and $u=nN$ by \eqref{eq-variance}. Break ties as in Step~2 of Algorithm~\ref{alg:prefix-interpolation}. If fewer than $k$ contexts occur, complete $\widehat A_k$ with unobserved contexts. Their add-one estimates are uniform, so the predictions are unchanged.

\paragraph{Conditional probability estimation.}
The following bound appears in \citet[Proposition~4, Eq.~(17)]{MourtadaGaiffas22} and \citet[Eq.~(3) of the full version]{CanonneEtAl23}. We include a proof that covers $c=0$.

\begin{lemma}[KL bound for the add-one estimator]\label{lem:laplace}
Let $(X_a)_{a\in\vv}\sim\operatorname{Multinomial}(c,\nu)$ with $\nu\in\Delta_V$ and $c\ge0$. The estimator $\widetilde\nu(a)=(X_a+1)/(c+V)$ satisfies
\begin{equation}\label{eq-laplace}
 \E\KL(\nu\|\widetilde\nu)\le\log\frac{c+V}{c+1}.
\end{equation}
\end{lemma}
\begin{proof}
For each $a$ with $\nu(a)>0$, the binomial marginal of $X_a$ and \eqref{eq-binomial-reciprocal} give $\nu(a)\E[1/(X_a+1)]\le 1/(c+1)$. Jensen's inequality therefore yields
\[
 \E\KL(\nu\|\widetilde\nu)
 =\sum_{a:\nu(a)>0}\nu(a)\E\log\frac{(c+V)\nu(a)}{X_a+1}
 \le\sum_{a:\nu(a)>0}\nu(a)\log\frac{c+V}{c+1}
 =\log\frac{c+V}{c+1}.
\]
\end{proof}

\section{VC-dimension upper bounds}\label{app:capacity}
We first bound the VC dimension for a fixed pair of tokens and then allow the pair to vary with the context. The latter bound controls simultaneous comparisons in one block. For general depth, we count sign patterns successively across blocks. Subsection~\ref{app:depth-count} also treats the fixed thresholds used in the Markov--Zipf lower bound and derives the cutoff estimate for \eqref{eq-lambda}.

\subsection{VC dimension of pairwise logit comparisons}
We use the comparison class and constants in \eqref{eq-threshold-class}--\eqref{eq-capacity-profile}. The following sign-counting bound includes zero signs, which lets us account for ties between logits.
\begin{lemma}[Goldberg--Jerrum sign count]\label{lem:sign-count}
For $L\ge q\ge1$ real polynomials in $q$ variables, each of degree at most $\delta\ge1$, the number of realized sign vectors in $\{-1,0,1\}^L$ is at most
\[
 \left(\frac{8e\delta L}{q}\right)^q.
\]
\end{lemma}
This is Corollary~2.1 of \citet{GoldbergJerrum95}.

\paragraph{Representing attention by auxiliary variables.}
Fix a one-block Transformer of width $d$. The initial state $h^{\mathrm{init}}(y)$ depends only on the token type $y\in\mathcal V\cup\{\mathrm{BOS}\}$. Write
\[
 q_h(x)=W_Q^h\LN_d(h^{\mathrm{init}}(x)),\qquad
 k_h(y)=W_K^h\LN_d(h^{\mathrm{init}}(y)),
\]
and introduce
\begin{equation}\label{eq-auxiliary-attention}
 \Omega_{h,x,y,\ell}
 =\exp\left(\frac{q_h(x)^\top R_{-\ell}k_h(y)}{\sqrt2}\right)>0,
 \qquad
 \mathbf v_{h,y}=W_V^h\LN_d(h^{\mathrm{init}}(y))\in\R^2,
\end{equation}
for $0\le\ell\le n$. Since $R_t^\top R_j=R_{j-t}$, the exact head output at a prefix of length $t$ is
\begin{equation}\label{eq-rational-attention}
 z_t^h(w)=\frac{\sum_{j=0}^t\Omega_{h,w_t,w_j,t-j}\mathbf v_{h,w_j}}
                   {\sum_{j=0}^t\Omega_{h,w_t,w_j,t-j}},
 \qquad w_0=\mathrm{BOS}.
\end{equation}
We treat the attention weights before normalization, $\Omega_{h,x,y,\ell}$, and the value vectors $\mathbf v_{h,y}$ as independent auxiliary parameters, with $\Omega_{h,x,y,\ell}>0$. The $H$ heads, $U=V+1$ token types, and $n+1$ possible lags give $H(n+1)U^2$ scalar weights and $2HU$ scalar value coordinates. Every Transformer induces an assignment of these variables, so enlarging the parameter space in this way can only increase the number of comparison patterns.

\paragraph{Representing the logit difference.}
For a context $w$ of length $t$, define
\[
 \zeta(w)=\bigl(e_{\iota(w_t)}^{(V)},1,z_t^1(w),\ldots,z_t^H(w)\bigr)
       \in\R^{r_0}.
\]
A single matrix $F_d\in\R^{d\times r_0}$ satisfies $u_t=F_d\zeta(w)$ for all contexts. Its first $V$ columns are $e_1^{(d)},\ldots,e_V^{(d)}$, its next column is $\gamma(e_{d-1}^{(d)}-e_d^{(d)})$, and its remaining $2H$ columns are those of $W_O$. Set
\begin{equation}\label{eq-gram}
 \Gamma=d^{-1}F_d^\top C_dF_d\succeq0,\qquad
 A=W_1C_dF_d,\qquad c=b_1.
\end{equation}
For the two logit coordinates $o_0=V+1$ and $o_1=V+2$, set $e_*=e_{o_1}^{(d)}-e_{o_0}^{(d)}$ and
\[
 \alpha=F_d^\top e_*\in\R^{r_0},\qquad
 v=W_2^\top e_*\in\R^d,\qquad
 \beta=(b_2)_{o_1}-(b_2)_{o_0}.
\]
Since $C_d^\top C_d=C_d$,
\[
 d^{-1}\|C_du_t\|_2^2=\zeta^\top\Gamma\zeta.
\]
Thus the exact logit difference is
\begin{equation}\label{eq-span-output}
 \ell(w)_1-\ell(w)_0=\alpha^\top\zeta+\beta+
 \sum_{i=1}^d v_i\relu\left(
      \frac{A_i\zeta}{\sqrt{\ep+\zeta^\top\Gamma\zeta}}+c_i\right).
\end{equation}
Here $A_i$ is row $i$ of $A$. Since $\ep>0$, the denominator is positive even for singular $\Gamma$.

Count the upper-triangular entries of $\Gamma$, the entries of $A$ and $c$, and the readout triple $(\alpha,v,\beta)$ as independent variables. Including the attention variables gives a total of
\[
 H(n+1)U^2+2HU+\frac{r_0(r_0+1)}2
   +d(r_0+1)+(r_0+d+1)=\kappa_d.
\]
We evaluate the rational expressions and square roots only on assignments induced by Transformers, where $\Omega_{h,x,y,\ell}>0$ and $\Gamma\succeq0$. For the polynomial sign counts we may use the entire auxiliary parameter space.

\paragraph{Reducing the comparisons to polynomial signs.}
Fix $w\in X_n$ of length $t$. Write $z_t^h(w)=T_h/S_h$ as in \eqref{eq-rational-attention}. The denominator $S_h>0$ has degree one in the auxiliary variables, and each component of the numerator $T_h\in\R^2$ has degree at most two. Define
\begin{equation}\label{eq-clear-denominators}
 \mathsf Q=\prod_{h=1}^H S_h>0,\qquad
 \mathsf X=\mathsf Q\zeta,\qquad
 \mathsf Z=\ep\mathsf Q^2+\mathsf X^\top\Gamma\mathsf X>0,
 \qquad \mathsf N_i=A_i\mathsf X.
\end{equation}
After denominators are cleared, $\mathsf X$ is a polynomial vector. Its first $V+1$ entries have degree at most $H$, while the components of $\mathsf Qz_t^h=(\prod_{h'\ne h}S_{h'})T_h$ have degree at most $H+1$. Consequently,
\[
 \deg\mathsf X\le H+1,\qquad
 \deg\mathsf Z\le2H+3,\qquad
 \deg\mathsf N_i\le H+2.
\]
The hidden preactivation equals $\mathsf N_i/\sqrt{\mathsf Z}+c_i$, since $\mathsf Q>0$. Its sign, including equality, is determined by
\begin{equation}\label{eq-hidden-triplet}
 \mathsf N_i,\qquad c_i,\qquad
 \mathsf N_i^2-c_i^2\mathsf Z.
\end{equation}
If $\mathsf N_i$ and $c_i$ have the same nonzero sign, the preactivation has that sign. If their signs are opposite, its sign is $\sign(\mathsf N_i)\sign(\mathsf N_i^2-c_i^2\mathsf Z)$. If either term vanishes, the other determines the sign. The polynomials in \eqref{eq-hidden-triplet} have degree at most $2H+5$. We count a unit as active precisely when its preactivation is positive.

Fix an active set $I\subseteq\{1,\ldots,d\}$ for this prefix. Put
\begin{align*}
 \widetilde\beta_I&=\beta+\sum_{i\in I}v_ic_i,\\
 F_I&=\alpha^\top\mathsf X+\mathsf Q\widetilde\beta_I,\qquad
 G_I=\mathsf Q\sum_{i\in I}v_i\mathsf N_i.
\end{align*}
Substitution in \eqref{eq-span-output} gives
\begin{equation}\label{eq-threshold-radical}
 \ell(w)_1-\ell(w)_0
 =\frac{F_I\sqrt{\mathsf Z}+G_I}{\mathsf Q\sqrt{\mathsf Z}}.
\end{equation}
Since the denominator is positive, the output sign is determined by
\begin{equation}\label{eq-output-triplet}
 G_I,\qquad F_I,\qquad G_I^2-F_I^2\mathsf Z.
\end{equation}
The same sign test as in \eqref{eq-hidden-triplet} applies, including the case of equality. The degrees satisfy
\[
 \deg F_I\le H+2,\qquad \deg G_I\le2H+3,\qquad
 \deg(G_I^2-F_I^2\mathsf Z)\le4H+7<\Delta_{\mathrm{cap}}.
\]

\paragraph{Counting comparison patterns.}
For $m\ge1$, define the growth function
\[
 \Pi_{P,n,H}(m)
 =\max_{(w_1,\ldots,w_m)\in X_n^m}
 \left|
 \left\{
 \bigl(\one\{\ell(w_i)_1\ge\ell(w_i)_0\}\bigr)_{i=1}^m
 :\ell\in\Fam
 \right\}
 \right|.
\]
Set
\[
 C_{\mathrm{count}}=128\Delta_{\mathrm{cap}}(D_P+1).
\]
For $m\ge\kappa$, we claim
\begin{equation}\label{eq-growth}
 \Pi_{P,n,H}(m)\le(D_P-d_0+1)
       \left(C_{\mathrm{count}}\frac m\kappa\right)^{2\kappa}.
\end{equation}
Fix $m$ contexts and an admissible width $d\le D_P$. Add $\kappa-\kappa_d$ unused variables so that the number of variables is $\kappa$ for every width.

Across these contexts, the $3dm$ polynomials in \eqref{eq-hidden-triplet} have degree at most $\Delta_{\mathrm{cap}}$. Lemma~\ref{lem:sign-count} bounds the number of sign patterns by
\[
 \left(24e\Delta_{\mathrm{cap}}d\frac m\kappa\right)^\kappa.
\]
Each pattern fixes the active set at every context. For these active sets, the $3m$ output polynomials in \eqref{eq-output-triplet} have at most
\[
 \left(24e\Delta_{\mathrm{cap}}\frac m\kappa\right)^\kappa
\]
sign patterns over $\R^\kappa$.

Since $24ed$ and $24e$ are both at most $128(D_P+1)$, multiplying the two bounds gives at most $(C_{\mathrm{count}}m/\kappa)^{2\kappa}$ patterns at width $d$. Summing over the $D_P-d_0+1$ admissible widths proves \eqref{eq-growth}.

\begin{proof}[Proof of Theorem~\ref{thm:vc}]
Let
\[
 L=\left\lceil\log_2(16C_{\mathrm{count}})\right\rceil,
 \qquad m_*=16\kappa L=C_H^{\mathrm{VC}}(P,n).
\]
Then $m_*\ge\kappa$ and \eqref{eq-growth} gives
\begin{align*}
 \log_2\Pi_{P,n,H}(m_*)
 &\le\log_2(D_P+1)+2\kappa(\log_2C_{\mathrm{count}}+4+\log_2 L)\\
 &\le\kappa+4\kappa L<m_*.
\end{align*}
Here we used $\log_2(D_P+1)\le D_P\le\kappa$, $\log_2C_{\mathrm{count}}+4\le L$, and $\log_2 L\le L$. Thus no set of $m_*$ contexts is shattered. Since the domain has size $M_n$, this proves \eqref{eq-vc-bound}.

For a fixed ordered pair $(y,x)$ and a prescribed $c_{y,x}>0$, take $e_*=e_{o_y}^{(d)}-e_{o_x}^{(d)}$ and $\beta=(b_2)_{o_y}-(b_2)_{o_x}-\log c_{y,x}$. Then \eqref{eq-span-output} represents $\ell(w)_y-\ell(w)_x-\log c_{y,x}$ without changing the degrees or the number of variables. The same VC bound holds for this comparison, with ties assigned to the positive class.

Finally, $r_0=V+1+2H$ gives
\[
 \kappa=O_V(H D_P+H(n+1)+H^2),\qquad
 L=O(\log((H+1)(D_P+1))).
\]
Substituting into $m_*=16\kappa L$ and using $D_P\le\sqrt P$ gives the stated orders.
\end{proof}

\subsection{VC dimension of token-dependent comparisons}
To compare several token pairs at the same context, fix a positive threshold ratio $c_{y,x}$ for each ordered pair of distinct tokens and write $\mathbf c=(c_{y,x})_{y\ne x}$. Taking $c_{y,x}=1$ for every pair recovers the unshifted logit comparisons.

For $1\le r\le n$, replacing $n$ by $r$ in \eqref{eq-capacity-profile} gives $C_H^{\mathrm{VC}}(P,r)$. Thus the quantity $b_{P,r}$ in Subsection~\ref{subsec:uniform-depth} is
\begin{equation}\label{eq:all-pair-dimensional-bound}
 b_{P,r}=\max\{1,\lceil3C_H^{\mathrm{VC}}(P,r)\rceil\}.
\end{equation}

\begin{lemma}[All-token comparison bound]\label{lem:markov-allpairs}
For $P\ge \PC_{V,1,H}(d_0)$, let
\[
 \mathcal H_{P,r}(\mathbf c)=
 \left\{(w,y,x)\mapsto\one\{\ell(w)_y-\ell(w)_x\ge\log c_{y,x}\}:
                   \ell\in\mathcal L_{\le P,r,H}\right\},
\]
where $w\in X_r$ and $y,x\in\vv$ with $y\ne x$. Then
\begin{equation}\label{eq-markov-allpairs-vc}
 \VCdim(\mathcal H_{P,r}(\mathbf c))\le3C_H^{\mathrm{VC}}(P,r)\le b_{P,r}.
\end{equation}
\end{lemma}
\begin{proof}
Apply \eqref{eq-capacity-profile} and \eqref{eq-span-output} with $n=r$. Write $U=V+1$ and $R_0=U+2H$. The attention variables, $\Gamma$, $A$, and $c$ are common to all output tokens. For each token $a$ introduce the readout triple $(\eta_a,v_a,\beta_a)$ obtained by taking $e_*=e_{o_a}^{(d)}$ and $\beta_a=(b_2)_{o_a}$. For a query $(w,y,x)$ use the triple
\[
 (\eta_y-\eta_x,\ v_y-v_x,\ \beta_y-\beta_x-\log c_{y,x})
\]
in \eqref{eq-span-output}. The total coordinate count is
\begin{align*}
 \kappa_d^*&=H(r+1)U^2+2HU+\frac{R_0(R_0+1)}2
                  +d(R_0+1)+V(R_0+d+1)\\
 &\le3\kappa_d.
\end{align*}
For the inequality, put $G=R_0(R_0+1)/2$ and use $V(R_0+d+1)\le2G+d(R_0+1)$, since $V\le R_0$.

The prescribed pairs and thresholds add no variables. The hidden polynomials are unchanged, and the output polynomials still have degree at most $\Delta_{\mathrm{cap}}=4H+8$. Let $\Pi_*(m)$ be the growth function of $\mathcal H_{P,r}(\mathbf c)$. Adding unused variables to reach $q=3\kappa_{D_P}$ at every width and repeating the proof of \eqref{eq-growth} gives, for $m\ge q$,
\[
 \Pi_*(m)\le(D_P-d_0+1)\left(128\Delta_{\mathrm{cap}}(D_P+1)\frac mq\right)^{2q}.
\]
The prefactor counts the $D_P-d_0+1$ admissible widths. With
\[
 J_0=\left\lceil\log_2(2048\Delta_{\mathrm{cap}}(D_P+1))\right\rceil,
 \qquad m_*=16qJ_0,
\]
the same calculation as in the proof of Theorem~\ref{thm:vc} yields $\log_2\Pi_*(m_*)<m_*$. Since $m_*=3C_H^{\mathrm{VC}}(P,r)$, this proves \eqref{eq-markov-allpairs-vc}.
\end{proof}

\subsection{Proof of Proposition~\ref{prop:depth-count}}\label{app:depth-count}
We allow a different set of at most $l=\lfloor V/2\rfloor$ distinct ordered token pairs at each of $j$ distinct prefixes of length $n$. For each ordered pair $(y,x)$, fix a threshold $t_{yx}=\log c_{y,x}$ with $c_{y,x}>0$. We count the patterns of the $m\le jl$ prescribed comparisons
\[
 \ell(w)_y-\ell(w)_x\ge t_{yx}.
\]
Taking all $l$ pairs $(2i+1,2i)$ at every prefix and setting all thresholds to zero gives the comparisons in Proposition~\ref{prop:depth-count}.

\paragraph{One block.}
By Lemma~\ref{lem:markov-allpairs} with $r=n$, the comparison class has VC dimension at most $b_{P,n}=b_*$. The $m$ triples $(w,y,x)$ are distinct, so Sauer's lemma \citep{Sauer72} bounds the logarithm of the number of patterns by
\[
 b_*\log(em/b_*)\le\chi m,\qquad m\ge64b_*.
\]
Setting $m=jl$ proves Proposition~\ref{prop:depth-count}\textup{(i)}.

\paragraph{Arbitrary depth.}
Fix an admissible width and the $j$ input prefixes. The network allocates at most $\lfloor P\rfloor$ scalar entries. For each input, block, and position, introduce auxiliary variables for all attention probabilities and for the reciprocals of the two LayerNorm denominators. The causal mask requires at most $H(n+1)^2$ attention probabilities per input and block. Adding $2(n+1)$ reciprocal denominators gives at most $q_j$ variables in total. Every forward pass corresponds to an assignment of these variables.

Fix the ReLU signs in all preceding blocks. Suppose the incoming residual coordinates are polynomials of degree at most $u$. Multiplication by the first reciprocal denominator, the value projection, attention weighting, and the output projection increase the degree by at most four in total. The second reciprocal denominator and the two feed-forward matrices add at most three more. Since the input embeddings have degree at most one, induction gives a degree bound of $7D+1$ for every ReLU preactivation and every final difference $\ell(w)_y-\ell(w)_x-\log c_{y,x}$ on each branch. Subtracting the fixed threshold changes only the constant term. All comparisons at the same prefix share the same auxiliary variables.

Each of the $D$ blocks requires at most $j(n+1)\dmax$ ReLU sign tests. The final stage uses $m\le jl\le j(n+1)\dmax$ sign tests. Add unused variables to reach $q_j$ variables and, where needed, append zero polynomials to reach at least $q_j$ sign tests. At each stage, Lemma~\ref{lem:sign-count} bounds the number of extensions of any preceding sign pattern by
\[
 \left[8e(7D+1)\left(1+\frac{j(n+1)\dmax}{q_j}\right)\right]^{q_j}.
\]
Multiplying over the $D+1$ stages, summing over admissible widths and taking logarithms gives $U_D(j)$. For fixed $n,H,D$, we have $q_j=O_{n,H,D}(P+j)$. Since $j\le V^n$ and $V\le\dmax\le\sqrt P$, the logarithmic factor in $U_D(j)$ is $O_n(\log(P+2))$. This proves Proposition~\ref{prop:depth-count}\textup{(ii)}.

\paragraph{Fixed thresholds at length $r$.}
Let $\Pi$ be the number of patterns for $m$ prescribed comparisons on $j$ distinct prefixes of length $r\le n$, with at most $l$ pairs per prefix. By causality, only positions $0,\ldots,r$ enter the computation. Replacing $n$ by $r$ in the preceding bounds gives
\begin{equation}\label{eq:fixed-threshold-count}
 \log\Pi\le U_{D,r}(j),\qquad
 \log\Pi\le\chi m\quad\text{if }D=1\text{ and }m\ge64b_{P,r}.
\end{equation}

\paragraph{Cutoff for the approximation lower bound.}
The cutoff $\mcut$ in \eqref{eq-lambda} specifies how many prefixes suffice for the counting argument in Subsection~\ref{app:weighted}. If $\mcut>K_n$, then $A_\rho(\mcut)=0$. Otherwise, for every $\mcut\le j\le K_n$, the bounds below allow us to force errors on a fixed fraction of the comparisons.

For $D=1$, the two terms in the minimum in \eqref{eq-lambda} correspond to comparing one pair or all $l$ pairs at each prefix. When $j\ge64b$, Theorem~\ref{thm:vc} and Sauer's lemma bound the number of patterns for the pair $(1,0)$ by $(ej/b)^b\le\exp(\chi j)$. When $jl\ge64b_*$, Proposition~\ref{prop:depth-count}\textup{(i)} gives $\log\Pi_1(j)\le\chi jl$.

For $D\ge2$, the ratio $U_D(j)/j$ is nonincreasing in $j$. Indeed, $q_j/j$ decreases, and $x\mapsto x\log(c(1+a/x))$ is increasing on $x>0$ for $c\ge1$ and $a\ge0$. Thus $U_D(j)\le\chi jl$ holds for every $\mcut\le j\le K_n$ whenever $\mcut\le K_n$.

To estimate the cutoff for $D\ge2$, set $\ell_P=\log(2+\sqrt P/V)$ and $j_0=\lceil A P\ell_P/V\rceil$ with $A\ge1$. If $j_0>V^n$, then \eqref{eq-lambda} gives $\mcut\le K_n+1\le j_0$. Otherwise, $j_0\le V^n$ implies $\sqrt P/V\le V^{(n-1)/2}$ and hence $\ell_P=O_n(\log V)$. For fixed $A$ and sufficiently large $V$, we have $q_{j_0}\asymp P$ and $j_0\dmax/q_{j_0}\le C A\ell_P\sqrt P/V$. Substituting these estimates gives
\[
 \frac{U_D(j_0)}{j_0 l}
 \lesssim_{n,H,D}
 \frac{\log(2+C A\ell_P\sqrt P/V)}{A\ell_P}
 \lesssim_{n,H,D}\frac{1+\log(2+A)}{A}.
\]
Choose $A$ large enough that the last bound is at most $\chi$ and $j_0l\ge64$. For the remaining bounded values of $V$, increase $A$ until $j_0>V^n$. By monotonicity, this preserves the bound wherever $j_0\le V^n$. We conclude that
\[
 \mcut\le\left\lceil C_{n,H,D}\frac{P}{V}\log\left(2+\frac{\sqrt P}{V}\right)\right\rceil
 \qquad(D\ge2).
\]

\section{Excess risk for general distributions}\label{app:general-bounds}

We first prove the interpolation result in Proposition~\ref{prop:prefix-representation}. Subsections~\ref{app:weighted}--\ref{app:upper} establish the fixed-$\rho$ bounds in Theorem~\ref{thm:main}.

\subsection{Proof of Proposition~\ref{prop:prefix-representation}}\label{app:prefix-depth}

The key step is to preserve a distinct scalar code for each context as successive blocks update the logits. We give the construction at a fixed width $d$ and then take $d=\dmax$.

\begin{lemma}[Sparse interpolation at arbitrary depth]\label{lem:prefix-depth}
Let $D,H\ge1$, $d\ge d_0$ and $A\subseteq X_n$ with $|A|\le J_D(d)$. For any choice of $R_w\in\Delta_V^\circ$ for $w\in A$, there exists $f\in\mathcal F^{D}_{d,n,H}$ with at most one active attention head, located in the first block, such that
\begin{equation}\label{eq-prefix-interpolation}
 f(w)=\begin{cases} R_w,&w\in A,\\ \unif,&w\notin A.\end{cases}
\end{equation}
For every $P\ge \PC_{V,D,H}(d_0)$,
\begin{equation}\label{eq:prefix-capacity-order}
 J_D(\dmax)\asymp_H
 \begin{cases}
 \sqrt P,&D=1,\\
 P/V,&D\ge2.
 \end{cases}
\end{equation}
\end{lemma}
\begin{proof}
For $w\in A$, set $\lambda_w=(\log(VR_w(a)))_{a\in\vv}$, and set $\lambda_w=0$ for $w\notin A$. We construct the encoder before choosing $A$ or the target logits.

Use the head from Lemma~\ref{lem:encoder} in the first block and set all other attention outputs to zero. The vectors $z_\lambda(w)$ in \eqref{eq-one-head-attention-code} are pairwise distinct. A linear combination $x_w$ of their two coordinates therefore separates all contexts in $X_n$, since each pair excludes only one line of coefficients. We read $x_w$ from the unnormalized residual state in \eqref{eq-one-head-post-attention-state}. Every feed-forward update preserves these two coordinates and the offsets $1,-1$.

\paragraph{Reading the code after normalization.}
For a residual state $h$ let $y=\LN_d(h)$ and let $\sigma=\sigma_d(h)>0$ be its normalization denominator. Then
\[
 y_i-\frac{y_{d-1}+y_d}{2}=\frac{h_i}{\sigma},\qquad
 \frac{y_{d-1}-y_d}{2}=\frac1{\sigma}.
\]
For any threshold $b$, a linear form in $y$ therefore gives $z=(x_w-b)/\sigma$. Previous updates can change $\sigma$ but preserve the sign of $z$. If $b$ avoids all codes, we can choose $F>0$ large enough that
\[
 (Fz)_+-(Fz-1)_+=\one\{x_w>b\}
\]
at every context, since $X_n$ is finite.

\paragraph{One batch per block.}
Suppose $|A|\le D\lfloor d/3\rfloor$. Assign each selected context to one block, with at most $\lfloor d/3\rfloor$ contexts per block. Choose $0<\delta<\frac12\min_{v\ne w}|x_v-x_w|$. For each $v$ in the current batch, apply three ReLUs to $(x_w-x_v+\eta)/\sigma$ with $\eta=\delta,0,-\delta$. The linear combination with coefficients $1,-2,1$ equals $\delta/\sigma$ at $v$ and zero elsewhere. Denote the current denominator at $v$ by $\sigma_v$. Multiplying the combination by $\sigma_v\lambda_v/\delta$ adds precisely the requested logits at $v$ and leaves the logits at all other contexts unchanged.

\paragraph{One batch per pair of blocks.}
Otherwise, \eqref{eq:serial-prefix-capacity} implies $d\ge8V$ and $|A|\le\lfloor D/2\rfloor G_d L_d$. We can reserve $G_d$ initially zero coordinates because $2V+4+G_d\le d$. Assign at most $G_dL_d$ selected contexts to each disjoint pair of consecutive blocks. Within each batch, sort the contexts by code and divide them into at most $G_d$ consecutive groups of size at most $L_d$. In the ordered list of \emph{all} context codes, place each cut midway between the last selected code of one group and the next code in the list. The cuts avoid all codes and assign a group even to contexts outside the batch.

Write $e_g$ for the basis vector of group $g$. With cuts $b_1<\cdots<b_{G-1}$ for a batch of $G\le G_d$ groups, the indicator at code $x$ is
\[
 I(x)=e_1+\sum_{g=1}^{G-1}(e_{g+1}-e_g)\one\{x>b_g\}.
\]
The first block of each pair adds $I_{\mathrm{new}}(x_w)-I_{\mathrm{old}}(x_w)$ to the reserved coordinates, starting with $I_{\mathrm{old}}=0$. It recomputes both indicators from the preserved code using their respective cuts and the current normalization denominator. Each step uses two ReLUs, so the update needs at most $4(G_d-1)$ units and an output bias.

The second block reads both the code and the group indicator up to the common factor $1/\sigma$. For each location within a group and each output token $a$, use the four ReLUs in \eqref{eq-four-hinges}. As in Subsection~\ref{app:grouped-prefix}, the indicator selects an interval containing only the prescribed code $x_v$ and a shift $\lambda_v(a)\sigma_v/F$. Use zero shifts for empty locations. The preceding blocks determine every $\sigma_v$, so we can choose a common $F$ that makes all shifts smaller in magnitude than the minimum distance from a code to an endpoint. At $v$, positive homogeneity gives the output $\lambda_v(a)/F$ before the final multiplication by $F$. The output is zero at every other code in the group. This construction uses $4VL_d\le d$ units and preserves the group coordinates.

In both constructions the batches are disjoint. Setting unused blocks to the identity and applying softmax proves \eqref{eq-prefix-interpolation}. To make the construction measurable, fix the codes and their order in advance, choose intervals from the gaps between codes, and take the least positive integer satisfying each scale constraint.

\paragraph{Interpolation budget.}
Set $d=\dmax$. By \eqref{eq-allocation} and \eqref{eq-width-allocation-inequalities},
\begin{equation}\label{eq:proof-width-budget}
 2Dd^2\le \PC_{V,D,H}(d)\le P<\PC_{V,D,H}(d+1)
 \le (8H+5)D(d+1)^2\le4(8H+5)Dd^2.
\end{equation}
For $D=1$, $J_1(d)=\lfloor d/3\rfloor\asymp d\asymp_H\sqrt P$. Suppose $D\ge2$. If $d\ge8V$, then $\lfloor D/2\rfloor\ge D/3$, $G_d\ge d/8$ and $L_d\ge d/(8V)$. In particular,
\[
 \frac{Dd^2}{192V}\le\lfloor D/2\rfloor G_dL_d\le\frac{Dd^2}{32V}.
\]
The single-block term is at most $Dd/3\le Dd^2/(24V)$ in this range. If $d<8V$, only the single-block term is available. Since $2V+4\le d<8V$, we have
\[
 J_D(d)=D\lfloor d/3\rfloor\asymp Dd\asymp Dd^2/V.
\]
Thus $J_D(d)\asymp Dd^2/V\asymp_H P/V$ for every $D\ge2$, proving \eqref{eq:prefix-capacity-order}.
\end{proof}

\Needspace{10\baselineskip}
\begin{proof}[Proof of Proposition~\ref{prop:prefix-representation}]
Set $d=\dmax$ and $j=j_{P,D}$. This width is feasible by \eqref{eq-width-allocation-inequalities}. Since $|A|\le j\le J_D(d)$, Lemma~\ref{lem:prefix-depth} gives the required Transformer with at most one active attention head. Each selected context belongs to exactly one batch, so its final logits are $\log(VR_w)$. Applying softmax gives
\[
 f(w)_a=\frac{VR_w(a)}{\sum_{b\in\vv}VR_w(b)}=R_w(a).
\]
At every other context the logits remain zero, giving $f(w)=\unif$. This also covers $A=\varnothing$. Taking the minimum with $M_n$ in \eqref{eq:prefix-capacity-order} proves the stated order of $j$.

We now check the two choices of $A$ and $R_w$ in Algorithm~\ref{alg:prefix-interpolation}. Let $O=\{w\in X_n:C_w>0\}$. Each document contributes one context of each length, so
\[
 |O|\le\sum_{w\in X_n}C_w=nN.
\]
Step~2 therefore gives $|A|=\min\{j,|O|\}\le\min\{j,nN\}$ in the sample-only case. In the $\rho$-informed case, all $M_n$ contexts have positive probability and $j\le M_n$, so the algorithm selects exactly $j$ contexts.

For a selected context $w$ of length $t<n$ in the $\rho$-informed case, full support of $\rho$ gives $\pi_{t+1}(wa)>0$ for every $a$ and $\sum_a\pi_{t+1}(wa)=\pi_t(w)$. All other targets have positive numerators $C_{w,a}+1$ summing to $C_w+V$, even when $C_w=0$. Hence every target in Step~3 lies in $\Delta_V^\circ$. Step~4 applies the construction above to these targets. The fixed tie order and the measurable choices in Lemma~\ref{lem:prefix-depth} give measurable outputs in both cases.
\end{proof}

\subsection{Approximation lower bound}\label{app:weighted}

We construct final conditional distributions that force errors on a fixed fraction of the comparisons among the most probable prefixes. We first recall the counting argument for binary labels.

\begin{lemma}[Hamming separation]\label{lem:hamming}
Let a binary class have VC dimension at most $b$, where $b\ge1$ is an integer. On any $m\ge64b$ distinct points, there is a binary labeling that disagrees with every function in the class on more than $m/4$ points.
\end{lemma}
\begin{proof}
The Sauer trace bound \citep{Sauer72} gives at most $(em/b)^b$ restrictions. A Hamming ball of radius $\lfloor m/4\rfloor$ has at most $\exp(mh(1/4))$ elements, where $h(u)=-u\log u-(1-u)\log(1-u)$. For instance, substitute $x=1/3$ in $(1+x)^m$ and use $x^j\ge x^{\lfloor m/4\rfloor}$ for $j\le\lfloor m/4\rfloor$.
For $m/b\ge64$,
\[
 \frac{b}{m}\log\frac{em}{b}+h(1/4)
 \le\frac{\log(64e)}{64}+h(1/4)<\log2.
\]
Thus the union of the Hamming balls of radius $\lfloor m/4\rfloor$ centered at all class restrictions contains at most
\[
 \left(\frac{em}{b}\right)^b\exp(mh(1/4))<2^m
\]
elements. Hence there exists a binary labeling outside this union, whose Hamming distance from every class restriction is greater than $m/4$.
\end{proof}

\begin{proposition}[Approximation lower bound]\label{prop:capacitylower}
Under the assumptions of Theorem~\ref{thm:main}, there exists a single family $q=(q_v)_{v\in\vv^n}$ such that every $f\in\Fd$ satisfies
\[
 \mathcal E_{\rho,q}(f)\ge\frac{\log 2}{4n}A_\rho(\mcut).
\]
\end{proposition}
\begin{proof}
Order the length-$n$ prefixes $v_1,\ldots,v_{K_n}$ so that $\rho(v_i)=\rho_{(i)}$ and write $m=\mcut$. If $m>K_n$, then $A_\rho(m)=0$ and the claim is immediate. Otherwise, at each prefix compare the logits of the $l'=\lfloor V/2\rfloor$ disjoint token pairs from Proposition~\ref{prop:depth-count}. In the special case $D=1$ and $m=64b$, use only the comparison $\ell(v)_1\ge\ell(v)_0$ and put $l'=1$.

By the cutoff argument in Subsection~\ref{app:depth-count}, $ml'\ge64$ and the number of comparison patterns on $v_1,\ldots,v_j$ is at most $\exp(\chi jl')$ for every $m\le j\le K_n$.

Independently at each prefix and for each pair, choose one of the two tokens with equal probability. Assign the chosen token mass $1/l'$ and the other token mass zero. Give any unpaired token mass zero. For a fixed $j\ge m$, the Hamming ball estimate in Lemma~\ref{lem:hamming} bounds the probability that some realizable pattern makes at most $jl'/4$ errors by $\exp(-cjl')$, where
\[
 c=\log2-h(1/4)-\chi>1/20.
\]
The probability of this event for at least one initial segment is at most
\[
 \sum_{j\ge m}\exp(-cjl')
 \le \frac{\exp(-64/20)}{1-\exp(-1/20)}<1 .
\]
Fix a labeling outside this union. When a comparison is incorrect, the Transformer assigns the chosen token probability at most $1/2$ conditional on its pair. Since the pair has target mass $1/l'$, the KL chain rule gives a loss of at least $(\log2)/l'$ per error. Write $a_i=\KL(q_{v_i}\|f(v_i))$. Every $f$ satisfies $\sum_{i\le j}a_i\ge j(\log2)/4$ for all $m\le j\le K_n$. Summation by parts with $\rho_{(K_n+1)}=0$ gives
\[
 \sum_{i=1}^{K_n}\rho_{(i)}a_i
 =\sum_{j=1}^{K_n}(\rho_{(j)}-\rho_{(j+1)})\sum_{i=1}^j a_i
 \ge\frac{\log2}{4}\sum_{j=m}^{K_n}j(\rho_{(j)}-\rho_{(j+1)})
 =\frac{\log2}{4}A_\rho(m).
\]
Since $\mu(v)=\rho(v)/n$ for $|v|=n$, the claim follows from \eqref{eq-excess}. The same $q$ works for every realization of a randomized learning rule.
\end{proof}

\subsection{Statistical lower bound}\label{app:statistical}

Let $\psi(x)=\log(1+V/(1+x))$. By \eqref{eq-prefix-profile}, $\Phi_N(\rho)=\sum_v\rho(v)\psi(N\rho(v))$. Fix a prefix $v\in\vv^n$ and write $x=N\rho(v)$ for its expected number of occurrences. We choose a prior on $q_v$ under which every estimate incurs expected KL loss at least $\psi(x)/256$. The priors are independent across prefixes. Conditional on the first $n$ tokens of every training document, the likelihood factors over prefixes, so only the final tokens observed at $v$ provide information about $q_v$.

We use $\TV(\nu_1,\nu_2)=\frac12\sum_y|\nu_1(y)-\nu_2(y)|$ and Pinsker's inequality $\KL(\nu_1\|\nu_2)\ge2\TV(\nu_1,\nu_2)^2$ \citep[Lemma~11.6.1]{CoverThomas06}.

\paragraph{Frequent prefixes ($x\ge V/4$).}
We use a hypercube testing argument \citep{Yu97}. Set $\delta^2=\min\{1,V/x\}/16$. In each of $\lfloor V/2\rfloor$ disjoint pairs, assign the masses $(1+\delta)/V$ and $(1-\delta)/V$ in independent, uniformly random order. An unpaired token has mass $1/V$. Fix one pair at $v$ and condition on all other signs at $v$ and all distributions $q_{v'}$ with $v'\ne v$. The two possible orderings give training-sample laws with KL divergence
\[
 \frac{2x\delta}{V}\log\frac{1+\delta}{1-\delta}
 \le\frac{4x\delta^2}{V(1-\delta)}\le\frac13 .
\]
By Pinsker's inequality, the total variation distance between these laws is at most $\sqrt{1/6}<5/12$. With equal prior probabilities, the average error of any test is at least half of one minus this distance, hence at least $7/24$. In particular this applies to the ordering of the two estimated probabilities, breaking ties by token index. An incorrect ordering changes the conditional probability within the pair by at least $\delta/2$. The pair has mass $2/V$, so the KL chain rule and Pinsker's inequality give a loss of at least $\delta^2/V$ per error. Since $\lfloor V/2\rfloor/V\ge2/5$, the expected KL loss at $v$ is at least
\[
 \frac{7}{960}\min\{1,V/x\}\ge\frac{\psi(x)}{256},
\]
where $\psi(x)\le(\log 5)\min\{1,V/x\}$ in this range.

\paragraph{Rare prefixes ($x<V/4$).}
Choose a $k$-element subset of $\vv$ uniformly at random, where $k=\max\{2,\lceil2x\rceil\}$, and let $q_v$ be uniform on this subset. Let $U$ be the number of distinct final tokens observed at $v$. Given the sample, the posterior is uniform over all $k$-element sets containing the $U$ observed tokens. Its mean distribution $\bar q_v$ assigns mass $1/k$ to each observed token and divides the remaining mass equally among the $V-U$ unseen tokens.

For any estimate $h$ based on the sample and independent randomness, expanding the logarithm gives
\[
 \E[\KL(q_v\|h)\mid\mathcal D_N,h]
 =\E[\KL(q_v\|\bar q_v)\mid\mathcal D_N]+\KL(\bar q_v\|h).
\]
Thus the posterior mean minimizes the conditional expected loss. When $U<k$, its loss is
\begin{equation}\label{eq:posterior-unseen}
 \E[\KL(q_v\|\bar q_v)\mid\mathcal D_N]
 =\left(1-\frac Uk\right)\log\frac{V-U}{k-U}
 \ge\left(1-\frac Uk\right)\log\frac Vk.
\end{equation}
When $U=k$, the loss and the lower bound are both zero. Since $\E U\le x\le k/2$, averaging gives a loss of at least $\frac12\log(V/k)$. The assumptions $V\ge4$ and $x<V/4$ imply $k\le3V/5$ and $k\le2(1+x)$. Hence $\psi(x)\le\log(1+2V/k)\le4\log(V/k)$, which yields the claimed bound.

\paragraph{Combining the lower bounds.}
The worst-case risk is at least the average risk under the product prior. Summing the conditional lower bounds with weights $\mu(v)=\rho(v)/n$ gives $\Phi_N(\rho)/(256n)$ even when $\rho$ is known. Together with Proposition~\ref{prop:capacitylower}, this yields
\[
 \Rhod\ge\max\left\{\frac{\Phi_N(\rho)}{256n},\ \frac{\log 2}{4n}A_\rho(\mcut)\right\},
\]
which implies \eqref{eq-lower} since the maximum is at least the arithmetic mean.

\subsection{Upper bounds in Theorem~\ref{thm:main}}\label{app:upper}

Fix $q$ and set $j=j_{P,D}$. For each $w\in X_n$, write $g_w=g_{\rho,q}(\cdot\mid w)$ and $x_w=N\pi_{|w|}(w)=nN\mu(w)$. To account for the dependence between selection and estimation, first define the add-one estimate $\widehat g_w$ in \eqref{eq-estimate} at every context, including those that will be omitted. The conditional law in \eqref{eq-prefix-counts} and Lemma~\ref{lem:laplace} give
\[
 \E\bigl[\KL(g_w\|\widehat g_w)\mid C_w=c\bigr]
 \le \log\left(1+\frac{V-1}{c+1}\right).
\]
Jensen's inequality and \eqref{eq-reciprocal} therefore give
\begin{equation}\label{eq-prefix-bounds}
 \E\KL(g_w\|\widehat g_w)
 \le\log\bigl(1+(V-1)\min\{1,x_w^{-1}\}\bigr)
 \le 2\psi(x_w),
\end{equation}
where $\psi(x)=\log(1+V/(1+x))$ as in Subsection~\ref{app:statistical}. The last step uses $\min\{1,x^{-1}\}\le 2/(1+x)$ for $x>0$ and $\log(1+2z)\le2\log(1+z)$ for $z\ge0$. By concavity, $t\log V\le\log(1+(V-1)t)$ for $0\le t\le1$. Thus $(\log V)\min\{1,x_w^{-1}\}\le2\psi(x_w)$ as well. Summing with weights $\mu(w)$ and using \eqref{eq-prefix-profile} and \eqref{eq-stat-functionals} yields
\begin{equation}\label{eq:profile-comparison}
 \max\left\{\sum_{w\in X_n}\mu(w)\E\KL(g_w\|\widehat g_w),\
                 (\log V)S_\mu(nN)\right\}
 \le 2\Phi_{nN}(\mu).
\end{equation}

\paragraph{Sample-only upper bound.}
As in Subsection~\ref{app:counts}, complete the selected set to $\widehat A_j$ by adding unobserved contexts if needed. Their add-one estimates are uniform. Hence \eqref{eq-prefix-algorithm-output} gives $\widehat f(w)=\widehat g_w$ on $\widehat A_j$ and $\widehat f(w)=\unif$ elsewhere. Bounding the loss on omitted contexts by $\log V$ and extending the sum of nonnegative estimation losses to all contexts gives, for every sample,
\begin{equation}\label{eq-upper-before-selection}
 \mathcal E_{\rho,q}(\widehat f)
 \le \sum_{w\in X_n}\mu(w)\KL(g_w\|\widehat g_w)
       +(\log V)\mu(\widehat A_j^c).
\end{equation}
Taking expectations and applying Lemma~\ref{lem:selection} with $u=nN$ and \eqref{eq:profile-comparison} gives
\[
 \begin{aligned}
 \E\mathcal E_{\rho,q}(\widehat f)
 &\le 2\Phi_{nN}(\mu)+(\log V)\bigl(2\tau_\mu(j)+S_\mu(nN)\bigr)\\
 &\le 2(\log V)\tau_\mu(j)+4\Phi_{nN}(\mu).
 \end{aligned}
\]
Taking the supremum over $q$ proves \eqref{eq-upper}.

\paragraph{$\rho$-informed upper bound.}
The selected set $A_j^*$ has omitted mass $\tau_\mu(j)$. On selected contexts of length less than $n$, Step~3 of Algorithm~\ref{alg:prefix-interpolation} gives the exact conditional distribution. For $v\in\vv^n$, we have $\mu(v)=\rho(v)/n$ and $x_v=N\rho(v)$. Applying \eqref{eq-prefix-bounds} at the selected length-$n$ contexts gives
\[
 \begin{aligned}
 \E\mathcal E_{\rho,q}(\widehat f_\rho)
 &\le (\log V)\tau_\mu(j)
    +\frac{2}{n}\sum_{v\in A_j^*\cap\vv^n}\rho(v)\psi(N\rho(v))\\
 &\le (\log V)\tau_\mu(j)+\frac{2}{n}\Phi_N(\rho).
 \end{aligned}
\]
Taking the supremum over $q$ proves \eqref{eq-informed}.

\section{Suffix interpolation and Zipf probabilities}\label{app:markov}
We first construct a Transformer that assigns prescribed distributions to selected suffixes. Proposition~\ref{prop:suffix-learning} uses Lemma~\ref{lem:suffix-lookup} for $r=1$. Theorem~\ref{ext-scaling} uses the extension to arbitrary depth with bounded parameters in Lemma~\ref{lem:serial-suffix}. We then derive the suffix probability bounds needed to analyze both procedures.

\subsection{Representation of suffix-dependent predictions}
For $1\le r\le n$, put $d_r=\max\{d_0,2V+2r\}$.

\begin{lemma}[Sparse representation of suffix-dependent predictions]\label{lem:suffix-lookup}
Let $H\ge r-1$ and $d\ge d_r$. Given $A\subseteq\mathcal U_r$ with $2|A|\le d$ and any family $(R_u)_{u\in A}$ in $\Deltapos$, there exists a Transformer $f\in\mathcal F^{1}_{d,n,H}$ with finite real parameters satisfying
\begin{equation}\label{eq-suffix-lookup}
 f(w)=
 \begin{cases}
 R_u,&\suf_r(w)=u\in A,\\
 \unif,&\suf_r(w)\notin A.
 \end{cases}
\end{equation}
It uses at most $r-1$ active attention heads and $2|A|$ active ReLU units. Its embeddings and attention parameters can be fixed independently of $A$ and the targets.
\end{lemma}
\begin{proof}
The current token is available in the residual state. To check the preceding tokens, each active head estimates the first two moments of the token code at a prescribed lag.

\paragraph{Reading earlier tokens.}
Set $\gamma=1$, $c(a)=a+1$ for $a\in\vv$, and $c(\mathrm{BOS})=0$. Each initial state, including the BOS state, has coordinate sum one and squared norm three. Its LayerNorm denominator is therefore
\[
 s_0=\sqrt{\ep+(3-1/d)/d}.
\]
Fix a logit coordinate $o$, which is zero in every initial state. The linear forms
\begin{equation}\label{eq-suffix-initial-forms}
 A_0(x)=\frac{s_0}{2}(x_{d-1}-x_d),\qquad
 B_m(x)=s_0\sum_{a\in\vv}c(a)^m(x_{\iota(a)}-x_o),
 \quad m=1,2,
\end{equation}
return $1,c(a),c(a)^2$ on a normalized token state and $1,0,0$ on the normalized BOS state.

For $r=1$, we use no active attention heads and interpret all sums over heads as empty. For $r\ge2$, assign one head to each lag $h=1,\ldots,r-1$ and set
\begin{equation}\label{eq-suffix-qkv}
 \begin{aligned}
 W_Q^h x&=2^{1/4}\sqrt\lambda\,A_0(x)R_{-h}e_1^{(2)},\\
 W_K^h x&=2^{1/4}\sqrt\lambda\,A_0(x)e_1^{(2)},\qquad
 W_V^h x=(B_1(x),B_2(x))^\top.
 \end{aligned}
\end{equation}
The scaled attention score between query position $t$ and key position $j$ is
\[
 \lambda\cos(t-j-h).
\]
When $t\ge h$, it has its unique maximum at $j=t-h$. Define
\begin{equation}\label{eq-suffix-score-gap}
 \Delta_n=\min_{1\le m\le n}(1-\cos m)>0,\qquad
 \varepsilon_* =\frac1{8rV^2},\qquad
 \lambda=\frac{\log(8rnV^2)}{\Delta_n}.
\end{equation}
The gap $\Delta_n$ is positive because no nonzero integer is a multiple of $2\pi$. For $t\ge h$, position $t-h$ has score $\lambda$, and each of the at most $n$ other positions has score at most $\lambda(1-\Delta_n)$. Hence
\begin{equation}\label{eq-suffix-attention-error}
 1-a^h_{t,t-h}\le n e^{-\lambda\Delta_n}=\varepsilon_*.
\end{equation}
Write the two outputs of head $h$ as
\[
 x_h=\sum_{j=0}^t a^h_{t,j}c(w_j),\qquad
 y_h=\sum_{j=0}^t a^h_{t,j}c(w_j)^2,
 \qquad w_0=\mathrm{BOS}.
\]
For each $c_*\in\{0,\ldots,V\}$, the quantity
\begin{equation}\label{eq-suffix-moment-test}
 d_h(c_*)=y_h-2c_*x_h+c_*^2
 =\sum_{j=0}^t a^h_{t,j}\bigl(c(w_j)-c_*\bigr)^2
\end{equation}
is nonnegative. Suppose $t\ge h$. Then \eqref{eq-suffix-attention-error} gives $d_h(c_*)\le V^2\varepsilon_*$ if the token at lag $h$ has code $c_*$. Otherwise the squared difference at that lag is at least one, so $d_h(c_*)\ge1-\varepsilon_*$. For $t<h$, only nonnegativity is needed.

\paragraph{Testing a suffix.}
For $u=(u_1,\ldots,u_\ell)\in\mathcal U_r$, define
\begin{equation}\label{eq-suffix-affine-test}
 E_u(w)=\one\{w_t\ne u_\ell\}
       +\sum_{h=1}^{\ell-1}d_h(c(u_{\ell-h}))
       +\one\{\ell<r\}d_\ell(0),\qquad t=|w|.
\end{equation}
For $\ell<r$, the last term checks that the token immediately preceding $u$ is BOS. We omit it when $\ell=r$. If $\suf_r(w)=u$, all tokens match and, when $\ell<r$, $t=\ell$ and $w_{t-\ell}=\mathrm{BOS}$. Thus the first term vanishes and each of the at most $r-1$ remaining terms is at most $V^2\varepsilon_*$. This gives $E_u(w)\le(r-1)V^2\varepsilon_*\le1/8$.

Suppose $\suf_r(w)\ne u$. If $w_t\ne u_\ell$, then $E_u(w)\ge1$. Otherwise, we distinguish three cases.
\begin{itemize}
 \item If $t\ge\ell$ and either $\ell=r$ or $t=\ell$, there exists $1\le h\le\ell-1$ such that $w_{t-h}\ne u_{\ell-h}$. Hence $d_h(c(u_{\ell-h}))\ge1-\varepsilon_*$.
 \item If $\ell<r$ and $t>\ell$, then $w_{t-\ell}\ne\mathrm{BOS}$, so $d_\ell(0)\ge1-\varepsilon_*$.
 \item If $t<\ell$, then $w_0=\mathrm{BOS}$ and $u_{\ell-t}\in\vv$, so $d_t(c(u_{\ell-t}))\ge1-\varepsilon_*$.
\end{itemize}
All terms are nonnegative, so a single mismatch gives $E_u(w)\ge1-\varepsilon_*\ge7/8$. In summary,
\begin{equation}\label{eq-suffix-margin}
 E_u(w)\le\frac18\quad\text{if }\suf_r(w)=u,
 \qquad
 E_u(w)\ge\frac78\quad\text{otherwise}.
\end{equation}

\paragraph{Implementing the test after LayerNorm.}
Since $d\ge d_r$, we can choose $2(r-1)$ distinct coordinates $j_h,k_h$ in $\{2V+1,\ldots,d-2\}$. Let $W_O$ copy $x_h,y_h$ into these coordinates and set all unused entries and inactive heads to zero. The resulting state at the last token is
\begin{equation}\label{eq-suffix-state}
 v(w)=e_{\iota(w_t)}^{(d)}+e_{d-1}^{(d)}-e_d^{(d)}
       +\sum_{h=1}^{r-1}(x_he_{j_h}^{(d)}+y_he_{k_h}^{(d)}).
\end{equation}
Its logit coordinates remain zero. Put
\begin{equation}\label{eq-suffix-normalization-bound}
 \begin{aligned}
 \sigma(w)&=\sqrt{\ep+d^{-1}\|C_dv(w)\|_2^2},\\
 \Sigma&=\sqrt{\ep+d^{-1}\bigl[3+(r-1)(V^2+V^4)\bigr]}.
 \end{aligned}
\end{equation}
The bounds $0\le x_h\le V$ and $0\le y_h\le V^2$ imply $0<\sigma(w)\le\Sigma$. Since the logit coordinate $o$ remains zero and the last two coordinates remain $1,-1$, for every $j$ we have
\begin{equation}\label{eq-suffix-normalized-coordinates}
 \LN_d(v(w))_j-\LN_d(v(w))_o=\frac{v(w)_j}{\sigma(w)},
 \qquad
 \frac{\LN_d(v(w))_{d-1}-\LN_d(v(w))_d}{2}
 =\frac1{\sigma(w)}.
\end{equation}
The identity $\one\{w_t\ne u_\ell\}=1-v(w)_{\iota(u_\ell)}$ shows that $E_u(w)$ is affine in $v(w)$. By \eqref{eq-suffix-normalized-coordinates}, the scaled test
\begin{equation}\label{eq-suffix-normalized-test}
 F_u(w)=\frac{8\Sigma}{3}\frac{1/2-E_u(w)}{\sigma(w)}
\end{equation}
can be expressed as a linear functional of $\LN_d(v(w))$. By \eqref{eq-suffix-margin} and \eqref{eq-suffix-normalization-bound}, we have $F_u(w)\ge1$ if $\suf_r(w)=u$ and $F_u(w)\le-1$ otherwise. Hence
\begin{equation}\label{eq-suffix-indicator}
 \psi_u(w)=\relu(F_u(w))-\relu(F_u(w)-1)
 =\one\{\suf_r(w)=u\}.
\end{equation}
For each $u\in A$, assign two rows of $W_1$ to the linear functional defining $F_u$, with corresponding biases $0$ and $-1$. In the logit coordinates, set the corresponding columns of $W_2$ to $\log(VR_u)$ and $-\log(VR_u)$, respectively. Set all remaining entries of $W_1$, $W_2$, and $b_1$, and all entries of $b_2$, to zero. Since the logit coordinates of $v(w)$ are zero, the resulting logits are
\[
 \ell(w)_a=\sum_{u\in A}\log(VR_u(a))\psi_u(w).
\]
Applying softmax gives $R_u$ on each suffix $u\in A$ and $\unif$ elsewhere, as required in \eqref{eq-suffix-lookup}. The construction uses $2|A|\le d$ ReLU units and $\PC_{V,1,H}(d)$ parameters. All coefficients are finite because the targets are strictly positive.
\end{proof}

We next distribute the suffix tests across blocks. Updating the logits changes the LayerNorm denominator in subsequent blocks. The two fixed offset coordinates preserve the signs of the tests. For the norm estimates we use the constants defined in Subsection~\ref{app:erm-feasibility}.

\begin{lemma}[Suffix interpolation at arbitrary depth]\label{lem:serial-suffix}
Let $1\le r\le n$, $H\ge\max\{1,r-1\}$, $D\ge1$ and $d\ge d_0$. Put $b_d=2$ for $d\ge d_r$ and $b_d=4$ otherwise. For any $A\subseteq\mathcal U_r$ with $|A|\le D\lfloor d/b_d\rfloor$ and any $R_u\in\Deltapos$, $u\in A$, a Transformer in $\mathcal F^{D}_{d,n,H}$ realizes \eqref{eq-suffix-lookup}. It uses at most $r-1$ active attention heads, all in the first block, and $b_d|A|$ active ReLU units in total. For $P\ge \PC_{V,D,H}(d_0)$ and $d=\dmax$, this gives the interpolation budget
\begin{equation}\label{eq-markov-budget}
 k_{P,D,r}=\min\{M_r,D\lfloor d/b_d\rfloor\}
 \asymp_H \min\{M_r,\sqrt{PD}\}.
\end{equation}
If $L\ge\log V$ and $\max_a\log R_u(a)-\min_a\log R_u(a)\le2L$ for every $u\in A$, the construction also satisfies \eqref{ext-norm-bounds} with the modification \eqref{eq:small-width-norms} for $d<d_r$.
\end{lemma}
\begin{proof}
Set $\gamma=1$. For each $u\in A$, subtract the midpoint of the largest and smallest entries of $\log R_u$ from every entry. The resulting vector $\lambda_u$ has softmax $R_u$ and satisfies $\|\lambda_u\|_\infty\le L$ under the stated bound on the log probabilities. We assign each selected suffix to one block, which adds $\lambda_u$ to the logits wherever the suffix is $u$. After the first attention sublayer, only the logit coordinates change. Set all unassigned coefficients to zero.

Write $e_i=e_i^{(d)}$, $v_-=(e_{d-1}-e_d)/2$ and $v_+=(e_{d-1}+e_d)/2$. The last two coordinates retain the values $1,-1$. For the current residual state $z$ at a data position and its LayerNorm denominator $\sigma$, we therefore have
\begin{equation}\label{eq:serial-suffix-reference}
 v_-^\top\LN_d(z)=\frac1{\sigma},\qquad
 (e_i-v_+)^\top\LN_d(z)=\frac{z_i}{\sigma}.
\end{equation}
Thus a linear form on the normalized state can evaluate any affine function of the unchanged coordinates up to the common positive factor $1/\sigma$.

\paragraph{Widths $d\ge d_r$.}
Use the attention construction of Lemma~\ref{lem:suffix-lookup}, with all attention maps zero when $r=1$. The initial denominator $s_0(d)$ and the upper bound $\Sigma$ in \eqref{eq-suffix-normalization-bound} satisfy $s_0(d)\le s_*$ and $\Sigma\le\Sigma_*$ from \eqref{ext-norm-coefficients}. By \eqref{eq-suffix-qkv}, the absolute row sums of the query and key matrices are at most $2^{1/4}s_0(d)\sqrt{\lambda}\le C_{\mathrm Q}(n)$. The value rows have absolute sums at most $2s_0(d)\sum_{i=1}^V i^2\le C_{\mathrm V}$, and $W_O$ copies each head coordinate to a distinct coordinate.

Assign at most $\lfloor d/2\rfloor$ selected suffixes to each block, each suffix to exactly one block. For $u=(u_1,\ldots,u_\ell)$ let $m=\ell-1+\one\{\ell<r\}$ and put $c_h=c(u_{\ell-h})$ for $1\le h<\ell$, with $c_\ell=0$ if $\ell<r$. With $j_h,k_h$ as in \eqref{eq-suffix-state}, use the row vector $\eta_u^\top$ given by
\[
 \eta_u=\frac{8\Sigma}{3}\left[
 e_{\iota(u_\ell)}-v_+
 +\sum_{h=1}^m\bigl(2c_h(e_{j_h}-v_+)-(e_{k_h}-v_+)\bigr)
 -\left(\frac12+\sum_{h=1}^m c_h^2\right)v_-\right].
\]
The coefficient of $v_+$ inside the brackets is $m-1-2\sum_h c_h\le0$, since at most one $c_h$ is zero. Summing absolute values gives
\[
 \|\eta_u\|_1\le\frac{8\Sigma}{3}
 \left(\frac52+4\sum_{h=1}^m c_h+\sum_{h=1}^m c_h^2\right)\le C_1.
\]
By \eqref{eq:serial-suffix-reference}, the test in the assigned block is
\[
 F=\eta_u^\top\LN_d(z)=\frac{8\Sigma}{3\sigma}\left(\frac12-E_u(w)\right),
\]
where $E_u$ is defined in \eqref{eq-suffix-affine-test}. If $\suf_r(w)\ne u$, the numerator is negative by \eqref{eq-suffix-margin}, whatever the current logits. If $\suf_r(w)=u$, no earlier block has changed the logits, so $\sigma\le\Sigma$ and $F\ge1$. Thus $\relu(F)-\relu(F-1)$ is the indicator of the suffix $u$. The corresponding output columns $\lambda_u,-\lambda_u$ add the prescribed logits. Since there are at most $M_r$ selected suffixes, each absolute row sum is at most $2M_rL$ under the stated bound.

\paragraph{Widths $d_0\le d<d_r$.}
In this range $r\ge3$. We combine all head outputs into a single scalar in coordinate $j=2V+2$. Use $b,\theta,\Sigma_0$ as defined just before \eqref{eq:small-width-norms}. In \eqref{eq-suffix-qkv}, take $\lambda=\log(16nVb^{r-1})/\Delta_n$ and replace the two value channels by $(\theta B_1,0)$ with $B_1$ from \eqref{eq-suffix-initial-forms}. Since $s_0(d)\le s_0(d_0)$, the query and key norms are at most $C_{\mathrm Q}^{\mathrm{small}}(n)$ and each value row has norm at most $2\theta s_0(d)\sum_{i=1}^V i\le C_{\mathrm V}$. Let $x_h$ be the attention average of $c(w_i)$, as in Lemma~\ref{lem:suffix-lookup}. Use $W_O$ to write $\theta\sum_{h=1}^{r-1}b^{-h}x_h$ into coordinate $j$. The absolute sum of this row of $W_O$ is at most $1/(b-1)$, and the written value is less than one.

For $t=|w|$ put
\[
 X(w)=c(w_t)+\sum_{h=1}^{r-1}b^{-h}x_h,\qquad
 Z=\theta^{-1}(e_j-v_+)+\sum_{v\in\vv}c(v)(e_{\iota(v)}-v_+).
\]
Then $Z^\top\LN_d(z)=X(w)/\sigma$ by \eqref{eq:serial-suffix-reference}. For $h\le t$ the argument of \eqref{eq-suffix-attention-error} gives
\[
 |x_h-c(w_{t-h})|\le Vn e^{-\lambda\Delta_n}=b^{1-r}/16.
\]
For $h>t$ we only need $0\le x_h\le V$. For each suffix $u=(u_1,\ldots,u_\ell)$ define
\[
 x_u^0=\sum_{h=0}^{\ell-1} b^{-h}c(u_{\ell-h}),\qquad
 I_u=\left[x_u^0,\ x_u^0+\one\{\ell<r\}b^{-\ell}/4\right].
\]
For $\suf_r(w)=u$, the code $X(w)$ lies within $b^{1-r}/16$ of $I_u$. Indeed, the total error over lags $h\le t$ is at most $b^{1-r}/16$ because $\sum_{h\ge1}b^{-h}\le1$. When $\ell<r$, the token at lag $\ell$ is BOS, with code zero. The remaining lags contribute at most $Vb^{-\ell}/(b-1)\le b^{-\ell}/4$, which explains the length of $I_u$.

The intervals are separated by gaps of at least $b^{1-r}/2$. To see this, compare their left endpoints in base $b$, padding shorter strings by zeros. Since the token digits are nonzero, two distinct suffixes have a first differing digit at some lag $h\le r-1$. The endpoints differ by at least $(1-V/(b-1))b^{-h}$. The suffix giving the smaller endpoint has length at least $h$, so its interval extends by at most $b^{-h}/4$ to the right. This proves the gap bound.

Order all intervals increasingly and put cuts at the midpoints of successive gaps, with exterior cuts $-1,V+2$. Every code is at least $b^{1-r}/8$ from every cut. For a cut $\tau$ put
\[
 F_\tau(z)=8b^{r-1}\Sigma_0(Z-\tau v_-)^\top\LN_d(z),\qquad
 T_\tau(z)=\relu(F_\tau(z))-\relu(F_\tau(z)-1).
\]
The input row has norm at most $C_1^{\mathrm{small}}$ since $\|Z\|_1\le2/\theta+V(V+1)$ and $|\tau|\le V+2$. When the logit coordinates are zero, $\|z\|_2^2\le4$, hence $\sigma\le\Sigma_0$ and $T_\tau(z)=\one\{X(w)>\tau\}$. If $X(w)<\tau$, the step is zero for every value of the logits.

Process the selected suffixes in increasing order of their intervals, assigning at most $\lfloor d/4\rfloor$ to each successive block. For a suffix $u$ between cuts $\tau_-<\tau_+$, four units add $\lambda_u(T_{\tau_-}(z)-T_{\tau_+}(z))$ to the logits. At a position updated in an earlier block, the code lies below both cuts, so this update vanishes. Every other position enters the block with zero logits, and the difference of the two steps is exactly the indicator of $u$. Induction over the blocks proves the claim. Each absolute row sum of $W_2$ is at most $4\lfloor d/4\rfloor L\le2M_rL$, since $d<d_r=2V+2r\le2M_r$ for $r\ge3$.

In both constructions the hidden biases are zero or $-1$, the output biases vanish, and unused blocks act as the identity. The logits equal $\lambda_u$ on each selected suffix and zero elsewhere, proving \eqref{eq-suffix-lookup}. All coefficients are finite for strictly positive targets. The construction gives no bound on running time or numerical precision. Finally, $\dmax\asymp_H\sqrt{P/D}$ and $b_d\in\{2,4\}$ give \eqref{eq-markov-budget}.
\end{proof}

\subsection{Bounds under the Zipf condition}
We now transfer the Zipf condition on individual tokens to the suffix distribution. Recall the tail mass $\tau_\nu$ in \eqref{eq-prefix-profile} and the sum $S_\nu$ in \eqref{eq-stat-functionals}.

\begin{lemma}[Zipf bounds for suffix probabilities]\label{lem:suffix-zipf}
For every $Q\in\mathcal Q_{r,s}$, $1\le k\le M_r$, and $N\ge1$,
\begin{equation}\label{eq-suffix-zipf-rates}
 \tau_{\xi_Q}(k)\le C_{s,r}k^{-(s-1)/r},\qquad
 S_{\xi_Q}(N)\le C_{s,r}
 \min\left\{N^{-(s-1)/(s+r-1)},\frac{M_r}{N}\right\}.
\end{equation}
The constants are independent of $V,n,k,N$ and $Q$. Moreover, $\tau_{\xi_Q}(M_r)=0$.
\end{lemma}
\begin{proof}
Put $\alpha_0=s-1>0$ and let $\vv_L$ be the $L$ most frequent tokens under $\bar\pi_n$. Define
\[
 \delta_L=\sum_{j=L+1}^{V}\bar\pi_n(a_{(j)}),\qquad
 A_L=\bigcup_{\ell=1}^{r}\vv_L^\ell,\qquad
 M_{L,r}=|A_L|=\sum_{\ell=1}^{r}L^\ell.
\]
For $1\le L\le V$, the Zipf condition gives
\begin{equation}\label{eq-token-tail}
 \delta_L\le\sum_{j=L+1}^{V}j^{-s}
 \le\int_L^\infty x^{-s}\,dx
 =\frac{L^{-\alpha_0}}{\alpha_0},
 \qquad \delta_V=0.
\end{equation}
A suffix lies outside $A_L$ precisely when it contains a token outside $\vv_L$. Each input position belongs to at most $r$ such windows. The union bound and \eqref{eq-average-token-marginal} therefore give
\begin{equation}\label{eq-suffix-tail-cover}
 \begin{aligned}
 \xi_Q(A_L^c)
 &=\frac1n\sum_{t=1}^{n}Q(\suf_r(Z_{1:t})\notin A_L)\\
 &\le\frac1n\sum_{t=1}^{n}\sum_{j=\max\{1,t-r+1\}}^{t}Q(Z_j\notin\vv_L)\\
 &\le\frac rn\sum_{j=1}^{n}Q(Z_j\notin\vv_L)
 =r\delta_L.
 \end{aligned}
\end{equation}
The set $A_L$ contains at most $rL^r$ suffixes. Thus, whenever $rL^r\le k$, the $k$ most probable suffixes have total mass at least $\xi_Q(A_L)$.

If $k=M_r$, the tail is zero. If $r\le k<M_r$, choose $L=\lfloor(k/r)^{1/r}\rfloor$. Then $1\le L<V$, $M_{L,r}\le k$, and $L\ge(k/r)^{1/r}/2$. Equations \eqref{eq-token-tail}--\eqref{eq-suffix-tail-cover} imply
\[
 \tau_{\xi_Q}(k)\le\frac{r2^{\alpha_0}}{\alpha_0}
                         (k/r)^{-\alpha_0/r}.
\]
For $1\le k<r$, we have $\tau_{\xi_Q}(k)\le1\le r^{\alpha_0/r}k^{-\alpha_0/r}$. Thus the first assertion holds for all $1\le k\le M_r$.

To bound $S_{\xi_Q}(N)$, split the sum in \eqref{eq-stat-functionals} over $A_L$ and its complement. By \eqref{eq-suffix-tail-cover},
\begin{equation}\label{eq-suffix-occupancy-split}
 \begin{aligned}
 S_{\xi_Q}(N)
 &=\sum_{u\in A_L}\min\{\xi_Q(u),N^{-1}\}
 +\sum_{u\notin A_L}\min\{\xi_Q(u),N^{-1}\}\\
 &\le\frac{M_{L,r}}N+\xi_Q(A_L^c)\\
 &\le\frac{rL^r}{N}+r\delta_L.
 \end{aligned}
\end{equation}
Set $x=N^{1/(r+\alpha_0)}$ and $L=\min\{V,\lfloor x\rfloor\}$. If $L<V$, then $x/2\le L\le x$. By \eqref{eq-token-tail} and \eqref{eq-suffix-occupancy-split},
\[
 S_{\xi_Q}(N)
 \le\frac{rx^r}{N}+\frac{r2^{\alpha_0}}{\alpha_0}x^{-\alpha_0}
 =\left(r+\frac{r2^{\alpha_0}}{\alpha_0}\right)N^{-\alpha_0/(r+\alpha_0)}.
\]
If $L=V$, then $\delta_L=0$ and $V\le x$, so
\[
 S_{\xi_Q}(N)\le\frac{rV^r}{N}
 \le rN^{-\alpha_0/(r+\alpha_0)}.
\]
Moreover, since $|\mathcal U_r|=M_r$, we have $S_{\xi_Q}(N)\le M_r/N$. Combining these bounds and using $\alpha_0=s-1$ proves the second assertion.
\end{proof}

\section{Upper bounds for Markov--Zipf distributions}\label{app:sharp-upper}

Throughout this appendix, assume $H\ge r-1$. We first bound the errors from selecting suffixes and estimating group distributions. We then construct the Transformer in Proposition~\ref{prop:suffix-learning} and combine the estimates to prove Theorem~\ref{thm:uniform-depth}\textup{(i)}. Finally, we derive the parameter and sample bounds in Corollary~\ref{cor:markov-resources}.

\subsection{Estimation and suffix selection}
Fix $Q\in\mathcal Q_{r,s}$ and write $\xi=\xi_Q$ and $g_u=g_Q(\cdot\mid u)$. The pairs in \eqref{eq-markov-selected-pairs} are independent copies of $(U,Y)$. For each nonempty group $B\subseteq\mathcal U_r$, its mass and conditional distribution are
\[
 \xi_B=\sum_{u\in B}\xi(u),\qquad
 \bar g_B=\Pr(Y=\cdot\mid U\in B)=\frac{1}{\xi_B}\sum_{u\in B}\xi(u)g_u.
\]
For any probability vector $\nu$, define
\[
 F_\nu(z)=\sum_{x:\nu(x)>0}\nu(x)\log(1+z/\nu(x)),\qquad z\ge0.
\]
For $\nu=\xi$, this function will bound both the estimation error within groups and the loss from pooling different suffixes.

\begin{lemma}[Estimation and selection bounds]\label{lem:rates-occupancy}
For $m\ge1$ and $z>0$,
\begin{equation}\label{eq-rates-integral}
 F_\xi(z)\lesssim_{s,r}z^\beta,\qquad
 (\log V)S_\xi(m)\le F_\xi(V/m)\lesssim_{s,r}B_m .
\end{equation}
Let a partition of $\mathcal U_r$ be independent of the $m$ pairs used for estimation. The add-one estimates $R_B$ computed from these pairs satisfy
\[
 \E\sum_B\xi_B\KL(\bar g_B\|R_B)\le F_\xi(V/m).
\]
If $\widehat A_j$ consists of the $j$ most frequent suffixes in $m$ independent pairs, then $\E\xi(\widehat A_j^c)\le 2\tau_\xi(j)+S_\xi(m)$.
\end{lemma}
\begin{proof}
For $0<t\le1$, set $m_t=\lfloor1/t\rfloor$. Since $m_t\ge1/(2t)$ and $1/m_t\ge t$, Lemma~\ref{lem:suffix-zipf} gives
\[
 F'_\xi(t)=\sum_u\frac{\xi(u)}{\xi(u)+t}
 \le\frac1t\sum_u\min\{\xi(u),t\}
 \le\frac{S_\xi(m_t)}{t}
 \lesssim_{s,r}t^{\beta-1}.
\]
For $t>1$, we have $F'_\xi(t)\le1/t$. Integrating from zero yields $F_\xi(z)\lesssim_{s,r}z^\beta$ for all $z>0$ and $F_\xi(z)\le F_\xi(1)+\log z$ for $z\ge1$. Also, $\log(1+x)\le x$ gives $F_\xi(z)\le M_rz\le2V^rz$. At $z=V/m$, use the logarithmic bound for $m<V$, the power bound for $V\le m\le V^{r+s}$, and the linear bound for $m>V^{r+s}$. These are the three cases in \eqref{eq-sharp-profile}.

For $x>0$, monotonicity and concavity give $\log(1+V/x)\ge\min\{1,1/x\}\log(1+V)$. Substituting $x=m\xi(u)$ and summing with weights $\xi(u)$ proves the lower bound in \eqref{eq-rates-integral}.

Condition on the partition. Then $C_B\sim\operatorname{Binomial}(m,\xi_B)$, and given $C_B$, the next-token counts in $B$ are multinomial with parameters $C_B$ and $\bar g_B$. Lemma~\ref{lem:laplace} bounds the expected KL loss given $C_B$ by $\log(1+V/(1+C_B))$. Jensen's inequality and the binomial identity \eqref{eq-binomial-reciprocal} give
\[
 \E\sum_B\xi_B\KL(\bar g_B\|R_B)
 \le\sum_B\xi_B\log\left(1+\frac{V}{m\xi_B}\right)
 \le F_\xi(V/m),
\]
where the last inequality uses $\xi_B\ge\xi(u)$ for $u\in B$. Finally, the empirical frequency of each suffix $u$ has mean $\xi(u)$ and variance at most $\xi(u)/m$. Lemma~\ref{lem:selection} with $\nu=\xi$ and sample size $m$ gives the selection bound.
\end{proof}

\subsection{Suffix codes and random groups}\label{app:rates-address}

For $r\ge2$, we construct the hash function used in Step~5 of Algorithm~\ref{alg:suffix-learning}. A scalar code for each suffix serves two purposes. It gives pairwise independent group labels and allows the Transformer to identify groups by interval membership.

\paragraph{Reading the suffix.}
Use the $r-1$ heads in \eqref{eq-suffix-qkv} in the first block. At position $t$, head $h$ assigns score $\lambda\cos(t-j-h)$ to position $j$. If $t\ge h$, the unique maximum occurs at $j=t-h$. If $t<h$, the arguments are distinct negative integers and hence have distinct cosines. In either case the weight at the maximizing position tends to one as $\lambda\to\infty$.

For $u=\suf_r(w)$, let $v_0(u)$ denote the current token and let $v_h(u)$ denote the token at the maximizing position of head $h$. Write $\perp$ for BOS. If $|u|=r$, the list $v_0(u),\ldots,v_{r-1}(u)$ is $u$ in reverse order. If $|u|<r$, the first $|u|$ entries give the reversed suffix and $v_{|u|}(u)=\perp$. All later entries depend only on $u$, since in this case $w=u$. Thus the list determines the suffix uniquely.

\paragraph{Random grouping.}
Draw $\omega$ and $(\theta_v)_{v\in\vv}$ independently and uniformly on $[0,1)$, and set $\theta_\perp=0$. For $k\ge1$ define
\begin{equation}\label{eq-rates-hash}
 X_u=\omega+\sum_{h=0}^{r-1}2^h\theta_{v_h(u)}\in[0,2^r),
 \qquad H_k(u)=\lfloor k\{X_u\}\rfloor,\qquad \{x\}=x-\lfloor x\rfloor.
\end{equation}
The binary expansion of the coefficient of $\theta_v$ in $X_u$ records the positions occupied by $v$. For $u\ne u'$, some $\theta_v$ therefore has a nonzero integer coefficient in $X_u-X_{u'}$. Conditional on all other token variables, the fractional part $\{X_u-X_{u'}\}$ is uniform on $[0,1)$, since multiplication by a nonzero integer preserves uniformity modulo one. The independent shift $\omega$ makes $\{X_{u'}\}$ uniform and independent of this difference. Consequently $\{X_u\}$ and $\{X_{u'}\}$ are independent and uniform, as are their labels on $\{0,\ldots,k-1\}$. Almost surely all codes are distinct and avoid the grid points $j/k$.

\paragraph{Implementation.}
Set $\gamma=1$ and replace $c(v)$ by $\theta_v$ in $B_1$ of \eqref{eq-suffix-initial-forms}. Use this value channel in each head. Write the sum of the head outputs with weights $2^h$ into coordinate $2V+2$, multiplied by $\delta>0$. For a prefix $w$, write $x$ for the residual state at its last position after this update. The scalar
\[
 \widetilde X_w=\omega+\sum_{v\in\vv}\theta_v x_{\iota(v)}
                    +\delta^{-1}x_{2V+2}
\]
is independent of $\delta$ and converges to $X_{\suf_r(w)}$ as $\lambda\to\infty$. Since $X_n$ is finite, for any finite set of cuts avoiding the codes we can choose a finite $\lambda$ that preserves every comparison with those cuts. Set all subsequent attention outputs to zero. In every block, leave the token coordinates, the weighted sum and both offsets unchanged.

\Needspace{12\baselineskip}
\subsection{Interval lookup across blocks}\label{app:serial-lookup}

\begin{lemma}[Lookup across blocks]\label{lem:serial-lookup}
Let $2\le r\le n$, $H\ge r-1$, $D\ge1$ and $d\ge d_0$. Assign a vector in $\R^V$ to each of at most $J_D(d)/2$ disjoint open intervals whose endpoints avoid the codes in \eqref{eq-rates-hash}. For each prefix $w$, the target is the vector assigned to the interval containing $X_{\suf_r(w)}$, or zero if no interval contains it. A Transformer of width $d$ and depth $D$ can approximate these target logits to arbitrary uniform accuracy on $X_n$.
\end{lemma}

\begin{proof}
Use the heads constructed in Subsection~\ref{app:rates-address} and choose $\lambda$ to preserve interval membership. Let $\sigma$ be the current LayerNorm denominator. By \eqref{eq:serial-suffix-reference}, a linear form on the normalized state recovers $(\widetilde X_w-b)/\sigma$ for any cut $b$. For a cut avoiding all codes, scale this form by a positive constant so its value $F$ has $|F|\ge1$ on the finite set of inputs. Then $\relu(F)-\relu(F-1)=\one\{\widetilde X_w>b\}$.

\paragraph{Single blocks.}
Subtracting two such steps gives an interval indicator. Each block can therefore add the prescribed logits on $\lfloor d/4\rfloor$ intervals, for a total of $D\lfloor d/4\rfloor$ intervals.

\paragraph{Pairs of blocks.}
When $d\ge8V$ and $D\ge2$, we can assign a batch of up to $G_dL_d$ intervals to each disjoint pair of consecutive blocks, as in \eqref{eq:serial-prefix-capacity}. Within each batch, order the intervals from left to right and divide them into at most $G_d$ consecutive groups of at most $L_d$ intervals each. Separate adjacent groups by cuts avoiding the codes, using the common endpoint if two intervals meet. Include these cuts when choosing $\lambda$.

Since $2V+4+G_d\le d$, reserve $G_d$ auxiliary coordinates for the group indicator, disjoint from the token coordinates, logits, weighted sum and offsets. As in Lemma~\ref{lem:prefix-depth}, the first block of each pair adds the difference of the new and old indicators, starting from zero. This uses at most $4(G_d-1)$ ReLU units, with the constant term supplied by $b_2$. The second block uses the four hinges in \eqref{eq-four-hinges} for each location and output token, requiring $4VL_d\le d$ units.

To check the logit accuracy, let $\sigma_*$ be the LayerNorm denominator of an initial token embedding plus a single group indicator. By \eqref{eq-embeddings}, $\sigma_*^2=\ep+4/d-4/d^2$ for every token and group. For a target entry $z$, use the shift $z\sigma_*/F$ in \eqref{eq-four-hinges}, with zero shift at empty locations. Choose $F$ so large that every shift is smaller in magnitude than the distance from any $\widetilde X_w$ to any endpoint. The normalized state supplies the code and the group indicator divided by $\sigma$. The latter selects the endpoints and shift with the same factor $1/\sigma$. By positive homogeneity, multiplying \eqref{eq-four-hinges} by $F$ adds $z\sigma_*/\sigma$ inside the interval and zero outside.

It remains to control the factor $\sigma_*/\sigma$. If a prefix belongs to an interval in the current batch, disjointness ensures that no earlier batch has changed its logits. Its state differs from the embedding plus the current group indicator only by the $O(\delta)$ attention update. Hence $\sigma\to\sigma_*$ uniformly as $\delta\downarrow0$. Since $\widetilde X_w$ is independent of $\delta$, we may first fix the cuts and $\lambda$, then choose $\delta$ for the required logit accuracy, and finally choose the step scales block by block using the current denominators. Later batches leave these logits unchanged.

Finally, $\lfloor d/4\rfloor\ge\frac12\lfloor d/3\rfloor$ for $d\ge d_0$. Taking the larger of the two capacities therefore covers at least $J_D(d)/2$ intervals by \eqref{eq:serial-prefix-capacity}.
\end{proof}

\Needspace{12\baselineskip}
\subsection{Proof of Proposition~\ref{prop:suffix-learning}}\label{app:proof-suffix-learning}

\begin{proof}
Set $d=\dmax$. By \eqref{eq-proper-family}, the constructions below belong to $\Fd$. For every group $B$ and index set $I\subseteq S$, add-one smoothing in \eqref{eq-markov-selected-counts} gives
\begin{equation}\label{eq:suffix-smoothing-floor}
 R_B(I)_a\ge\frac1{C_B(I)+V}\ge\frac1{|I|+V}.
\end{equation}

\paragraph{Full sample.}
If $r=1$, then $d\ge d_r=d_0$ and $2M_1=2V\le d$. Lemma~\ref{lem:suffix-lookup} realizes all $V$ estimates in the first block. Set the remaining blocks to the identity. If $r\ge2$ and either $N<V$ or $k=0$, use a feed-forward output bias of $\log R_{\mathcal U_r}(S)$ in the logit coordinates and set all other updates to zero. Both cases in Step~3 satisfy the probability bound by \eqref{eq:suffix-smoothing-floor} with $I=S$.

\paragraph{Split sample.}
Suppose $r\ge2$, $N\ge V$ and $k\ge1$. By \eqref{eq-rates-hash}, the function $x\mapsto\lfloor k\{x\}\rfloor$ is constant on each of the $2^rk$ intervals
\[
 \left(\frac{j}{k},\frac{j+1}{k}\right),\qquad 0\le j<2^rk.
\]
By Subsection~\ref{app:rates-address}, the codes are almost surely distinct and avoid the grid points. On the exceptional event, Step~5 returns the uniform Transformer, which satisfies the probability bound since $1/V\ge1/(N+V)$. We now consider the event on which Step~6 is reached. Within its grid interval, isolate each selected code by two cuts that avoid every code. The resulting partition has at most $(2^r+2)k$ intervals. All suffixes with codes in a given occupied interval belong to the same group $B$. Assign that interval the logits $\log R_B(S_2)$.

To apply Lemma~\ref{lem:serial-lookup}, we verify that these intervals fit the budget. Write $C_H=8H+5$. By \eqref{eq:proof-width-budget}, $P<4C_HDd^2$. For $D=1$, we have $J_1(d)=\lfloor d/3\rfloor\ge d/6>\sqrt P/(12\sqrt{C_H})$. For $D\ge2$ and $d\ge8V$, the paired construction in Lemma~\ref{lem:prefix-depth} gives $J_D(d)\ge Dd^2/(192V)$. For $D\ge2$ and $d<8V$, the same lower bound follows from $J_D(d)\ge Dd/6$. Thus in all cases $J_D(d)\ge J_{P,D}/(768C_H)$, making the lower estimate in \eqref{eq:prefix-capacity-order} explicit. By \eqref{eq-markov-capacity} and \eqref{eq-pooling-constant},
\[
 (2^r+2)k\le (2^r+2)c_0J_{P,D}
 =\frac{J_{P,D}}{1536C_H}\le\frac{J_D(d)}2.
\]
Lemma~\ref{lem:serial-lookup} therefore gives the logit accuracy required in Step~6.

There are only finitely many possible samples of pairs and suffix partitions. Choosing one realizing Transformer for each attainable combination, together with the uniform output on the exceptional event, gives a measurable rule.

An error of at most $\delta_N$ in each logit changes the log of the softmax denominator by at most $\delta_N$, hence each log probability by at most $2\delta_N$. With $m=|S_2|=\lceil N/2\rceil$, \eqref{eq:suffix-smoothing-floor} and $e^{-x}\ge1-x$ give
\[
 \widehat f_r(w)_a\ge\frac{e^{-2\delta_N}}{m+V}
 \ge\frac{N+V-1}{(N+V)(m+V)}
 \ge\frac1{N+V},
\]
since $2\delta_N=1/(N+V)$ and $m\le N-1$ for $N\ge V\ge4$.
\end{proof}

\subsection{Proof of Theorem~\ref{thm:uniform-depth}\textup{(i)}}\label{app:uniform-depth}

\paragraph{Estimation and pooling.}
Let $p_B$ be the add-one estimate for group $B$. Inserting the true group distribution $\bar g_B$ into the log ratio and using $\sum_{u\in B}\xi(u)g_u=\xi_B\bar g_B$ gives
\[
 \sum_{u\in B}\xi(u)\KL(g_u\|p_B)
 = \sum_{u\in B}\xi(u)\KL(g_u\|\bar g_B)
    +\xi_B\KL(\bar g_B\|p_B).
\]
By \eqref{eq-sec5-row-risk}, summing the left-hand side over groups gives the excess loss before logit approximation. The first term on the right measures the loss from pooling. The second measures the error in estimating the group distribution. The partition is independent of the $m$ pairs used for estimation, so Lemma~\ref{lem:rates-occupancy} bounds the total expected estimation error by $O_{s,r}(B_N)$. Here we used $B_m\lesssim_{s,r} B_N$ for $N/3\le m\le N$, which follows from \eqref{eq-sharp-profile}.

\paragraph{Full sample.}
In Step~3, all groups are singletons when $r=1$, so pooling incurs no loss. When $r\ge2$ and either $N<V$ or $k=0$, the algorithm uses a single group. Since $\bar g_{\mathcal U_r}\ge\xi(u)g_u$ coordinatewise, the pooling loss is at most
\[
 \sum_u\xi(u)\log(1/\xi(u))\le F_\xi(1)\lesssim_{s,r}1.
\]
If $N<V$, then $B_N\ge1$. If $k=0$, then $c_0J_{P,D}<1$ and hence $1\le c_0^{-a}J_{P,D}^{-a}$. These cases satisfy \eqref{eq-uniform-bounds}.

\paragraph{Split sample.}
The exceptional event in Step~5 has probability zero and does not affect the expected loss. The logit approximation in Step~6 changes each log probability by at most $2\delta_N\le B_N$. This bound applies separately to every prefix, even if the realized logits vary among prefixes with a common suffix. If $k=M_r$, every group is a singleton and the proof of \eqref{eq-uniform-bounds} is complete. Otherwise, let $t=\xi(A^c)$ be the mass of the unselected suffixes. Applying Lemma~\ref{lem:rates-occupancy} to the first half of the sample gives
\[
 \E t\le 2\tau_\xi(k)+S_\xi(\lfloor N/2\rfloor)\lesssim_{s,r} k^{-a}+B_N.
\]
Condition on $A$ and fix $u\notin A$. Each other unselected suffix shares the group $B(u)$ with probability $1/k$, so the expected mass of these other suffixes in $B(u)$ is $(t-\xi(u))/k$. Since $\bar g_{B(u)}\ge \xi(u)g_u/\xi_{B(u)}$ coordinatewise, Jensen's inequality gives
\[
 \E\left[\sum_{u\notin A}\xi(u)\KL(g_u\|\bar g_{B(u)})\ \middle|\ A\right]
 \le\sum_{u\notin A}\xi(u)\log\left(1+\frac{t}{k\xi(u)}\right)\le F_\xi(t/k).
\]
Set $z=k^{-a}+B_N$. Since $F_\xi$ is increasing and concave, $\E t\lesssim_{s,r}z$, and $1/k\le z^{1/a}$, \eqref{eq-rates-integral} gives
\[
 \E F_\xi(t/k)\le F_\xi(\E t/k)\lesssim_{s,r}(z/k)^\beta\le z^{(1+1/a)\beta}=z.
\]
For $1\le k<M_r$, we have $k=\lfloor c_0J_{P,D}\rfloor\ge c_0J_{P,D}/2$. Hence $k^{-a}\le(2/c_0)^aJ_{P,D}^{-a}$. The constant $c_0$ in \eqref{eq-pooling-constant} depends only on $r,H$. Adding the pooling, estimation and logit approximation errors and taking the supremum over $Q\in\mathcal Q_{r,s}$ proves \eqref{eq-uniform-bounds} uniformly in $n,V$ and $D$.

\paragraph{Joint scaling law.}
Feasibility gives $P\ge V^2$, so $J_{P,D}\ge\sqrt P$ at every feasible depth. Hence $J_{P,D}^{-a}\le \frac{1}{P^{\alpha}}$. Since $B_N\lesssim_{s,r}\left(\frac{V}{N}\right)^\beta$ in all three ranges of \eqref{eq-sharp-profile}, \eqref{eq-uniform-bounds} implies \eqref{eq:intro-markov-rate} uniformly over $n\ge r$ and all feasible depths.

\Needspace{12\baselineskip}
\subsection{Proof of Corollary~\ref{cor:markov-resources}}\label{app:markov-resources}

Let $C\ge1$ be a constant for which \eqref{eq-uniform-bounds} holds. We choose $C_P$ and $C_N$ in \eqref{eq:markov-resources} so that
\[
 C\one\{k<M_r\}J_{P,D}^{-a}\le\frac{\eta}{2}
 \qquad\text{and}\qquad
 CB_N\le\frac{\eta}{2}.
\]

\paragraph{Parameter budget.}
Recall that $a=(s-1)/r$ and $K_\eta=\min\{M_r,\eta^{-1/a}\}$. With $c_0$ as in \eqref{eq-pooling-constant}, set
\[
 A=\max\{c_0^{-1},(2C)^{1/a}\},\qquad C_P=A^2.
\]
By \eqref{eq-markov-capacity}, the parameter bound in \eqref{eq:markov-resources} gives
\[
 \begin{aligned}
 D=1&:\quad J_{P,1}=\sqrt P\ge A K_\eta,\\
 D\ge2&:\quad J_{P,D}=P/V\ge A^2K_\eta\ge A K_\eta.
 \end{aligned}
\]
If $K_\eta=M_r$, then $c_0J_{P,D}\ge M_r$, so $\lfloor c_0J_{P,D}\rfloor\ge M_r$ and $k=M_r$. The approximation term vanishes. If $K_\eta<M_r$, then $K_\eta=\eta^{-1/a}$ and
\[
 C\one\{k<M_r\}J_{P,D}^{-a}\le C(AK_\eta)^{-a}
 =CA^{-a}\eta\le\frac{\eta}{2}.
\]

\paragraph{Sample size.}
Set $C_N=(2C)^{1/\beta}$. Since $0<\eta<1$, both sample thresholds in \eqref{eq:markov-resources} are at least $V$, so $N\ge V$. The two rates $\left(\frac{V}{N}\right)^\beta$ and $V^{r+1}/N$ coincide at $N=V^{r+s}$. Since $0<\beta<1$, \eqref{eq-sharp-profile} gives
\[
 B_N=\min\{\left(\frac{V}{N}\right)^\beta,V^{r+1}/N\}\qquad(N\ge V).
\]
If $V\eta^{-1/\beta}\le V^{r+1}/\eta$, then $N\ge C_NV\eta^{-1/\beta}$, whence
\[
 CB_N\le C\left(\frac{V}{N}\right)^\beta\le CC_\frac{1}{N^{\beta}}\eta=\frac{\eta}{2}.
\]
Otherwise, $N\ge C_NV^{r+1}/\eta$, and $C_N\ge2C$ gives
\[
 CB_N\le C\,\frac{V^{r+1}}{N}\le\frac{C}{C_N}\eta\le\frac{\eta}{2}.
\]
Adding the two contributions in \eqref{eq-uniform-bounds} yields $\mathcal R_{r,s}(\widehat f_r)\le\eta$. Both $C_P$ and $C_N$ depend only on $s,r,H,\ep$.\qed

\section{Lower bounds for Markov--Zipf distributions}\label{app:markov-lower}

We prove Theorem~\ref{thm:uniform-depth}\textup{(ii)} for every $H\ge1$. The statistical lower bound in Subsection~\ref{app:sharp-statistical} uses a limiting family of Markov sources that differ only in their final transitions and a two-point argument for small vocabularies. For the approximation term, we construct stationary sources whose transition probabilities encode a prescribed pattern of logit comparisons.

Fix a ranking of the tokens and write $\pi(a_{(j)})=j^{-s}/Z_{V,s}$, $\zeta(s)=\sum_{j\ge1}j^{-s}$, and $\alpha_0=s-1$. In the statistical lower bound, implicit constants may depend on $n,r,s$.

\subsection{A two-point lower bound}
\begin{theorem}\label{thm:markov-two-point}
For every $1\le r\le n$ and $N\ge1$,
\[
 \MR\ge\frac{c_s}{nN},\qquad
 c_s=\frac{2^{-4s}}{128\zeta(s)^6}
\]
even if the learning rule knows $\pi$ and may return any function of the entire prefix.
\end{theorem}
\begin{proof}
Let $a_*=a_{(1)}$, $p=\pi(a_*)$, $h(a)=\one\{a=a_*\}-p$ and $\delta=1/(8\sqrt{nN})$. Consider stationary first-order chains with initial law $\pi$ and kernels
\[
 T_\pm(b\mid a)=\pi(b)\big[1\pm\delta h(a)h(b)\big].
\]
The identity $\sum_a\pi(a)h(a)=0$ ensures that each kernel has row sums one and preserves $\pi$. All entries are positive since $\delta<1$, so both laws belong to $\mathcal Q_{r,s}$. For each $a$, the KL divergence between the two transition laws at $a$ is at most their chi-squared divergence, which is bounded by $4\delta^2/(1-\delta)$. At position $t$, the training sample and an independent test prefix $Z_{1:t}$ together contain $nN+t-1$ transitions. By the KL chain rule, the divergence between their joint laws under the two signs is at most $(nN+n)4\delta^2/(1-\delta)\le1/7$.

Given the prediction $f(Z_{1:t})$, estimate the sign of the perturbation by the sign of $(f(Z_{1:t})_{a_*}-p)h(Z_t)$, breaking ties arbitrarily. Pinsker's inequality bounds the total variation distance by $1/2$. Thus the average probability of error under the two signs is at least $1/4$, even for a randomized rule. On the error event,
\[
 |f(Z_{1:t})_{a_*}-T_\pm(a_*\mid Z_t)|
 \ge\delta p(1-p)|h(Z_t)|\ge\delta\,2^{-2s}/\zeta(s)^3,
\]
since $p\ge1/\zeta(s)$ and $1-p\ge2^{-s}/\zeta(s)$. Applying Pinsker's inequality to the event $\{a_*\}$ and averaging over the two signs and all $n$ positions gives an excess risk of at least $2\delta^2 2^{-4s}/(4\zeta(s)^6)=c_s/(nN)$.
\end{proof}

\subsection{A family with arbitrary final transitions}\label{app:sharp-family}
The average in \eqref{eq-average-token-marginal} involves only $Z_1,\ldots,Z_n$. We construct a family of Markov kernels whose free rows can be used only to generate $Z_{n+1}$. Varying these rows leaves the law of $Z_{1:n}$ unchanged. We then approximate each resulting law by full-support laws with the same average input distribution.

Choose a positive integer $B_0$ such that $nB_0^{-s}<1/2$. For each integer $L$ with
\[
 1\le L\le \lfloor V/(B_0+n)\rfloor
\]
let $C_i$ consist of the tokens of ranks $(B_0+i-1)L+1$ through $(B_0+i)L$, for $1\le i\le n$. Write $b_i=\pi(C_i)$ and $p_i=\pi(\cdot\mid C_i)$. By the Zipf law, $b_1>\cdots>b_n$, $nb_1<1/2$, $b_i\asymp L^{-\alpha_0}$, and $p_i(y)\asymp 1/L$ for $y\in C_i$. Let $p_*$ be $\pi$ conditioned on the complement of $\bigcup_i C_i$, which contains $a_{(1)}$.

Start a first-order chain with distribution $nb_1p_1+(1-nb_1)p_*$. From a token in $C_i$ with $i<n$, draw the next token from $p_{i+1}$ with probability $b_{i+1}/b_i$ and from $p_*$ otherwise. From any other token, draw from $p_*$. The chain can visit $C_i$ only at time $i$, and induction gives $\Pr(Z_i\in C_i)=nb_i$. The average input distribution is therefore
\[
 \sum_{i=1}^n b_i p_i+\left(1-\sum_{i=1}^n b_i\right)p_*=\pi.
\]

Let $\mu_r$ be the joint law of the first $r$ tokens of this chain. Define the order-$r$ kernel using the first-order transition from the last token of each suffix, except on the set
\[
 \mathcal A=C_{n-r+1}\times\cdots\times C_n,\qquad m=|\mathcal A|=L^r.
\]
For each $u\in\mathcal A$, choose an arbitrary transition distribution $q_u$. Since the last token of $u$ lies in $C_n$, these transitions can first occur at position $n$. The probability of observing $u$ there is
\begin{equation}\label{eq-sharp-row}
 w_u=\Pr(Z_{n-r+1:n}=u)=nb_n\prod_{h=1}^r p_{n-r+h}(u_h)\asymp L^{-r-\alpha_0}.
\end{equation}
Conditional on $Z_{n-r+1:n}=u$, the earlier history has law $\nu_{\mathrm{hist}}=\bigotimes_{i=1}^{n-r}p_i$, which is independent of $u$ and of the table $(q_u)_{u\in\mathcal A}$. For $n=r$, this is the point mass at the empty history.

\paragraph{Restoring strict positivity.}
The constructed laws may assign zero probability to some documents. We show that each is a limit of laws in $\mathcal Q_{r,s}$. Fix the sets $C_i$ and the table $(q_u)_{u\in\mathcal A}$. Replace $\pi$ by a probability vector $x$ in a small neighborhood of $\pi$ in the simplex. The strict inequalities on the masses $b_i$ persist in this neighborhood. Mix the resulting initial distribution with the uniform law on $\vv^r$ and each transition row with $\unif$, giving the uniform component weight $\varepsilon$ in each mixture.

Let $F_\varepsilon(x)$ denote the resulting average input distribution. In simplex coordinates, $(\varepsilon,x)\mapsto F_\varepsilon(x)$ extends smoothly to a neighborhood of $(0,\pi)$ because the conditioning denominators are positive and all path sums are finite. We have $F_0(x)=x$ throughout this neighborhood, so the derivative with respect to $x$ at $(0,\pi)$ is the identity. By the implicit function theorem, there exist $x_\varepsilon\to\pi$ such that $F_\varepsilon(x_\varepsilon)=\pi$. For all sufficiently small $\varepsilon>0$, the resulting laws have full support and satisfy \eqref{eq-markov-joint}--\eqref{eq-token-zipf} exactly.

Let $Q_\varepsilon$ denote these laws and $Q_0$ their limit. Fix a learning rule based on the sample and independent randomness. For each training sample and test document, average the log loss over the randomness of the rule. The expected cross-entropy is a finite sum of these nonnegative losses weighted by the joint probabilities of the sample and test document. It is therefore lower semicontinuous in the document law, with $0\cdot\infty=0$. The conditional entropies are continuous by the entropy chain rule. Hence
\[
 \E\mathcal E_{Q_0}(\widehat f)
 \le \liminf_{\varepsilon\downarrow0}\E\mathcal E_{Q_\varepsilon}(\widehat f)
 \le \sup_{Q\in\mathcal Q_{r,s}}\E\mathcal E_Q(\widehat f),
\]
where each expectation uses the indicated law for both training and testing.

\subsection{Statistical lower bound}\label{app:sharp-statistical}
First assume $V\ge B_0+n$, so that $L=1$ is feasible in Subsection~\ref{app:sharp-family}. We perform the testing argument on the limiting laws, where the free rows affect only the final transition.

\paragraph{Estimating the transition probabilities.}
Set $l=\lfloor V/2\rfloor$. For each $u\in\mathcal A$, group the output tokens into $l$ pairs and set
\begin{equation}\label{eq-sharp-pairs}
 q_u(2i)=\frac{1+z_{ui}}{V},\qquad
 q_u(2i+1)=\frac{1-z_{ui}}{V},\qquad 0\le i<l.
\end{equation}
If $V$ is odd, the unpaired token has probability $1/V$. Let $z_{ui}=\delta\theta_{ui}$, where $0<\delta\le1/2$ and the $\theta_{ui}$ are independent uniform signs. Two tables differing in one sign induce the same law of $Z_{1:n}$. By the chain rule, the KL divergence between the resulting training sample laws is
\[
 Nw_u\,\frac{2\delta}{V}\log\frac{1+\delta}{1-\delta}
       \le 8N w_u\delta^2/V .
\]
Choose $\delta^2=c\min\{1,VL^{r+\alpha_0}/N\}$. By \eqref{eq-sharp-row} and Pinsker's inequality, a sufficiently small $c>0$ ensures that the total variation distance between laws differing in one sign is at most $1/2$.

For each output $f$ of the learning rule, set $\bar f_u=\E_{h\sim\nu_{\mathrm{hist}}} f(hu)$, where $hu$ denotes concatenation. Convexity of KL divergence in its second argument gives
\[
 \mathcal E_Q(f)\ge\frac1n\sum_{u\in\mathcal A}w_u\KL(q_u\|\bar f_u).
\]
Let $\widehat\theta_{ui}(\bar f_u)$ be $+1$ if the first entry of $\bar f_u$ in pair $i$ is at least as large as the second, and $-1$ otherwise. If the predicted pair has zero mass, the divergence is infinite. Otherwise, an incorrect comparison gives an error of at least $\delta/2$ in the conditional probability of the first token given the pair. Applying the KL chain rule to the partition into pairs and using Pinsker's inequality within each pair of mass $2/V$ gives
\[
 \mathcal E_Q(f)\ge\frac{\delta^2}{nV}
     \sum_{u\in\mathcal A}w_u\sum_{i=0}^{l-1}
                   \one\{\widehat\theta_{ui}(\bar f_u)\ne\theta_{ui}\}.
\]
Conditional on all other signs, the average probability of misclassifying each sign is at least $1/4$ by the total variation bound. Taking expectations and using $l\asymp V$ and $\sum_{u\in\mathcal A} w_u\asymp L^{-\alpha_0}$ from \eqref{eq-sharp-row}, we obtain
\begin{equation}\label{eq-sharp-stat}
 \MR\gtrsim \min\{L^{-\alpha_0},VL^r/N\}.
\end{equation}
\paragraph{Choice of $L$.}
For $V\le N\le V^{r+s}$, take $L=\max\{1,\lfloor c_1(N/V)^{1/(r+\alpha_0)}\rfloor\}$ with $0<c_1<1/(B_0+n)$. Since $(N/V)^{1/(r+\alpha_0)}\le V$, this choice is feasible and both terms in \eqref{eq-sharp-stat} are of order $\left(\frac{V}{N}\right)^\beta$. For $N>V^{r+s}$, take $L=\lfloor V/(B_0+n)\rfloor\asymp V$. The minimum in \eqref{eq-sharp-stat} is then of order $V^{r+1}/N$. For $V/4<N<V$, the choice $L=1$ gives a positive constant, as required by \eqref{eq-sharp-profile}.

\paragraph{Small samples.}
For $N\le V/4$, take $L=1$, so $\mathcal A$ contains a single suffix $u$. Choose a subset of $2N$ output tokens uniformly at random and let $q_u$ be the uniform law on that subset. Only observations from this row provide information about the subset. If the sample reveals $j\le N$ distinct tokens from the row, the posterior is uniform over the subsets containing those tokens. The posterior mean of $q_u$ assigns mass $1/(2N)$ to each observed token and divides the remaining mass equally among the $V-j$ others. As in \eqref{eq:posterior-unseen}, the conditional Bayes risk is
\[
 \left(1-\frac{j}{2N}\right)\log\frac{V-j}{2N-j}
 \ge \tfrac12\log\frac{V}{2N}\gtrsim 1+\log\left(\frac{V}{N}\right).
\]
Since $w_u/n\asymp1$ for $L=1$, this proves the desired bound in the remaining sample range. The limiting argument in Subsection~\ref{app:sharp-family} applies to each choice of the subset.

We have proved the statistical lower bound for $V\ge B_0+n$, including the case $r=1$. For the finitely many smaller vocabularies, \eqref{eq-sharp-profile} gives $B_N\le C_{n,r,s}/N$, so Theorem~\ref{thm:markov-two-point} completes the proof.

\subsection{Approximation lower bound}
We now encode independent signs in the transition probabilities of a stationary source. Each sign determines a perturbation of a $2\times2$ submatrix with zero row and column sums. This preserves the Zipf marginals for every choice of signs.

For an admissible $L$ as in Subsection~\ref{subsec:uniform-depth}, let $B=\{a_{(L+1)},\ldots,a_{(2L)}\}$ and recall that $l_L=\lfloor L/2\rfloor$ and $m_L=l_LL^{r-1}$.

\begin{theorem}[Approximation term]\label{thm:markov-approx-lower}
For every $1\le r\le n$ and every admissible $L$ in the definition of $\mathcal B_D(P)$, there is a strictly positive stationary Markov distribution $Q\in\mathcal Q_{r,s}$ of order at most $r$ such that every $f\in\Fd$ satisfies
\begin{equation}\label{eq-markov-approx-lower}
 \mathcal E_Q(f)\ge\frac{a_s^{r+2}}{8192n}L^{1-s},
 \qquad a_s=\frac{2^{-s}}{\zeta(s)}.
\end{equation}
\end{theorem}
\begin{proof}
\emph{Construction of a stationary source.}
Set $\beta_L=\pi(B)$, $p=\pi(\cdot\mid B)$, and $q=\pi(\cdot\mid B^c)$. Since $a_sL^{-s}\le\pi(a)\le L^{-s}$ on $B$, we have $\beta_L\le L^{1-s}$ and $p(a)\ge a_s/L$ there. Partition $B$ into $l_L=\lfloor L/2\rfloor$ pairs $(x_i,y_i)$ with $p(x_i)\ge p(y_i)$ and at most one singleton.

For each $v\in B^{r-1}$, form a coupling $J_v$ of $p$ with itself. Start with $p\otimes p$ and for each ordered pair $1\le j,i\le l_L$ add the matrix
\[
 \frac{\theta_{jiv}}2\,p(y_j)p(y_i)
 \begin{pmatrix}1&-1\\-1&1\end{pmatrix}
\]
on rows $(y_j,x_j)$ and columns $(y_i,x_i)$, in that order. The $J=l_L^2L^{r-1}=m_Ll_L$ signs $\theta_{jiv}\in\{-1,1\}$ can be chosen independently. For each $v$, the perturbed rectangles are disjoint, and each entry remains at least half its original value. Both marginals remain $p$ because the perturbations have zero row and column sums.

Write $p(v)=\prod_{k=1}^{r-1}p(v_k)$, with $p(\varnothing)=1$ when $r=1$. Define $F_\theta(b,v,a)=p(v)J_v(b,a)$ on $B^{r+1}$ and extend it by zero elsewhere. Its first and last $r$ coordinates both have law $p^{\otimes r}$. Set
\begin{align}
 \mu_r&=\tfrac34\bigl[\beta_Lp^{\otimes r}+(1-\beta_L)q^{\otimes r}\bigr]
       +\tfrac14\pi^{\otimes r},\label{eq-markov-stationary-mu}\\
 \Omega_\theta&=\tfrac34\bigl[\beta_LF_\theta+(1-\beta_L)q^{\otimes(r+1)}\bigr]
       +\tfrac14\pi^{\otimes(r+1)}.\label{eq-markov-stationary-flow}
\end{align}
Both distributions are strictly positive, and both consecutive $r$-token marginals of $\Omega_\theta$ equal $\mu_r$. Thus $T_\theta(a\mid u)=\Omega_\theta(u,a)/\mu_r(u)$ is a transition kernel with invariant $r$-token law $\mu_r$. Let $Q_\theta$ have initial law $\mu_r$ and kernel $T_\theta$ in \eqref{eq-markov-joint}. Since $\beta_Lp+(1-\beta_L)q=\pi$, stationarity gives marginal $\pi$ at every position. Hence $Q_\theta\in\mathcal Q_{r,s}$.

\emph{Recovering the signs.}
Consider the $m_L=l_LL^{r-1}$ prefixes in $\mathcal A=\{(y_j,v):1\le j\le l_L,\ v\in B^{r-1}\}$. For $u=(y_j,v)\in\mathcal A$, the definitions of $\mu_r$ and $\Omega_\theta$ give
\[
 \begin{aligned}
 \mu_r(u)&=\tfrac14(3\beta_L+\beta_L^r)p(y_j)p(v),\\
 T_\theta(\cdot\mid u)
 &=\lambda\frac{J_v(y_j,\cdot)}{p(y_j)}+(1-\lambda)\pi,
 \qquad \lambda=\frac{3}{3+\beta_L^{r-1}}\ge\frac34.
 \end{aligned}
\]
For each output pair put $c_i=p(y_i)/p(x_i)=\pi(y_i)/\pi(x_i)\le1$. Subtracting $c_i$ times the probability of $x_i$ from that of $y_i$ cancels the unperturbed terms and yields
\begin{equation}\label{eq-markov-transition-margin}
 \theta_{jiv}\bigl[T_\theta(y_i\mid u)-c_i T_\theta(x_i\mid u)\bigr]
 =\frac{\lambda}{2}p(y_i)(1+c_i)\ge\frac{3a_s}{8L}.
\end{equation}

For $f\in\Fd$ with logits $\ell$, predict the signs by
\[
 \widehat\theta_{jiv}(f)
 =2\one\{\ell(u)_{y_i}-\ell(u)_{x_i}\ge\log c_i\}-1.
\]
This comparison is equivalent to $f(u)_{y_i}\ge c_i f(u)_{x_i}$. The threshold $\log c_i$ is independent of $\theta$. There are $l_L\le l$ distinct ordered pairs at each of the $m_L$ prefixes of length $r$. Since $L$ is admissible, \eqref{eq:fixed-threshold-count} with $j=m_L$ and $m=J=m_Ll_L$ bounds the number of sign patterns by $\exp(\chi J)$.

\emph{From comparison errors to excess risk.}
By the Hamming ball estimate in the proof of Lemma~\ref{lem:hamming}, at most $\exp\{J[\chi+h(1/4)]\}<2^J$ sign tables lie within Hamming distance $J/4$ of a realized pattern, where $h$ denotes binary entropy in nats. Fix a table $\theta^*$ outside this union. For any $f\in\Fd$, let $e_u$ count the incorrect signs at $u\in\mathcal A$. Since $\sum_{u\in\mathcal A}e_u>J/4$, Cauchy--Schwarz gives
\[
 \sum_{u\in\mathcal A} e_u^2
 \ge\frac1{m_L}\left(\sum_{u\in\mathcal A}e_u\right)^2
 \ge\frac{m_L l_L^2}{16}.
\]
For each incorrect sign, \eqref{eq-markov-transition-margin} and $c_i\le1$ imply that the sum of the absolute prediction errors on $y_i,x_i$ is at least $3a_s/(8L)$. The output pairs are disjoint. Summing these errors and using Pinsker's inequality gives
\[
 \begin{aligned}
 2\TV\bigl(T_{\theta^*}(\cdot\mid u),f(u)\bigr)&\ge\frac{3a_s e_u}{8L},\\
 \KL\bigl(T_{\theta^*}(\cdot\mid u)\|f(u)\bigr)&\ge\frac{9a_s^2 e_u^2}{128L^2}.
 \end{aligned}
\]
Moreover, for each $u\in\mathcal A$,
\[
 \mu_r(u)\ge\tfrac34\beta_L^{1-r}\prod_{k=1}^r\pi(u_k)
 \ge\tfrac34 a_s^r L^{-(r+s-1)}.
\]
Keeping only position $t=r$ in \eqref{eq-excess} yields
\[
 \begin{aligned}
 \mathcal E_{Q_{\theta^*}}(f)
 &\ge\frac1n\sum_{u\in\mathcal A}\mu_r(u)
    \KL\bigl(T_{\theta^*}(\cdot\mid u)\|f(u)\bigr)\\
 &\ge\frac{3a_s^r}{4n}L^{-(r+s-1)}
      \frac{9a_s^2}{128L^2}\frac{m_Ll_L^2}{16}
 \ge\frac{a_s^{r+2}}{8192n}L^{1-s},
 \end{aligned}
\]
where we used $m_Ll_L^2=l_L^3L^{r-1}\ge L^{r+2}/27$. Since the same law $Q_{\theta^*}$ works for every Transformer, the bound also holds after averaging over the training sample and any independent randomness.
\end{proof}

\paragraph{Completion of Theorem~\ref{thm:uniform-depth}\textup{(ii)}.}
Maximizing \eqref{eq-markov-approx-lower} over admissible $L$ gives the lower bound $a_s^{r+2}\mathcal B_D(P)/(8192n)$. If no $L$ is admissible, this bound follows from nonnegativity. The minimax risk is at least the larger of this bound and the statistical bound, hence at least half their sum. This proves \eqref{eq-markov-lower}.

\section{Parameter magnitude bounds for interpolation}\label{app:resources}
We give entrywise bounds for the one-block constructions in Lemmas~\ref{lem:lookup} and~\ref{lem:suffix-lookup}, which assign separate ReLU units to each selected context or suffix. Subsection~\ref{app:erm-feasibility} specifies the induced matrix norms used for approximate ERM at arbitrary depth. For a matrix $W$, write $\|W\|_{\max}=\max_{i,j}|W_{ij}|$. We measure biases in the $\ell_\infty$ norm. Throughout this appendix, set $\gamma=1$, so the first LayerNorm denominator is
\[
 s_0=\sqrt{\ep+(3-1/d)/d}
\]
for every initial state. The prescribed embedding and readout entries have magnitude at most one, and all unused entries are zero.

\subsection{Prefix interpolation}\label{app:interpolation}
\begin{lemma}[Sparse probability interpolation]\label{lem:lookup}
Let $d\ge d_0$ and $A\subseteq X_n$ with $3|A|\le d$. Given target distributions $R_w\in\Deltapos$ for $w\in A$ and a default distribution $v\in\Deltapos$, there exists $f\in\mathcal F^{1}_{d,n,H}$ such that
\[
 f(w)=\begin{cases}R_w,&w\in A,\\v,&w\notin A.\end{cases}
\]
The construction uses finite parameters, at most one active attention head, and at most $3|A|$ active ReLU units. The total number of allocated entries is $\PC_{V,1,H}(d)$.
\end{lemma}
\begin{proof}
Fix the encoder of Lemma~\ref{lem:encoder}. Since $X_n$ is finite and the codes are distinct, we may set
\begin{equation}\label{eq-code-gap}
 \Delta=\min_{w\ne w'}|z_w-z_{w'}|>0,\qquad h=\Delta/3.
\end{equation}
For each $w\in A$, define the tent function
\begin{equation}\label{eq-tent}
 \psi_w(z)=\frac{(z-z_w+h)_+-2(z-z_w)_++(z-z_w-h)_+}{h},
 \qquad (x)_+=\max\{x,0\}.
\end{equation}
The function $\psi_w$ equals one at $z_w$ and vanishes outside $[z_w-h,z_w+h]$. Since $2h<\Delta$,
\[
 \psi_w(z_{w'})=\one\{w=w'\},\qquad w'\in X_n.
\]
The target and default distributions have strictly positive entries, so the logit vectors
\[
 \lambda_w=(\log(VR_w(a)))_{a\in\mathcal V},\qquad
 \lambda_*=(\log(Vv_a))_{a\in\mathcal V}
\]
are finite. They satisfy $\softmax(\lambda_w)=R_w$ and $\softmax(\lambda_*)=v$. Define the logit interpolant
\begin{equation}\label{eq-sparse-interpolant}
 L(z)=\lambda_*+\sum_{w\in A}(\lambda_w-\lambda_*)\psi_w(z).
\end{equation}
Thus $L(z_w)=\lambda_w$ for $w\in A$ and $L(z_w)=\lambda_*$ otherwise.

To realize \eqref{eq-sparse-interpolant}, assign each $w\in A$ three rows of $W_1$ equal to $\omega^\top$, with biases $-z_w+h$, $-z_w$, and $-z_w-h$. In the logit coordinates, set the corresponding columns of $W_2$ to
\[
 \frac{\lambda_w-\lambda_*}{h},\qquad
 -\frac{2(\lambda_w-\lambda_*)}{h},\qquad
 \frac{\lambda_w-\lambda_*}{h}.
\]
Set the logit coordinates of $b_2$ to $\lambda_*$ and all unused feed-forward entries to zero. The condition $3|A|\le d$ ensures that the required rows are available. By Lemma~\ref{lem:encoder}, the logit coordinates are zero before the feed-forward update, so the final prediction is $\softmax(L(z_w))$.
\end{proof}

We now bound the parameters in Lemma~\ref{lem:lookup} using the attention scale $\lambda_{\mathrm{pre}}$ from \eqref{eq-prefix-quantitative-scale}. This scale depends only on $n$ and $V$.

\begin{proposition}[Parameter bounds for prefix interpolation]\label{prop:prefix-parameter-bounds}
Let $n,H\ge1$ and $d\ge d_0$. Put
\begin{equation}\label{eq-prefix-quantitative-gap}
 S_{\mathrm{pre}}=\sqrt{\ep+\frac{V^2+4}{d}},
 \qquad
 \underline\Delta_{\mathrm{pre}}
 =\frac{e^{-2\lambda_{\mathrm{pre}}}}
 {2(n+1)(V+2)S_{\mathrm{pre}}M_n(M_n-1)}.
\end{equation}
There is an encoder of the form in Lemma~\ref{lem:encoder}, with scale $\lambda_{\mathrm{pre}}$ and $\|\omega\|_\infty\le1$, whose scalar codes satisfy
\[
 |z_w|\le d,\qquad
 \Delta=\min_{w\ne w'}|z_w-z_{w'}|
 \ge\underline\Delta_{\mathrm{pre}}.
\]
Fix this encoder. For any $A\subseteq X_n$ with $3|A|\le d$, targets $R_w\in\Deltapos$, and default $v\in\Deltapos$, define
\[
 \Lambda_{\mathrm{pre}}
 =\max_{\substack{w\in A\\a\in\vv}}
       \left|\log\frac{R_w(a)}{v_a}\right|,
 \qquad
 \Lambda_*=\max_{a\in\vv}|\log(Vv_a)|,
\]
with $\Lambda_{\mathrm{pre}}=0$ if $A$ is empty. Lemma~\ref{lem:lookup} realizes the prescribed predictions with the entrywise bounds in the table below.
\begin{center}
\renewcommand{\arraystretch}{1.25}
\begin{tabular}{@{}ll@{}}
\toprule
Parameter & Upper bound\\
\midrule
$\max_h\{\|W_Q^h\|_{\max},\|W_K^h\|_{\max}\}$
  & $2^{-3/4}s_0\sqrt{\lambda_{\mathrm{pre}}}$\\
$\max_h\|W_V^h\|_{\max}$ & $s_0V(V-1)/2$\\
$\|W_O\|_{\max}$ & $1$\\
$\|W_1\|_{\max}$ & $1$\\
$\|b_1\|_\infty$ & $5d/3$\\
$\|W_2\|_{\max}$ & $6\Lambda_{\mathrm{pre}}/\underline\Delta_{\mathrm{pre}}$\\
$\|b_2\|_\infty$ & $\Lambda_*$\\
\bottomrule
\end{tabular}
\end{center}
The encoder is independent of $A$, the targets, and the default distribution. The construction uses at most one active head and $3|A|$ ReLU units, with a total of $\PC_{V,1,H}(d)$ allocated parameters.
\end{proposition}

\begin{proof}
\emph{Separation after normalization.}
By \eqref{eq-prefix-state-separation}, the states $u_w=u_{|w|}(w)$ are separated in the maximum norm by at least $q_n=e^{-2\lambda_{\mathrm{pre}}}/[2(n+1)]$.
Each state satisfies $\|u_w\|_\infty\le V$ and $\|u_w\|_2^2\le4+(V-1)^2\le V^2+4$. Hence its second LayerNorm denominator $\sigma_w$ is at most $S_{\mathrm{pre}}$. Put $x_w=\LN_d(u_w)$ and $e=\|x_w-x_{w'}\|_\infty$. Taking the difference between the two normalized embedding-offset coordinates gives
\[
 |\sigma_w^{-1}-\sigma_{w'}^{-1}|\le e.
\]
Both unnormalized states vanish at any fixed logit coordinate $o$. Subtracting that coordinate after normalization cancels the centering term, so
\[
 \left|\frac{(u_w)_j}{\sigma_w}
          -\frac{(u_{w'})_j}{\sigma_{w'}}\right|
 =|(x_w)_j-(x_w)_o-(x_{w'})_j+(x_{w'})_o|
 \le2e.
\]
Consequently, for every coordinate $j$,
\[
 \begin{aligned}
 |(u_w)_j-(u_{w'})_j|
 &\le \sigma_w
       \left|\frac{(u_w)_j}{\sigma_w}
                    -\frac{(u_{w'})_j}{\sigma_{w'}}\right|
       +|(u_{w'})_j|\sigma_w
                  |\sigma_{w'}^{-1}-\sigma_w^{-1}|\\
 &\le(V+2)S_{\mathrm{pre}}e.
 \end{aligned}
\]
Combining this with \eqref{eq-prefix-state-separation} shows that distinct normalized states are separated in maximum norm by at least
\[
 \eta=\frac{q_n}{(V+2)S_{\mathrm{pre}}}.
\]

\emph{Scalar projection.}
Draw the coordinates of $\omega$ independently and uniformly from $[-1,1]$. For each pair $w\ne w'$, choose a coordinate of $x_w-x_{w'}$ with magnitude at least $\eta$. Conditioning on all other coordinates of $\omega$ gives, for every $b>0$,
\[
 \Pr\{|\omega^\top(x_w-x_{w'})|<b\}\le b/\eta.
\]
Taking $b=\eta/[M_n(M_n-1)]=\underline\Delta_{\mathrm{pre}}$ and applying the union bound over the $M_n(M_n-1)/2$ unordered pairs shows that all gaps are at least $b$ with probability at least $1/2$. Fix such an $\omega$. Since $\|x_w\|_2<\sqrt d$ and $\|\omega\|_2\le\sqrt d$, we have $|z_w|\le d$.

\emph{Parameter bounds.}
By Lemma~\ref{lem:encoder}, the nonzero entries of the query and key matrices have magnitude $2^{-3/4}s_0\sqrt{\lambda_{\mathrm{pre}}}$. In the value map $T_0$, the coefficient of the reference coordinate has magnitude $s_0\sum_{a=0}^{V-1}a=s_0V(V-1)/2$, which bounds all entries of the value matrix. The output map simply copies coordinates.

By Lemma~\ref{lem:lookup}, each active row of $W_1$ is $\omega^\top$. Since $\Delta\le2d$, the biases $-z_w$ and $-z_w\pm\Delta/3$ have magnitude at most $5d/3$. With $h=\Delta/3$, each entry of $W_2$ has magnitude at most $2\Lambda_{\mathrm{pre}}/h=6\Lambda_{\mathrm{pre}}/\Delta$. The output bias has norm $\Lambda_*$. These are the stated bounds.
\end{proof}

\subsection{Suffix interpolation}
For suffix interpolation, Lemma~\ref{lem:suffix-lookup} already specifies the attention scale and the separation margin. We use these quantities to bound the entries of each matrix.

\begin{proposition}[Parameter bounds for suffix interpolation]\label{prop:suffix-parameter-bounds}
Under the assumptions of Lemma~\ref{lem:suffix-lookup}, let
\[
 \lambda_{\mathrm{suf}}=\frac{\log(8rnV^2)}{\Delta_n},
 \qquad
 \Delta_n=\min_{1\le m\le n}(1-\cos m),
 \qquad
 \Sigma=\sqrt{\ep+\frac{3+(r-1)(V^2+V^4)}d},
\]
and put
\[
 \Lambda_{\mathrm{suf}}
 =\max_{\substack{u\in A\\a\in\vv}}|\log(VR_u(a))|,
\]
with $\Lambda_{\mathrm{suf}}=0$ if $A$ is empty. The table below gives entrywise bounds for the construction in Lemma~\ref{lem:suffix-lookup}.
\begin{center}
\renewcommand{\arraystretch}{1.25}
\begin{tabular}{@{}ll@{}}
\toprule
Parameter & Upper bound\\
\midrule
$\max_h\{\|W_Q^h\|_{\max},\|W_K^h\|_{\max}\}$
  & $2^{-3/4}s_0\sqrt{\lambda_{\mathrm{suf}}}$\\
$\max_h\|W_V^h\|_{\max}$
  & $s_0V(V+1)(2V+1)/6$\\
$\|W_O\|_{\max}$ & $1$\\
$\|W_1\|_{\max}$
  & $\displaystyle\frac{8\Sigma}{3}\left[1+\frac{(r-1)V^2}{2}\right]$\\
$\|b_1\|_\infty$ & $1$\\
$\|W_2\|_{\max}$ & $\Lambda_{\mathrm{suf}}$\\
$\|b_2\|_\infty$ & $0$\\
\bottomrule
\end{tabular}
\end{center}
For $r=1$, all attention matrices can be set to zero. The construction uses at most $r-1$ active heads and $2|A|$ ReLU units, with a total of $\PC_{V,1,H}(d)$ allocated parameters.
\end{proposition}

\begin{proof}
The query and key bounds follow directly from \eqref{eq-suffix-qkv}, since every entry of $R_{-h}$ has magnitude at most one. In the value forms \eqref{eq-suffix-initial-forms}, the coefficients of the reference logit coordinate $o$ have magnitudes
\[
 s_0\sum_{a=1}^V a,\qquad
 s_0\sum_{a=1}^V a^2
 =s_0\frac{V(V+1)(2V+1)}6.
\]
The second sum bounds every entry of the value matrices. The output map copies the two coordinates of each head to distinct residual coordinates, so its entries are zero or one.

To bound the rows of $W_1$, consider the functional $F_u$ in \eqref{eq-suffix-normalized-test}. Fix $u=(u_1,\ldots,u_\ell)$, set
\[
 k=\ell-1,\qquad m=k+\one\{\ell<r\},
 \qquad c_h=c(u_{\ell-h}),\quad 1\le h\le k,
\]
and write $z=\LN_d(v(w))$. Expanding \eqref{eq-suffix-affine-test} and using \eqref{eq-suffix-normalized-coordinates} gives
\begin{equation}\label{eq-suffix-row-expansion}
 \begin{aligned}
 F_u(w)=\frac{8\Sigma}{3}\biggl[
 &(z_{\iota(u_\ell)}-z_o)
       +2\sum_{h=1}^k c_h(z_{j_h}-z_o)
       -\sum_{h=1}^m(z_{k_h}-z_o)\\
 &-\left(\frac14+\frac12\sum_{h=1}^k c_h^2\right)
                        (z_{d-1}-z_d)\biggr].
 \end{aligned}
\end{equation}
All sums are empty when $r=1$. Before multiplication by $8\Sigma/3$, the coefficients at the token, first-moment, and second-moment coordinates are respectively $1$, $2c_h$, and $-1$. The coefficient of the reference logit coordinate $o$ is $m-1-2\sum_{h=1}^k c_h$, and the two offset coefficients have magnitude $1/4+\frac12\sum_{h=1}^k c_h^2$. Since $1\le c_h\le V$, $m\le r-1$, and $V\ge4$, each of these coefficients has magnitude at most $1+(r-1)V^2/2$. For coordinate $o$, in particular,
\[
 \left|m-1-2\sum_{h=1}^k c_h\right|
 =1+2\sum_{h=1}^k c_h-m
 \le1+2(r-1)V
 \le1+\frac{(r-1)V^2}{2}.
\]
For $r=1$, the only coefficients are $1,-1,-1/4,1/4$, so the same bound holds. This proves the bound on $W_1$. Each pair of ReLU units has biases $0,-1$ and output columns $\log(VR_u)$ and $-\log(VR_u)$. Hence $\|b_1\|_\infty\le1$, $\|W_2\|_{\max}\le\Lambda_{\mathrm{suf}}$, and $b_2=0$.
\end{proof}

\paragraph{Bounds for smoothed targets.}
For either one-block construction with default distribution $\unif$, suppose that every target $R$ has all coordinates at least $1/(N+V)$. Both the sample-only targets in Algorithm~\ref{alg:prefix-interpolation} and the smoothed suffix distributions in Subsection~\ref{app:erm-upper} satisfy this condition. It follows that
\begin{equation}\label{eq-empirical-logit-bound}
 R(a)\ge\frac1{N+V},\qquad
 \log\frac{V}{N+V}\le\log(VR(a))\le\log V,
 \qquad
 \|\log(VR)\|_\infty\le\log(N+V).
\end{equation}
Consequently, Propositions~\ref{prop:prefix-parameter-bounds} and~\ref{prop:suffix-parameter-bounds} apply with $\Lambda_{\mathrm{pre}},\Lambda_{\mathrm{suf}}\le\log(N+V)$ and $\Lambda_*=0$. In particular,
\[
 \begin{aligned}
 \|W_2^{\mathrm{pre}}\|_{\max}
 &\le 12(n+1)(V+2)S_{\mathrm{pre}}M_n(M_n-1)
             e^{2\lambda_{\mathrm{pre}}}\log(N+V),\\
 \|W_2^{\mathrm{suf}}\|_{\max}
 &\le\log(N+V).
 \end{aligned}
\]
All other bounds in the tables are independent of $N$ and the targets. Thus, for fixed $n,V,d,r,\ep$, every parameter of either one-block interpolant is $O(\log(N+V))$. Lemma~\ref{lem:serial-suffix} and Subsection~\ref{app:erm-feasibility} give the corresponding norm bounds for suffix interpolation across blocks.

For the $\rho$-informed version of Algorithm~\ref{alg:prefix-interpolation}, let $p_*$ be the minimum of $1/V$ and the conditional probabilities assigned in Step~3 to selected contexts of length less than $n$. If there are no such contexts, take $p_*=1/V$. Full support gives $p_*>0$, and the targets satisfy
\[
 \Lambda_{\mathrm{pre}}
 \le\max\{\log(N+V),\log(1/p_*)\},\qquad \Lambda_*=0,
\]
so Proposition~\ref{prop:prefix-parameter-bounds} also gives a bound for each full-support law $\rho$.

\Needspace{32\baselineskip}
\section{Proof of Theorem~\ref{ext-scaling}}\label{app:fixed-norm-erm}

We first specify the norm bounds defining $\mathcal C_D(L)$ and prove that empirical minimizers exist. We then compare an approximate empirical minimizer with a fixed Transformer in this class. Finally, we construct such a Transformer by smoothing the conditional distributions on the most probable suffixes.

\subsection{Norm bounds and empirical minimizers}\label{app:erm-feasibility}
For a matrix $W$ we use the induced infinity norm
\[
 \|W\|_{\infty\to\infty}=\max_i\sum_j|W_{ij}|.
\]
We measure biases in the vector $\ell_\infty$ norm. Fix $L\ge\log V$ and define
\begin{equation}\label{ext-norm-coefficients}
 \begin{aligned}
 \Delta_n&=\min_{1\le m\le n}(1-\cos m),
 &\lambda_{\mathrm{suf}}&=\frac{\log(8rnV^2)}{\Delta_n},\\
 s_*&=\sqrt{\ep+\frac{3-1/d_r}{d_r}},
 &\Sigma_*&=\sqrt{\ep+\frac{3+(r-1)(V^2+V^4)}{d_r}},\\
 C_{\mathrm Q}(n)&=2^{1/4}s_*\sqrt{\lambda_{\mathrm{suf}}},
 &C_{\mathrm V}&=\frac{s_*V(V+1)(2V+1)}3,\\
 C_1&=\frac{8\Sigma_*}{3}
       \left[\frac52+(r-1)(V^2+4V)\right].
 \end{aligned}
\end{equation}
As in \eqref{eq-suffix-score-gap}, $\Delta_n>0$. Set $\gamma=1$ and require the matrices and biases in every block to satisfy
\begin{equation}\label{ext-norm-bounds}
 \begin{gathered}
 \max_{1\le h\le H}
 \{\|W_Q^h\|_{\infty\to\infty},
   \|W_K^h\|_{\infty\to\infty}\}\le C_{\mathrm Q}(n),
 \qquad
 \max_{1\le h\le H}\|W_V^h\|_{\infty\to\infty}
 \le C_{\mathrm V},\\
 \|W_O\|_{\infty\to\infty}\le1,\qquad
 \|W_1\|_{\infty\to\infty}\le C_1,\qquad
 \|W_2\|_{\infty\to\infty}\le2M_rL,\\
 \|b_1\|_\infty\le1,\qquad \|b_2\|_\infty\le1.
 \end{gathered}
\end{equation}
For $d_0\le d<d_r$, we use the following bounds for the smaller widths in Lemma~\ref{lem:serial-suffix}. Set
\[
 s_0(d)=\sqrt{\ep+(3-1/d)/d},\qquad
 \theta=\frac{s_*}{s_0(d_0)},\qquad b=4(V+1),\qquad
 \Sigma_0=\sqrt{\ep+4/d_0}.
\]
In this width range only, replace $C_{\mathrm Q}(n)$ and $C_1$ in \eqref{ext-norm-bounds} by
\begin{equation}\label{eq:small-width-norms}
 \begin{aligned}
 C_{\mathrm Q}^{\mathrm{small}}(n)
 &=2^{1/4}s_0(d_0)\sqrt{\frac{\log(16nVb^{r-1})}{\Delta_n}},\\
 C_1^{\mathrm{small}}
 &=8b^{r-1}\Sigma_0\left[2/\theta+V(V+1)+V+2\right].
 \end{aligned}
\end{equation}
All other bounds remain unchanged. In both width ranges, the norm bounds are independent of $P$, $N$ and $D$ for fixed $L$. Only the query and key bounds depend on $n$, and only the bound on $W_2$ depends on $L$.

For each admissible width, fixing $\gamma=1$ and imposing these norm bounds gives a compact parameter set. The output probabilities vary continuously with the parameters, and \eqref{eq:erm-output} defines a closed subset of the resulting prediction tables. Since there are only finitely many admissible widths, $\mathcal C_D(L)$ is compact. It is nonempty because setting all block matrices and biases to zero gives uniform predictions. The empirical loss is continuous on $\mathcal C_D(L)$ and therefore attains its minimum. A measurable minimizer exists because the sample space is finite.

\subsection{Comparison with a fixed Transformer}\label{app:erm-comparison}

\paragraph{Empirical frequencies.}
Fix $Q\in\mathcal Q_{r,s}$. Write $g_u(a)=g_Q(a\mid u)$ and let $\varpi(u,a)=\xi_Q(u)g_u(a)$ be the probability of the suffix--token pair $(u,a)\in\mathcal U_r\times\vv$. All entries of $\varpi$ are positive. For document $i$, define
\begin{equation}\label{ext-suffix-measures}
 Y_i(u,a)=\frac1n\sum_{t=1}^n\one\{\suf_r(Z^{(i)}_{1:t})=u,\ Z^{(i)}_{t+1}=a\},
 \qquad \widehat\varpi=\frac1N\sum_{i=1}^N Y_i .
\end{equation}
By \eqref{eq-markov-context-space} and \eqref{eq-markov-context-kernel}, $\E Y_i(u,a)=\varpi(u,a)$. Each entry of $Y_i$ lies in $[0,1]$, so its variance is at most $\varpi(u,a)(1-\varpi(u,a))$. Independence across documents gives
\begin{equation}\label{eq:erm-frequency}
 A_N=\sum_{u,a}\frac{(\widehat\varpi(u,a)-\varpi(u,a))^2}{\varpi(u,a)},
 \qquad \E A_N\le\frac1N\sum_{u,a}(1-\varpi(u,a))=\frac{VM_r-1}{N}.
\end{equation}
Only independence across documents is needed here. The prediction positions within a document may be dependent.

\paragraph{A second-moment bound.}
Write $R(f)=\mathcal E_Q(f)$ and let $\Lambda_N=\log(N+V)$ be the loss bound from \eqref{eq:erm-output}. For every $f\in\mathcal C_D(L)$, we claim that
\begin{equation}\label{eq:erm-log-moment}
 \sum_{u,a}\varpi(u,a)\log^2\frac{g_u(a)}{f(u)_a}\le 2(1+\Lambda_N)R(f).
\end{equation}
Indeed, for $t\ge e^{-\Lambda_N}$ one has
\[
 (\log t)^2\le 2(1+\Lambda_N)(t-1-\log t).
\]
For $t\ge1$ use $e^x\ge1+x+x^2/2$ with $x=\log t$. For $t\le1$ put $x=-\log t\in[0,\Lambda_N]$ and use
\[
 e^{-x}-1+x=\int_0^x(1-e^{-y})\,dy
 \ge\int_0^x\frac{y}{1+x}\,dy=\frac{x^2}{2(1+x)}.
\]
By \eqref{eq:erm-output}, $t=f(u)_a/g_u(a)\ge e^{-\Lambda_N}$. Sum the scalar inequality with weights $\varpi(u,a)$. The terms $t-1$ cancel because both $f(u)$ and $g_u$ have mass one. The remaining terms give \eqref{eq:erm-log-moment} by \eqref{eq-sec5-row-risk}.

\paragraph{Comparison of excess risks.}
Let $\widehat f$ satisfy \eqref{ext-approx-erm} and fix $f\in\mathcal C_D(L)$. Put $\ell(u,a)=\log(f(u)_a/\widehat f(u)_a)$. Since both Transformers depend only on the suffix, their empirical loss difference satisfies
\[
 \sum_{u,a}\widehat\varpi(u,a)\ell(u,a)
 =\widehat{\mathcal L}_{N,n}(\widehat f)-\widehat{\mathcal L}_{N,n}(f)
 \le\epsilon_{\mathrm{out}}.
\]
The same empirical inequality holds for every approximate minimizer on this sample. Applying Cauchy--Schwarz to the difference between the population and empirical averages and using \eqref{eq:erm-log-moment} for both $f$ and $\widehat f$, we obtain
\begin{align*}
 R(\widehat f)-R(f)
 &=\sum_{u,a}\varpi(u,a)\ell(u,a)\\
 &\le\epsilon_{\mathrm{out}}+
 \sqrt{A_N}\left(\sum_{u,a}\varpi(u,a)\ell(u,a)^2\right)^{1/2}\\
 &\le\epsilon_{\mathrm{out}}+2\sqrt{(1+\Lambda_N)A_N\bigl(R(\widehat f)+R(f)\bigr)}\\
 &\le\epsilon_{\mathrm{out}}+\tfrac12\bigl(R(\widehat f)+R(f)\bigr)+2(1+\Lambda_N)A_N .
\end{align*}
Rearranging gives
\begin{equation}\label{eq:depth-comparison}
 R(\widehat f)\le 3R(f)+4(1+\Lambda_N)A_N+2\epsilon_{\mathrm{out}}.
\end{equation}

\Needspace{31\baselineskip}
\subsection{Approximation and the excess-risk bound}\label{app:erm-upper}

We now choose the comparison Transformer in \eqref{eq:depth-comparison} for each fixed $Q$, independently of the sample. Let $j=k_{P,D,r}$ be the interpolation budget in \eqref{eq-markov-budget} and let $A$ consist of the $j$ most probable suffixes under $\xi_Q$. For $u\in A$, define
\begin{equation}\label{eq:erm-smoothing}
 b_{N,L}=\min\{N,e^{2L}-1\},\qquad
 R_u(a)=\frac{b_{N,L}g_u(a)+1}{b_{N,L}+V},\qquad a\in\vv.
\end{equation}
Since $b_{N,L}\le N$ and $1+b_{N,L}\le e^{2L}$, we have
\[
 \min_a R_u(a)\ge\frac{1}{b_{N,L}+V}\ge\frac{1}{N+V},\qquad
 \log\frac{\max_a R_u(a)}{\min_a R_u(a)}
 \le\log(1+b_{N,L})\le 2L.
\]
Thus Lemma~\ref{lem:serial-suffix} gives a Transformer $f_*\in\mathcal C_D(L)$ that realizes $R_u$ on $A$ and predicts uniformly elsewhere.

Since $g_u(a)\le1$, we have $R_u(a)\ge (b_{N,L}+1)g_u(a)/(b_{N,L}+V)$. Hence, for $u\in A$,
\begin{align*}
 \KL(g_u\|R_u)
 &\le \log\left(1+\frac{V-1}{b_{N,L}+1}\right)
 \le \frac{V-1}{b_{N,L}+1}\\
 &=(V-1)\max\left\{\frac{1}{N+1},e^{-2L}\right\}
 \le \frac{V-1}{N+1}+(V-1)e^{-2L}.
\end{align*}
On the remaining suffixes the divergence is at most $\log V$. By \eqref{eq-sec5-row-risk},
\[
 R(f_*)\le(\log V)\tau_{\xi_Q}(j)+\frac{V-1}{N+1}+(V-1)e^{-2L}.
\]
The tail vanishes if $j=M_r$. Otherwise $j=D\lfloor\dmax/b_{\dmax}\rfloor\gtrsim_H\sqrt{PD}$ by \eqref{eq-markov-budget} and \eqref{eq:proof-width-budget}. Thus $\tau_{\xi_Q}(j)\lesssim_{s,r,H}(PD)^{-\alpha}$ by \eqref{eq-sec5-tail}.

Taking expectations in \eqref{eq:depth-comparison} with $f=f_*$ and applying \eqref{eq:erm-frequency} gives
\[
 \E\mathcal E_Q(\widehat f)
 \le 3R(f_*)+\frac{4(1+\Lambda_N)(VM_r-1)}{N}+2\epsilon_{\mathrm{out}}.
\]
Substituting the bound on $R(f_*)$ gives, for all $Q\in\mathcal Q_{r,s}$,
\begin{equation}\label{eq:erm-refined}
 \E\mathcal E_Q(\widehat f)
 \le C_0\left[(PD)^{-\alpha}+\frac{\log(N+V)}{N}\right]
 +3(V-1)e^{-2L}+2\epsilon_{\mathrm{out}},
\end{equation}
where $C_0$ depends only on $s,r,V,H,\ep$. Since $D\ge1$ and $0<\beta<1$, we have $(PD)^{-\alpha}\le \frac{1}{P^{\alpha}}$ and $\log(N+V)/N\lesssim_{V,\beta}\frac{1}{N^{\beta}}$. Taking the supremum over $Q$ proves \eqref{ext-scaling-bound}.

\end{document}